\PassOptionsToPackage{expansion=false}{microtype}
\PassOptionsToPackage{capitalize}{cleveref}
\AddToHook{package/hyperref/before}{\RequirePackage{amsmath,amssymb,mathtools,amsthm}}
\documentclass[]{pita}

\usepackage{colortbl}
\usepackage{algorithm}
\usepackage{algorithmic}
\usepackage{xspace}
\usepackage{pifont}
\usepackage[toc,page,header]{appendix}
\usepackage[disable,textsize=tiny]{todonotes}

\definecolor{oursbg}{rgb}{0.925, 0.957, 0.992}
\newlength{\clmtabw}
\newcommand{\autosettabcolsep}[3]{%
  \settowidth{\clmtabw}{#1\setlength{\tabcolsep}{0pt}#3}%
  \setlength{\tabcolsep}{\dimexpr(\linewidth-\clmtabw)/#2\relax}%
}

\crefname{appendix}{Appendix}{Appendices}
\Crefname{appendix}{Appendix}{Appendices}
\crefname{subappendix}{Appendix}{Appendices}
\Crefname{subappendix}{Appendix}{Appendices}

\theoremstyle{plain}
\newtheorem{theorem}{Theorem}[section]
\newtheorem{proposition}[theorem]{Proposition}
\newtheorem{lemma}[theorem]{Lemma}

\theoremstyle{definition}

\theoremstyle{remark}
\newtheorem{remark}[theorem]{Remark}

\crefname{proposition}{Proposition}{Propositions}
\Crefname{proposition}{Proposition}{Propositions}
\crefname{algorithm}{Algorithm}{Algorithms}
\Crefname{algorithm}{Algorithm}{Algorithms}

\renewcommand{\authorfont}{\fontsize{12}{15}\selectfont}

\title{PITA: Unified Multimodal Flow Modeling in Raw Pixel Space}

\author[1]{Yi Zhang}
\author[2]{Run Luo}
\author[2]{Xiaohao Liu}
\author[3]{Jiaheng Wei}
\author[1]{Lu Wang}
\author[1,\dagger]{Xiaobo Xia} 

\affiliation{%
  $^{1}$University of Science and Technology of China\\
  $^{2}$National University of Singapore\\
  $^{3}$Hong Kong University of Science and Technology (Guangzhou)\\[6pt]
  \textbf{Project Page:} \href{https://yizhangagi.github.io/PITA/}{\texttt{https://yizhangagi.github.io/PITA/}}%
}

\contribution[\dagger]{Corresponding author}

\abstract{%
Unified continuous multimodal flows model images and text inside a single flow-matching Transformer, yet existing methods still operate in frozen latent spaces through external visual codecs.
This design imposes a single-encoder trade-off between spatial structure and semantics, adds deployment overhead, and relies on lossy fixed-resolution representations.
In this work, we propose PITA, a unified continuous multimodal flow operating directly on raw pixels without external visual encoders or decoders at inference.
During training, PITA internalizes complementary geometric and semantic priors into a middle Transformer layer through bidirectional dual-teacher alignment, paired with stabilized single-pass pixel-text flow modeling and confidence-gated parallel text decoding.
Controlled comparisons show that training-time dual-teacher supervision breaks the single-encoder trade-off of frozen codecs with less than half the deployed parameters, improves steadily with model scale, and also boosts the weaker modality of frozen-codec backbones.
Trained from scratch without pretrained language models, PITA matches or surpasses strong generation-only, LLM-initialized, and latent-flow baselines on text-to-image generation at half the sampling evaluations, while leading non-LLM unified models across most visual understanding benchmarks.
Combining zero visual-codec overhead with single-pass guided generation and few-step parallel decoding, it runs 1.6$\times$ faster on generation and 6.5$\times$ faster on visual question answering than JUICE-2B on a single GPU with far fewer deployed parameters.
Operating directly in pixel space further enables local image editing with bit-exact preservation outside edited patches, order-free coupled spatial planning, and zero-shot resolution and aspect-ratio extrapolation.
}

\checkdata[Corresponding]{\email{xiaoboxia@ustc.edu.cn}}

\begin{document}
\maketitle
\suppressfloats[t]

\begin{figure}[!t]
  \centering
  \includegraphics[width=1.05\textwidth]{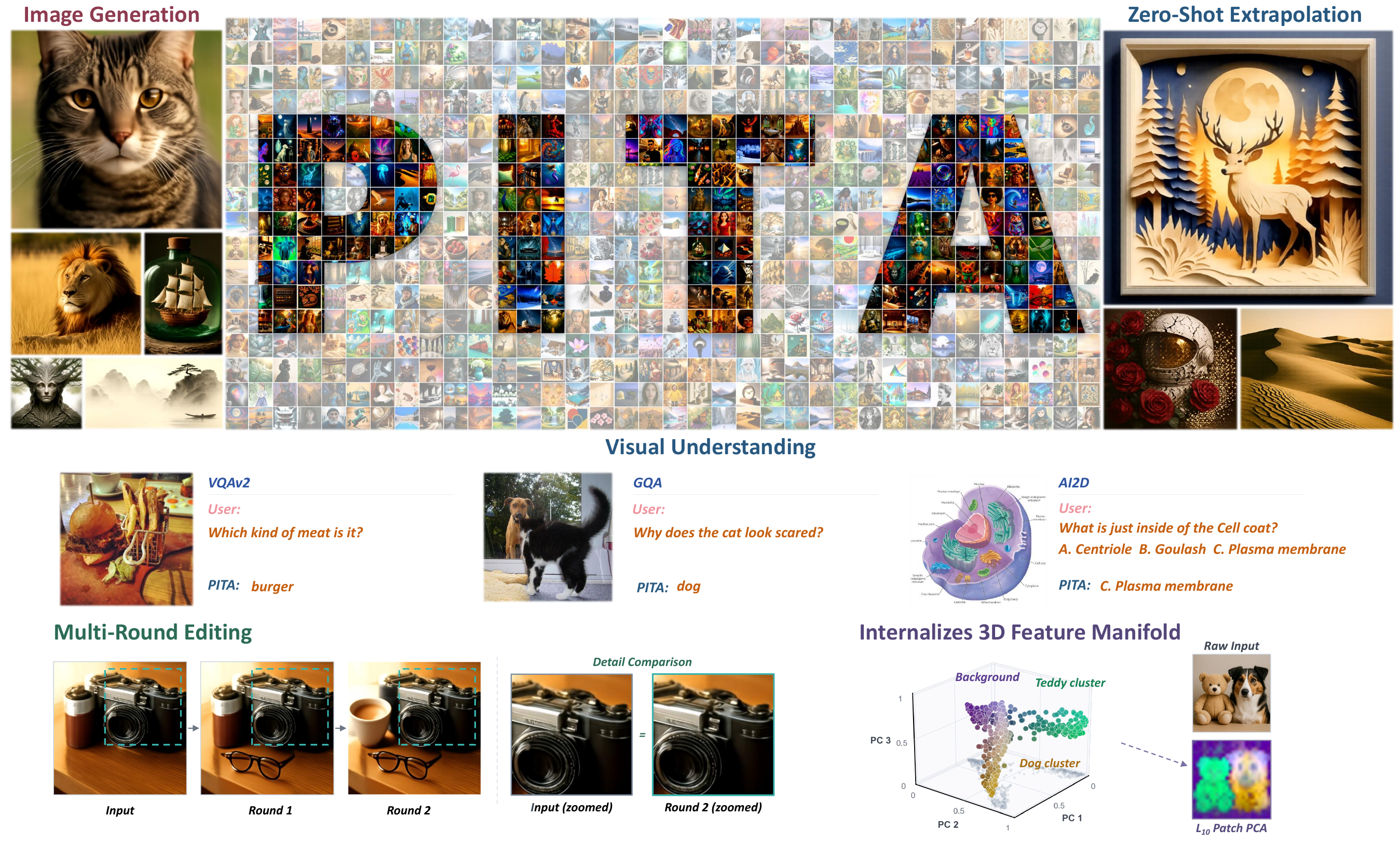}
  \caption{\textbf{Overview of PITA.} PITA unifies image generation, visual understanding, and multi-round editing, while exhibiting zero-shot extrapolation and learning structured 3D feature representations.}
  \label{fig:teaser}
\end{figure}

\addtocontents{toc}{\protect\setcounter{tocdepth}{-1}}
\section{Introduction}
\label{sec:introduction}

Unified multimodal models aim to handle visual understanding, image generation, and cross-modal interaction within a single network~\citep{lu2024unified,wu2025vila,hurst2024gpt,deng2025emerging,tschannen2025jetformer}.
Early methods convert images into discrete visual tokens for autoregressive modeling~\citep{chameleon2024,wang2024emu3,wu2025janus}, which causes quantization-induced information loss and slow autoregressive generation.
Hybrid methods pair autoregressive text modeling with continuous image diffusion or flow matching~\citep{zhou2025transfusion,ma2025janusflow}, including recent encoder-free variants that operate directly on raw pixels atop pretrained language models~\citep{liu2026tuna2,wei2026pixelumm}.
Yet these hybrid designs still rely on asymmetric objectives and generation orders across modalities.
More recently, unified continuous multimodal flows~\citep{tao2026mf1,li2026juice,park2026unified} have emerged as a symmetric alternative.
By modeling both images and text as continuous states inside one flow-matching Transformer, they handle generation and understanding under a shared continuous flow formulation.

However, existing continuous multimodal flows still rely on frozen external representation autoencoders (RAEs)~\citep{li2026juice,tao2026mf1,zheng2026diffusion}.
With a frozen visual codec, a single encoder has to balance spatial structure against semantics, alongside extra deployment cost and lossy fixed-resolution features.
In fact, operating directly in raw pixel space offers a more natural alternative.
First, removing external visual codecs eliminates their parameter and encoding-decoding overhead while allowing the entire visual pathway to scale end-to-end.
Second, without a frozen visual bottleneck, a single Transformer can jointly learn balanced features for both generation and understanding.
Third, direct pixel modeling avoids codec reconstruction loss, enabling local editing with bit-exact preservation outside edited patches and flexible resolution scaling.

In practice, training unified continuous flows directly in raw pixel space remains difficult and prone to failure~\citep{li2026juice,tao2026mf1}.
We identify three core challenges.
First, raw pixels lack high-level semantic representations, making visual understanding hard to learn from scratch~\citep{li2026juice,tao2026mf1}.
Standard representation alignment~\citep{yu2025repa} supervises only noisy generation inputs and leaves clean understanding inputs unaligned, whereas a single vision teacher reproduces the split between spatial geometry and vision-language semantics.
Second, raw-pixel flow training suffers from unstable high-dimensional velocity regression, resolution-dependent signal-to-noise imbalance, and loss of fine detail under linear patch projection~\citep{zheng2026diffusion,li2026jit,yu2025pixeldit,lu2026pmf}.
Meanwhile, under standard unit-scale text noise, partially noised token embeddings remain separable enough for the model to exploit language-only shortcuts without attending to the image.
Third, parallel text decoding in continuous flows faces a quality-latency trade-off: standard ODE integration collapses on open-ended text, SDE sampling~\citep{hu2026elf} requires the full step budget, and unconstrained token clamping prematurely locks repeated adjacent tokens.

\begin{figure}[!t]
  \centering
  \includegraphics[width=\textwidth]{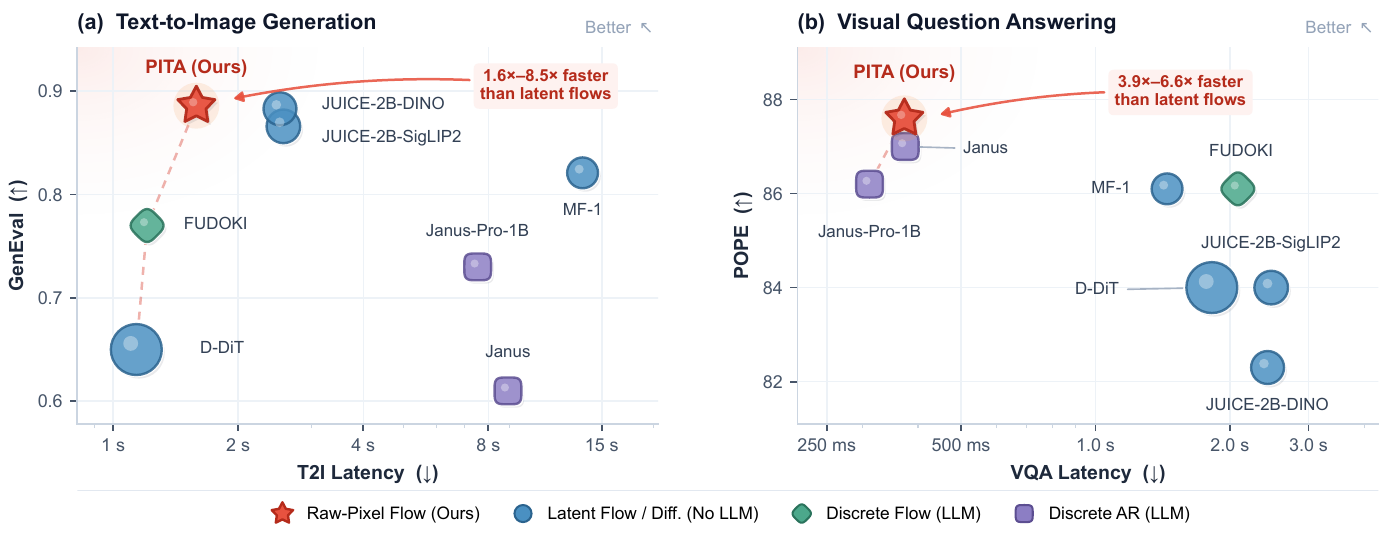}
  \caption{\textbf{Quality and latency trade-off across generation and visual understanding.} PITA (red star) achieves the highest GenEval and POPE scores among the plotted models, while delivering 1.6$\times$-8.5$\times$ and 3.9$\times$-6.6$\times$ speedups over latent flow baselines on (a) text-to-image generation and (b) visual question answering, respectively.}
  \label{fig:pareto}
\end{figure}

To address these challenges without external visual codecs, we propose PITA, a unified continuous flow Transformer operating directly on raw pixels and continuous text states.
At the core of PITA is Dual Bi-REPA, a training-only bidirectional alignment objective that supervises a single middle Transformer layer with unit-normalized DINOv2~\citep{oquab2023dinov2} and SigLIP2~\citep{tschannen2025siglip2} features across both noisy generation and clean understanding pathways.
Both teachers and the projector are discarded after training, adding zero inference overhead.
To stabilize pixel-space flow modeling and preserve local detail, we combine a convolution-free bidirectional pixel interface, Bi-PiT, with $x$-prediction, resolution-aware time shifting, and end-to-end single-pass guided training.
For visual understanding, increasing the text noise scale with inverse-variance weighting removes text-only shortcuts and enforces visual grounding.
For multi-step open-ended text generation, we introduce Manifold-Snap, a training-free confidence-gated decoder built on per-token timestep conditioning that waits for global syntax to stabilize, locks confident tokens directly onto their clean predicted endpoints without text re-encoding, suppresses adjacent duplicates, and exits early once all answer slots are locked.

Extensive experiments establish three main findings.
First, training-time dual-teacher supervision can internalize complementary visual priors directly into a raw-pixel backbone.
Under matched data and visual token counts, Dual Bi-REPA turns unaligned raw-pixel flows into strong unified models that avoid the single-encoder trade-off of frozen RAE baselines with less than half the deployed parameters.
They scale steadily across model sizes, and applying the same objective to RAE backbones also boosts their weaker modality.
Second, layerwise probing shows that a single pixel backbone internalizes both teachers into a shared middle-layer visual core with teacher-specific directions before recovering fine pixel detail in deeper blocks.
Third, removing frozen visual codecs unlocks pixel-native capabilities including local editing with bit-exact preservation outside edited patches, order-free coupled planning on fine unseen grids, and zero-shot resolution and aspect-ratio extrapolation.
Trained from scratch without a pretrained language model, PITA matches or surpasses strong generation-only, LLM-initialized, and latent-flow baselines on text-to-image generation, while leading non-LLM unified models across most visual understanding benchmarks.
Combining zero visual-codec overhead with single-pass guided generation and few-step parallel decoding, it runs 1.6$\times$ faster on generation and 6.5$\times$ faster on understanding than JUICE-2B on a single GPU with fewer deployed parameters.

Before delving into details, we summarize our contributions as follows:
\begin{itemize}
\item \textbf{Raw-pixel unified continuous flow.} We present PITA, a unified continuous multimodal flow operating directly on raw pixels without external visual encoders or decoders at inference, internalizing complementary visual priors during training while unifying stabilized pixel generation and adaptive parallel text decoding in one backbone.
\item \textbf{Unified quality, efficiency, and pixel-native capabilities.} Trained from scratch without pretrained language models, PITA achieves strong generation and understanding with lower inference latency and fewer deployed parameters than latent-flow baselines, while natively supporting patch-exact local editing, coupled spatial planning, and zero-shot resolution extrapolation.
\item \textbf{Controlled paradigm study, scaling, and mechanistic analysis.} Controlled comparisons show that training-time dual-teacher alignment breaks the single-encoder trade-off of frozen codecs and transfers to RAE backbones on their weaker modality. Pretraining across model sizes further verifies predictable scaling, and mechanistic probing explains how one backbone internalizes dual vision teachers at its middle layer before recovering high-frequency pixel detail.
\end{itemize}
\section{The Proposed Method}
\label{sec:method}

\begin{figure}[!t]
  \centering
  \includegraphics[width=\textwidth]{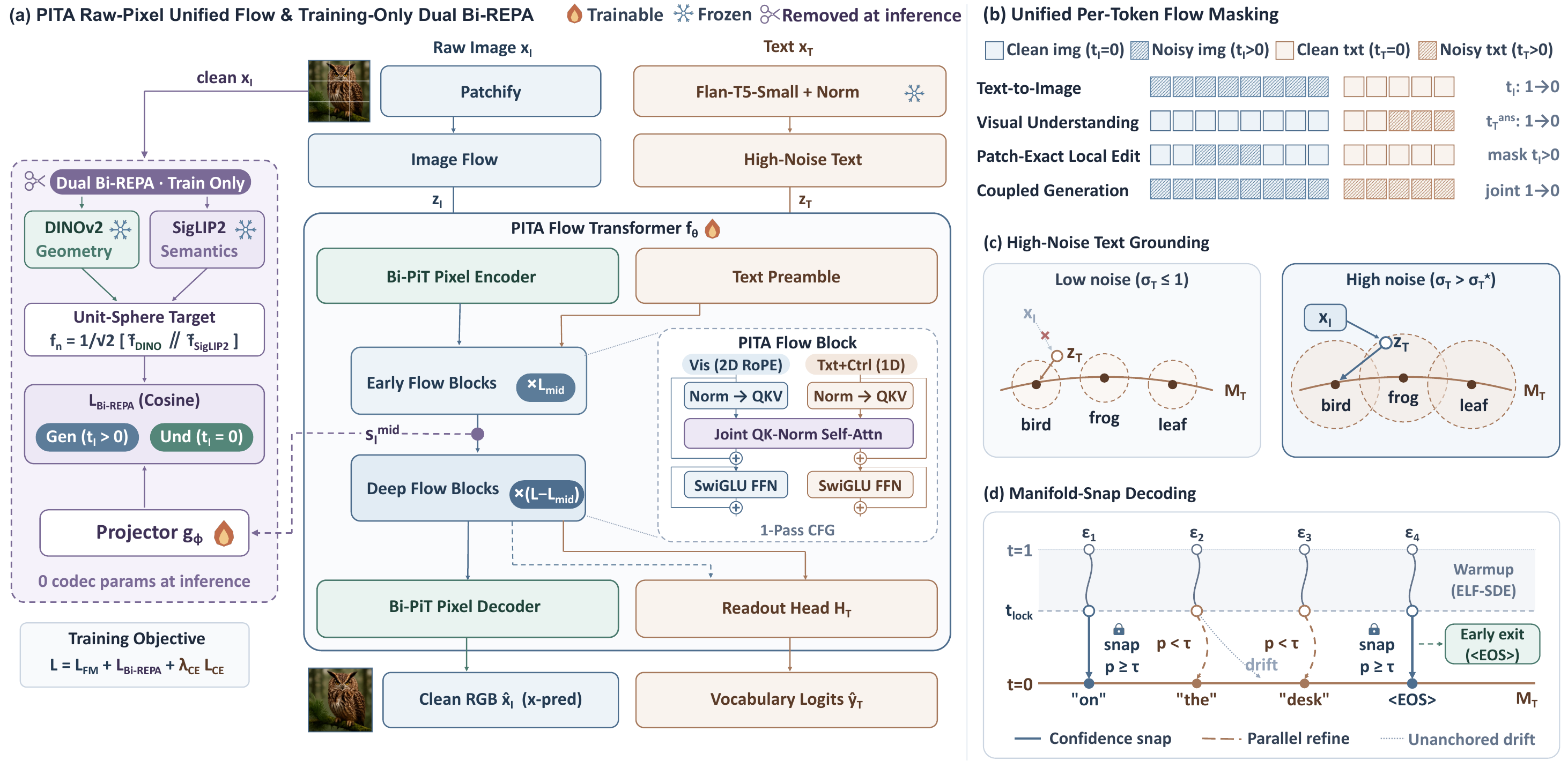}
  \caption{\textbf{Overview of the PITA architecture.}}
  \label{fig:method}
\end{figure}

We present PITA, a unified continuous flow-matching model that operates directly on raw image pixels and continuous text without any external visual encoder or decoder at inference.
We formulate the unified raw-pixel flow in~\cref{sec:method_flow}, design a bidirectional pixel-text architecture in~\cref{sec:method_arch}, internalize complementary visual priors and stabilize dual-modality training in~\cref{sec:method_train}, and detail single-pass generation, adaptive text decoding, and pixel-native inference in~\cref{sec:method_infer}.

\subsection{Unified Raw-Pixel and Continuous-Text Flow}
\label{sec:method_flow}

Formally, PITA uses a single flow-matching Transformer $f_\theta$ to map noisy RGB patches and continuous text states directly to their clean targets,
\begin{equation}
  (\hat{\mathbf{x}}_I, \hat{\mathbf{x}}_T) = f_\theta(\mathbf{z}_I, \mathbf{z}_T;\, \mathbf{t}_I, \mathbf{t}_T, \omega),
\label{eq:bipmf_def}
\end{equation}
where $\mathbf{z}_I$ and $\mathbf{z}_T$ denote the noisy pixel patches and text states at per-token noise levels $(\mathbf{t}_I, \mathbf{t}_T)$, $\omega \ge 1$ is the scalar guidance scale, and $(\hat{\mathbf{x}}_I, \hat{\mathbf{x}}_T)$ are the predicted clean states, with flow-matching and $x$-prediction preliminaries reviewed in~\cref{app:prelim}.
By contrast, prior continuous unified flows~\citep{li2026juice,tao2026mf1} rely on a frozen visual encoder $E_I$ and a separate decoder $D_I$ at inference,
\begin{equation}
\begin{aligned}
  (\hat{\mathbf{h}}_I, \hat{\mathbf{x}}_T) &= f_\theta^{\text{lat}}(\mathbf{z}_h, \mathbf{z}_T;\, \mathbf{t}_I, \mathbf{t}_T), \\
  \mathbf{h}_I &= E_I(\mathbf{x}_I), \qquad \hat{\mathbf{x}}_I = D_I(\hat{\mathbf{h}}_I),
\end{aligned}
\label{eq:latent_flow}
\end{equation}
where $\mathbf{z}_h$ is the noisy version of the encoded latent $\mathbf{h}_I$.
Frozen codecs $E_I$ and $D_I$ add heavy auxiliary parameters, fix the input grid, induce a single-encoder trade-off between geometry and semantics, and cap preservation at lossy reconstruction.
Removing $E_I$ and $D_I$ eliminates these bottlenecks, while requiring one backbone $f_\theta$ to learn both semantic abstraction and fine pixel generation directly from raw RGB patches.

\textbf{Input representations.}
For images, we partition an $H \times W$ RGB image into $N = (H/p)(W/p)$ non-overlapping patches of size $p \times p$ to form $\mathbf{x}_I \in \mathbb{R}^{N \times d_I}$, where $d_I = 3p^2$.
For text, we map a token sequence of length $L$ through a frozen Flan-T5-Small encoder~\citep{chung2024flant5} and rescale its hidden states by a fixed empirical factor to form $\mathbf{x}_T \in \mathbb{R}^{L \times d_T}$, encoding question prefixes independently from answers on VQA pairs to prevent bidirectional answer leakage as detailed in~\cref{app:train}.

\textbf{Flow formulation and $x$-prediction.}
Each image patch and text token receives an independent noise level in $[0, 1]$, collected as $\mathbf{t}_I \in [0, 1]^N$ and $\mathbf{t}_T \in [0, 1]^L$, where 0 denotes clean data, and 1 denotes Gaussian noise~\citep{lu2026pmf}.
Given Gaussian noise $\boldsymbol{\epsilon}_I, \boldsymbol{\epsilon}_T \sim \mathcal{N}(\mathbf{0}, \mathbf{I})$, linear interpolation constructs the noisy states as
\begin{equation}
\begin{aligned}
  \mathbf{z}_I &= (1 - \mathbf{t}_I)\,\mathbf{x}_I + \mathbf{t}_I\,\boldsymbol{\epsilon}_I, \\
  \mathbf{z}_T &= (1 - \mathbf{t}_T)\,\mathbf{x}_T + \sigma_T\,\mathbf{t}_T\,\boldsymbol{\epsilon}_T,
\end{aligned}
\label{eq:interp}
\end{equation}
where $\sigma_T > 0$ scales the text noise and each entry of $\mathbf{t}_m$ multiplies its corresponding token for $m \in \{I, T\}$.
Because clean pixel patches and text embeddings occupy low-dimensional manifolds, directly regressing noisy velocity targets degrades in high-dimensional spaces~\citep{li2026jit,hu2026elf}.
Following~\citet{li2026jit}, $f_\theta$ predicts clean endpoints $(\hat{\mathbf{x}}_I, \hat{\mathbf{x}}_T)$ so both modalities stay close to their clean data manifolds for stable raw-pixel generation and token locking, inducing the predicted velocity against the exact conditional target,
\begin{equation}
\begin{aligned}
  \hat{\mathbf{v}}_m &= \frac{\mathbf{z}_m - \hat{\mathbf{x}}_m}{\max(\mathbf{t}_m,\, 0.05)}, \\
  \mathbf{v}_I^{\star} &= \boldsymbol{\epsilon}_I - \mathbf{x}_I, \qquad
  \mathbf{v}_T^{\star} = \sigma_T\,\boldsymbol{\epsilon}_T - \mathbf{x}_T,
\end{aligned}
\label{eq:velocity}
\end{equation}
where clamping the denominator at 0.05 prevents gradient divergence as entries of $\mathbf{t}_m$ approach 0, as analyzed in~\cref{app:method_train}.

\textbf{Unified task formulation.}
Varying $(\mathbf{t}_I, \mathbf{t}_T)$ unifies four multimodal tasks under one set of weights.
For \emph{text-to-image generation}, we fix $\mathbf{t}_T = \mathbf{0}$ and integrate $\mathbf{t}_I$ from $\mathbf{1}$ to $\mathbf{0}$.
For visual understanding, we fix $\mathbf{t}_I = \mathbf{0}$ and set question prefix entries of $\mathbf{t}_T$ to $0$ while integrating answer entries from $1$ to $0$.
For \emph{coupled joint generation}, we fix observed context tokens to 0 while integrating target entries of $\mathbf{t}_I$ and $\mathbf{t}_T$ synchronously from 1 to 0.
For \emph{local image editing}, we fix $\mathbf{t}_T = \mathbf{0}$ and unedited entries of $\mathbf{t}_I$ to 0 while integrating only the edited region from 1 to 0.
Because $\mathbf{t}_I$ acts directly on raw RGB patches rather than compressed latents, pinning unedited patches at $t_{I,n} = 0$ preserves their pixels bit-exact without codec drift, and varying the patch grid $N$ supports zero-shot resolution and aspect-ratio scaling.

\subsection{Model Architecture}
\label{sec:method_arch}

PITA comprises a bidirectional pixel interface, a shared multimodal Transformer backbone, and a detached text readout head, as shown in~\cref{fig:method}.

\textbf{Bidirectional pixel interface.}
Without a visual codec, a unified model handles both extracting fine details from clean raw images for understanding and generating sharp RGB textures.
A linear patch projection discards intra-patch spatial structure, while output-only pixel layers designed for generation~\citep{yu2025pixeldit} leave clean visual inputs unrefined and rely on noisy skip connections that conflict with $x$-prediction.
We therefore design a convolution-free bidirectional pixel interface, Bi-PiT.
At the input, pooled intra-patch attention captures local sub-pixel structure and merges it into the linear patch projection through a noise-aware gate, remaining fully active on clean images while fading out on pure noise to avoid noise amplification.
At the output, lightweight pixel Transformer blocks apply pixel-wise AdaLN and compressed cross-patch attention to predict clean RGB patches without noisy skip connections, maintaining $x$-prediction stability and smooth patch boundaries as detailed in~\cref{app:bipit}.

\textbf{Unified Transformer backbone.}
Noisy text states $\mathbf{z}_T$ first pass through a short 1D-RoPE text preamble before joining visual tokens.
Per-token timestep embeddings and compact in-context control tokens for $(\mathbf{t}_I, \mathbf{t}_T, \omega)$ replace trunk-wide AdaLN, keeping the shared blocks simple and symmetric.
All tokens are then processed jointly by bidirectional Transformer blocks with modality-specific projections, joint QK-Norm self-attention, and modality-specific SwiGLU feed-forward layers.
Visual tokens use isotropic 2D RoPE, supporting fine-tuning and zero-shot scaling across resolutions and unseen aspect ratios without architectural changes.

\textbf{Detached text readout head.}
Rather than training a separate text decoder~\citep{li2026juice,tao2026mf1}, we attach a detached cross-modal readout head $H_T$ that maps predicted clean text endpoints $\hat{\mathbf{x}}_T$ and stop-gradient backbone states $\mathbf{s}_I$ directly to logits over the Flan-T5 subword vocabulary.
Stop-gradient isolation prevents discrete classification gradients from perturbing continuous flow training while supporting open-vocabulary decoding and confidence estimation.

\begin{table}[!t]
\centering
\caption{\textbf{Text-to-image generation on GenEval and DPG-Bench.} Best results are in \textbf{bold}, ``--'' denotes unreported scores in the original papers, and $\dagger$ marks autoregressive token steps.}
\label{tab:geneval}
\def\genevalbody{\begin{tabular}{@{}llc|rccccccc|c@{}}
\toprule
 & & & & \multicolumn{7}{c|}{\textbf{GenEval}} & \textbf{DPG} \\
\cmidrule(lr){5-11}\cmidrule(lr){12-12}
\textbf{Model} & \textbf{Vis.\ Enc.} & \textbf{Params} & \textbf{NFE} & \textbf{Single} & \textbf{Two} & \textbf{Count} & \textbf{Color} & \textbf{Pos.} & \textbf{Attr.} & \textbf{Overall}\,$\uparrow$ & \textbf{Overall}\,$\uparrow$ \\
\midrule
\multicolumn{12}{@{}l}{\textcolor{black!65}{\textit{Generation-Only Models}}} \\
SDXL & SD-VAE & 2.6B & 50 & 0.98 & 0.74 & 0.39 & 0.85 & 0.15 & 0.23 & 0.55 & 74.65 \\
Hunyuan-DiT & SD-VAE & 1.5B & 100 & 0.97 & 0.77 & 0.71 & 0.88 & 0.13 & 0.30 & 0.63 & 78.87 \\
SD3-Medium & SD3-VAE & 2.0B & 50 & 0.98 & 0.74 & 0.63 & 0.67 & 0.34 & 0.36 & 0.62 & 84.08 \\
\midrule
\multicolumn{12}{@{}l}{\textcolor{black!65}{\textit{Unified Models with Pretrained LLM Initialization}}} \\
Show-o & MAGVIT-v2 & 1.3B & 50 & 0.98 & 0.80 & 0.66 & 0.84 & 0.31 & 0.50 & 0.68 & 67.27 \\
Janus & SigLIP+VQ & 1.3B & 576$^\dagger$ & 0.97 & 0.68 & 0.30 & 0.84 & 0.46 & 0.42 & 0.61 & 79.68 \\
JanusFlow & SigLIP+VAE & 1.3B & 60 & 0.97 & 0.59 & 0.45 & 0.83 & 0.53 & 0.42 & 0.63 & 80.09 \\
Janus-Pro-1B & SigLIP+VQ & 1.5B & 576$^\dagger$ & 0.98 & 0.82 & 0.51 & 0.89 & 0.65 & 0.56 & 0.73 & 82.63 \\
Harmon & MAR-VAE & 1.5B & 64 & \textbf{0.99} & 0.86 & 0.66 & 0.85 & 0.74 & 0.48 & 0.76 & -- \\
FUDOKI & SigLIP+VQ & 1.5B & 64 & 0.96 & 0.85 & 0.56 & 0.88 & 0.68 & 0.67 & 0.77 & 83.63 \\
\midrule
\multicolumn{12}{@{}l}{\textcolor{black!65}{\textit{Unified Models without Pretrained LLM Initialization}}} \\
UniDisc & VQGAN & 1.4B & 64 & 0.92 & 0.47 & 0.15 & 0.67 & 0.13 & 0.19 & 0.42 & -- \\
Muddit & Meissonic VQ & 1.0B & 32 & 0.98 & 0.72 & 0.54 & 0.82 & 0.19 & 0.41 & 0.61 & -- \\
D-DiT & SD-VAE & 2.0B & 56 & 0.97 & 0.80 & 0.54 & 0.76 & 0.32 & 0.50 & 0.65 & -- \\
MF-1 & SigLIP2+RAE & 1.6B & 128 & \textbf{0.99} & 0.92 & 0.73 & 0.90 & 0.81 & 0.58 & 0.821 & 83.44 \\
JUICE-2B-DINO & WebSSL-DINO+RAE & 2.1B & 50 & \textbf{0.99} & \textbf{0.95} & 0.81 & \textbf{0.93} & \textbf{0.85} & 0.78 & 0.883 & 84.38 \\
JUICE-2B-SigLIP2 & SigLIP2+RAE & 2.1B & 50 & \textbf{0.99} & 0.93 & 0.78 & 0.91 & \textbf{0.85} & 0.73 & 0.866 & 85.22 \\
\rowcolor{oursbg}PITA (Ours) & \textbf{None} & 2.1B & \textbf{25} & \textbf{0.99} & 0.93 & \textbf{0.82} & 0.92 & 0.84 & \textbf{0.81} & \textbf{0.886} & \textbf{85.38} \\
\bottomrule
\end{tabular}}
\footnotesize
\renewcommand{\arraystretch}{1.08}
\autosettabcolsep{\footnotesize}{22}{\genevalbody}
\genevalbody
\end{table}

\subsection{Training Objectives}
\label{sec:method_train}

We train PITA end-to-end by combining stabilized multimodal flow matching, bidirectional dual-teacher representation alignment, and detached discrete text readout supervision.

\textbf{Multimodal flow matching.}
Over noisy target tokens, we minimize the continuous velocity matching loss,
\begin{equation}
  \mathcal{L}_{\text{FM}} =
  \mathbb{E}\!\left[
    \|\hat{\mathbf{v}}_I - \mathbf{v}_I^{\star}\|_2^2
    + \lambda_T\,\|\hat{\mathbf{v}}_T - \mathbf{v}_T^{\star}\|_2^2
  \right],
\label{eq:fm_loss}
\end{equation}
stabilized for unified raw-pixel modeling through three coupled mechanisms.

\emph{Resolution-aware time shifting.}
Because raw pixel patches contain high spatial redundancy, uniform timestep sampling under-trains the high-noise regime that governs global layout~\citep{li2026jit}.
We therefore apply a resolution-aware time shift $t_{\text{shift}}$~\citep{li2026juice,tao2026mf1} whose shift factor $\alpha$ scales with image resolution as detailed in~\cref{app:method_train}, stabilizing both native training and zero-shot resolution extrapolation.

\emph{Single-pass guided flow.}
Standard two-pass classifier-free guidance~\citep{ho2022cfg} doubles inference cost and extrapolates off the bounded RGB manifold in raw pixel space, causing color overshoot at large guidance scales~\citep{chung2025cfgpp}.
Unlike two-stage guidance distillation~\citep{meng2023distillation}, we embed guidance directly into end-to-end training by conditioning $f_\theta$ on a guidance scale $\omega \ge 1$ and replacing $\mathbf{v}_I^\star$ on guided text-to-image batches with an online EMA-guided target~\citep{geng2025meanflow},
\begin{equation}
\mathbf{v}_I^{\mathrm{cfg}}(\omega) = \mathbf{v}_I^\star + (\omega - 1)\bigl(\hat{\mathbf{v}}_{\theta^-}(\mathbf{z}_I, \mathbf{x}_T) - \hat{\mathbf{v}}_{\theta^-}(\mathbf{z}_I, \varnothing)\bigr),
\label{eq:cfg_target}
\end{equation}
where $\hat{\mathbf{v}}_{\theta^-}$ denotes the velocity induced by the EMA weights $\theta^-$.
On unguided and null-prompt batches with $\omega = 1$, this target reduces identically to the conditional velocity $\mathbf{v}_I^\star$.
As shown in Lemma~\ref{prop:cfg_unbiased}, minimizing this objective recovers exact two-pass guidance when $\hat{\mathbf{v}}_{\theta^-}$ matches the marginal velocity field, while enabling single-pass generation that halves inference NFE and empirically suppresses high-scale pixel overshoot as verified in~\cref{tab:app_cfg_overshoot}.

\emph{High-noise text grounding.}
Without a frozen semantic vision encoder, a raw-pixel backbone can bypass visual perception during understanding if small text noise scales $\sigma_T$ leave noisy states $\mathbf{z}_T$ close to their clean token embeddings.
Raising $\sigma_T$ relative to token embedding separation suppresses this text-only shortcut and strengthens visual grounding, as formalized in Theorem~\ref{thm:high_noise_grounding}, while inversely scaling $\lambda_T$ with text noise variance keeps multimodal gradients balanced.

\begin{figure}[!t]
\centering
\includegraphics[width=\textwidth]{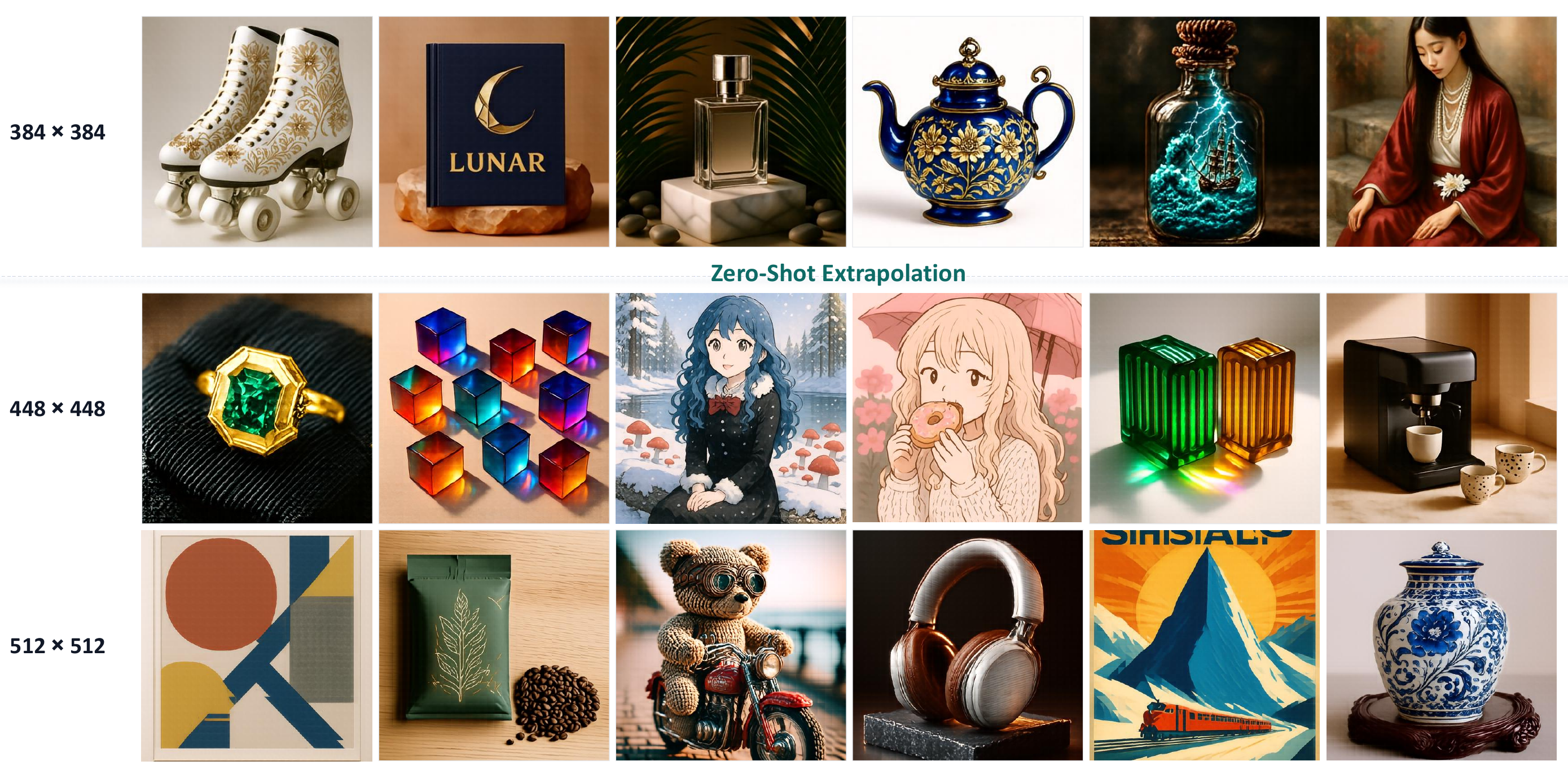}
\caption{\textbf{Qualitative text-to-image results across multiple resolutions.}}
\label{fig:qual_t2i}
\end{figure}

\textbf{Middle-layer dual-teacher bidirectional alignment.}
Training a unified raw-pixel model without external visual codecs raises three problems that existing representation alignment does not resolve.
First, standard REPA~\citep{yu2025repa,yu2025pixeldit} supervises only noisy generation inputs, leaving the clean image pathway used for visual understanding unaligned.
Second, aligning to a single vision teacher reproduces the single-encoder split between spatial geometry and vision-language semantics.
Third, supervising layers close to the output interferes with high-frequency pixel generation.

We address all three with Dual Bi-REPA, which internalizes complementary priors from frozen DINOv2~\citep{oquab2023dinov2} and SigLIP2~\citep{tschannen2025siglip2} teachers into a single middle Transformer layer across both noisy and clean image pathways.
For each patch $n$, we unit-normalize both teacher features onto a shared sphere and project the middle-layer visual state $\mathbf{s}_{I,n}^{\text{mid}}$ through a lightweight MLP $g_\phi$,
\begin{equation}
\begin{aligned}
  \mathbf{f}_n = \frac{1}{\sqrt{2}}\Big[
    \frac{\mathbf{f}_{\text{DINO},n}}{\|\mathbf{f}_{\text{DINO},n}\|_2} \;\Big\|\;
    \frac{\mathbf{f}_{\text{SigLIP2},n}}{\|\mathbf{f}_{\text{SigLIP2},n}\|_2}
  \Big], \ \ \
  \hat{\mathbf{f}}_n = \frac{g_\phi(\mathbf{s}_{I,n}^{\text{mid}})}{\|g_\phi(\mathbf{s}_{I,n}^{\text{mid}})\|_2},
\end{aligned}
\label{eq:dual_target}
\end{equation}
where $\|$ denotes feature concatenation.
We supervise $\hat{\mathbf{f}}_n$ via cosine alignment on both pathways,
\begin{equation}
  \mathcal{L}_{\text{Bi-REPA}} =
  \lambda_{\text{gen}}\,\mathbb{E}_{\mathbf{t}_I > \mathbf{0}}\!\left[1 - \langle\hat{\mathbf{f}}_n, \mathbf{f}_n\rangle\right]
  + \lambda_{\text{clean}}\,\mathbb{E}_{\mathbf{t}_I = \mathbf{0}}\!\left[1 - \langle\hat{\mathbf{f}}_n, \mathbf{f}_n\rangle\right],
\label{eq:birepa}
\end{equation}
averaged over all $N$ patches.
Anchoring both teachers at one middle layer drives early blocks to abstract raw pixels into a unified geometric and semantic representation while leaving deeper blocks free to recover sharp RGB detail, and both teachers and $g_\phi$ are completely removed at inference.

\textbf{Readout supervision and total objective.}
Following~\citet{hu2026elf}, we train the text readout head $H_T$ on detached backbone states using a token-level cross-entropy loss $\mathcal{L}_{\text{CE}}$, preventing discrete classification gradients from perturbing the continuous flow trunk.
The total training objective combines all three terms,
\begin{equation}
  \mathcal{L} = \mathcal{L}_{\text{FM}} + \mathcal{L}_{\text{Bi-REPA}} + \lambda_{\text{CE}}\,\mathcal{L}_{\text{CE}},
\label{eq:total_loss}
\end{equation}
with all loss weights and optimization schedules detailed in~\cref{app:setup}.

\begin{table}[!t]
\centering
\caption{\textbf{Visual understanding across eight standard benchmarks.} Best scores without LLM initialization are in \textbf{bold}; ``--'' denotes unreported scores.}
\label{tab:vqa_main}
\def\vqabody{\begin{tabular}{@{}llccccccccc@{}}
\toprule
\textbf{Model} & \textbf{Vis.\ Enc.} & \textbf{Params} & \textbf{VQAv2} & \textbf{SQA} & \textbf{POPE} & \textbf{OK-VQA} & \textbf{MMB} & \textbf{AI2D} & \textbf{MME-P} & \textbf{GQA} \\
\midrule
\multicolumn{11}{@{}l}{\textcolor{black!65}{\textit{Unified Models with Pretrained LLM Initialization}}} \\
Show-o & MAGVIT-v2 & 1.3B & 69.4 & -- & 80.0 & -- & -- & -- & 1097.2 & 58.0 \\
Janus & SigLIP & 1.3B & 77.3 & -- & 87.0 & -- & 69.4 & -- & 1338.0 & 59.1 \\
JanusFlow & SigLIP & 1.3B & 79.8 & -- & 88.0 & -- & 74.9 & -- & 1333.1 & 60.3 \\
Janus-Pro-1B & SigLIP & 1.5B & -- & -- & 86.2 & -- & 75.5 & -- & 1444.0 & 59.3 \\
Show-o2 & 3D-VAE+Sig. & 1.5B & -- & -- & 83.0 & -- & 67.4 & 69.0 & 1450.9 & 60.0 \\
Harmon & MAR-VAE & 1.5B & -- & -- & 87.6 & -- & 65.5 & -- & 1155.0 & 58.9 \\
FUDOKI & SigLIP & 1.5B & -- & -- & 86.1 & -- & 73.9 & -- & 1485.4 & 57.6 \\
\addlinespace[2pt]\midrule\addlinespace[2pt]
\multicolumn{11}{@{}l}{\textcolor{black!65}{\textit{Unified Models without Pretrained LLM Initialization}}} \\
Muddit & Meissonic VQ & 1.0B & 68.2 & -- & -- & -- & -- & -- & -- & 57.5 \\
D-DiT & SD-VAE & 2.0B & 60.1 & -- & 84.0 & 25.3 & -- & -- & 1124.7 & 59.2 \\
MF-1 & SigLIP2 & 1.6B & 72.6 & -- & 86.1 & 39.1 & \textbf{67.2} & -- & -- & 58.3 \\
JUICE-2B-DINO & WebSSL-DINO & 2.1B & 68.8 & 73.7 & 82.3 & 28.7 & 55.8 & 31.9 & 960.2 & 55.7 \\
JUICE-2B-SigLIP2 & SigLIP2 & 2.1B & \textbf{73.1} & 80.6 & 84.0 & 33.9 & 66.0 & 34.4 & 1115.7 & 58.6 \\
\rowcolor{oursbg}PITA (Ours) & \textbf{None} & 2.1B & 72.0 & \textbf{81.9} & \textbf{87.6} & \textbf{39.2} & 59.3 & \textbf{46.5} & \textbf{1169.1} & \textbf{59.3} \\
\bottomrule
\end{tabular}}
\small
\renewcommand{\arraystretch}{1.12}
\autosettabcolsep{\small}{20}{\vqabody}
\vqabody
\end{table}

\subsection{Inference and Adaptive Text Decoding}
\label{sec:method_infer}

At inference, PITA operates directly on raw RGB pixels and continuous text states without any external visual encoder or decoder.

\textbf{Single-pass raw-pixel generation.}
For text-to-image generation, we condition $f_\theta$ on clean prompt states at $\mathbf{t}_T = \mathbf{0}$ and the desired guidance scale $\omega$, then integrate the induced velocity $\hat{\mathbf{v}}_I$ from Gaussian noise to clean pixels via Euler steps along the shifted schedule.
Because guidance is internalized inside $f_\theta$, every step requires a single forward evaluation rather than two, and the final state directly yields the generated RGB image with no latent decoding step.

\textbf{Adaptive text decoding.}
For visual understanding, we hold clean image pixels and question prefixes fixed at zero noise and denoise answer slots in parallel using ELF-SDE~\citep{hu2026elf}.
Short-answer VQA converges within a two-step 4-NFE schedule without requiring token locking.
For multi-step open-ended generation such as image captioning, we introduce Manifold-Snap, which exploits our per-token timestep conditioning without retraining.
After an initial warmup window allows global syntax to stabilize, Manifold-Snap uses the detached readout head $H_T$ to identify unlocked slots whose confidence exceeds an annealed threshold, rejects adjacent token duplicates on natural-language tasks, and locks accepted slots directly onto their on-manifold conditional predictions $\hat{\mathbf{x}}_{T,c,\ell}$ at $t_{T,\ell} = 0$ with zero text re-encoding overhead.
Once an EOS token locks, all trailing positions lock as PAD, and decoding exits early as soon as all answer slots are locked, improving quality, fluency, and latency while preserving the single-step stability of Proposition~\ref{prop:sde_decode} on unlocked slots.
On structured planning tasks where repeated consecutive actions are valid, duplicate suppression is disabled.

\textbf{Local editing and coupled planning.}
For local image editing, patches disjoint from the edit mask stay fixed at zero noise throughout sampling, preserving bit-exact source pixels outside edited patches by construction.
Along mask boundaries, unmasked sub-patch pixels are pinned to their forward linear trajectory during intermediate steps, blending lighting smoothly without post-processing pixel replacement.
For coupled spatial planning, visual and textual targets are denoised synchronously under a shared schedule without fixing a modality generation order.
Complete sampling algorithms are provided in~\cref{app:method_infer}, with the exact preservation scope summarized in Remark~\ref{rem:edit_scope}.
\section{Experiments}
\label{sec:experiment}

We first outline the models, training setup, and evaluation protocols in~\cref{sec:exp_setup}, followed by full-scale generation, understanding, and efficiency results in~\cref{sec:exp_main}.
Next, \cref{sec:exp_controlled} compares raw-pixel and frozen-codec paradigms and evaluates pixel-native planning, local editing, and zero-shot extrapolation.
Finally, \cref{sec:exp_ablations} presents component ablations, scaling behavior, and representation analysis.

\begin{table}[!t]
\centering
\caption{\textbf{Default single-GPU inference efficiency on an NVIDIA H200 GPU.} Best values are in \textbf{bold}, $\dagger$ denotes autoregressive token decoding steps, and timings reflect end-to-end execution under each model's default canvas length.}
\label{tab:efficiency}
\footnotesize
\renewcommand{\arraystretch}{1.10}
\setlength{\tabcolsep}{10pt}
\begin{tabular}{lccccccc}
\toprule
\textbf{Model} & \textbf{Res.} & \textbf{Aux.}\,$\downarrow$ & \textbf{Total}\,$\downarrow$ & \textbf{T2I NFE} & \textbf{T2I}\,$\downarrow$ & \textbf{VQA NFE} & \textbf{VQA}\,$\downarrow$ \\
\midrule
Janus-Pro-1B & 384$^2$ & 0.44B & 2.09B & 576\textsuperscript{\dag} & 7.54\,s & AR\textsuperscript{\dag} & 312\,ms \\
MF-1 & 224$^2$ & 0.91B & 2.55B & 128 & 13.49\,s & 32 & 1446\,ms \\
JUICE-2B-DINO & 224$^2$ & 0.81B & 2.91B & 50 & 2.52\,s & 32 & 2429\,ms \\
JUICE-2B-SigLIP2 & 224$^2$ & 0.93B & 3.03B & 50 & 2.57\,s & 32 & 2474\,ms \\
\midrule
PITA 665M & 384$^2$ & \textbf{0.04B} & \textbf{0.70B} & \textbf{25} & \textbf{1.07\,s} & \textbf{4} & \textbf{243\,ms} \\
\rowcolor{oursbg}PITA 2.1B & 384$^2$ & \textbf{0.04B} & 2.22B & \textbf{25} & 1.59\,s & \textbf{4} & 373\,ms \\
\bottomrule
\end{tabular}
\end{table}

\subsection{Experimental Setup}
\label{sec:exp_setup}

\textbf{Models and training.}
We train PITA from scratch in raw pixel space at 199M, 665M, and 2.1B parameters on public datasets without pretrained language models.
All three scales are pretrained at 256$\times$256 on image-text and VQA data. The 2.1B model is then fine-tuned at 384$\times$384.
Unless noted otherwise, all main generation, understanding, efficiency, and editing results use this single 2.1B model with single-pass 25-NFE generation and 4-NFE VQA decoding.
In controlled 199M and 665M studies against frozen-codec latent flows, cross-architecture transfer, and ablations, all models are trained from scratch on identical data under matched batch size, visual tokens, and step budgets, alongside exact training FLOPs.
We run all training and latency measurements on NVIDIA H200 GPUs, totaling about 10,000 GPU hours. Full architecture, data, and training details appear in~\cref{app:train,app:data}.

\textbf{Evaluation and baselines.}
We evaluate text-to-image generation on GenEval~\citep{ghosh2023geneval} and DPG-Bench~\citep{hu2024ella}, visual understanding across eight benchmarks including VQAv2~\citep{goyal2017vqav2}, GQA~\citep{hudson2019gqa}, POPE~\citep{li2023pope}, MME-Perception~\citep{fu2023mme}, MMBench-dev~\citep{liu2024mmbench}, AI2D~\citep{kembhavi2016ai2d}, OK-VQA~\citep{marino2019okvqa}, and ScienceQA-IMG~\citep{lu2022scienceqa}, and open-ended captioning on COCO Karpathy 5k~\citep{lin2014coco,karpathy2015deep}.
We additionally evaluate localized masked editing on PIE-Bench++~\citep{huang2024paralleledits,ju2023pnp}, coupled spatial planning on multi-route JMaze and VSP FrozenLake~\citep{wu2024vsp}, and zero-shot 512$\times$512 resolution extrapolation.
At full scale, we compare PITA against generation-only models~\citep{podell2024sdxl,li2024hunyuandit,esser2024sd3}, unified models initialized from pretrained language models~\citep{xie2025showo,wu2025janus,ma2025janusflow,chen2025januspro,xie2026showo2,wu2025harmon,wang2025fudoki}, and unified models trained from scratch~\citep{swerdlow2025unidisc,shi2025muddit,li2025ddit,tao2026mf1,li2026juice}, spanning external visual tokenizers and encoders~\citep{rombach2022ldm,esser2021vqgan,yu2024magvit2,zhai2023siglip,li2024mar,bai2025meissonic,tschannen2025siglip2,zheng2026diffusion,fan2025webssl}.
In controlled experiments, we compare directly against frozen-codec latent flows built on DINOv2+RAE and SigLIP2+RAE.
All controlled runs, ablations, and local 2.1B evaluations share one harness, while the main-table VQAv2 reports EvalAI test-dev2015 alongside matched local val2014 comparisons in~\cref{app:eval}.

\subsection{Main Results}
\label{sec:exp_main}

\begin{figure}[!t]
\centering
\includegraphics[width=\textwidth]{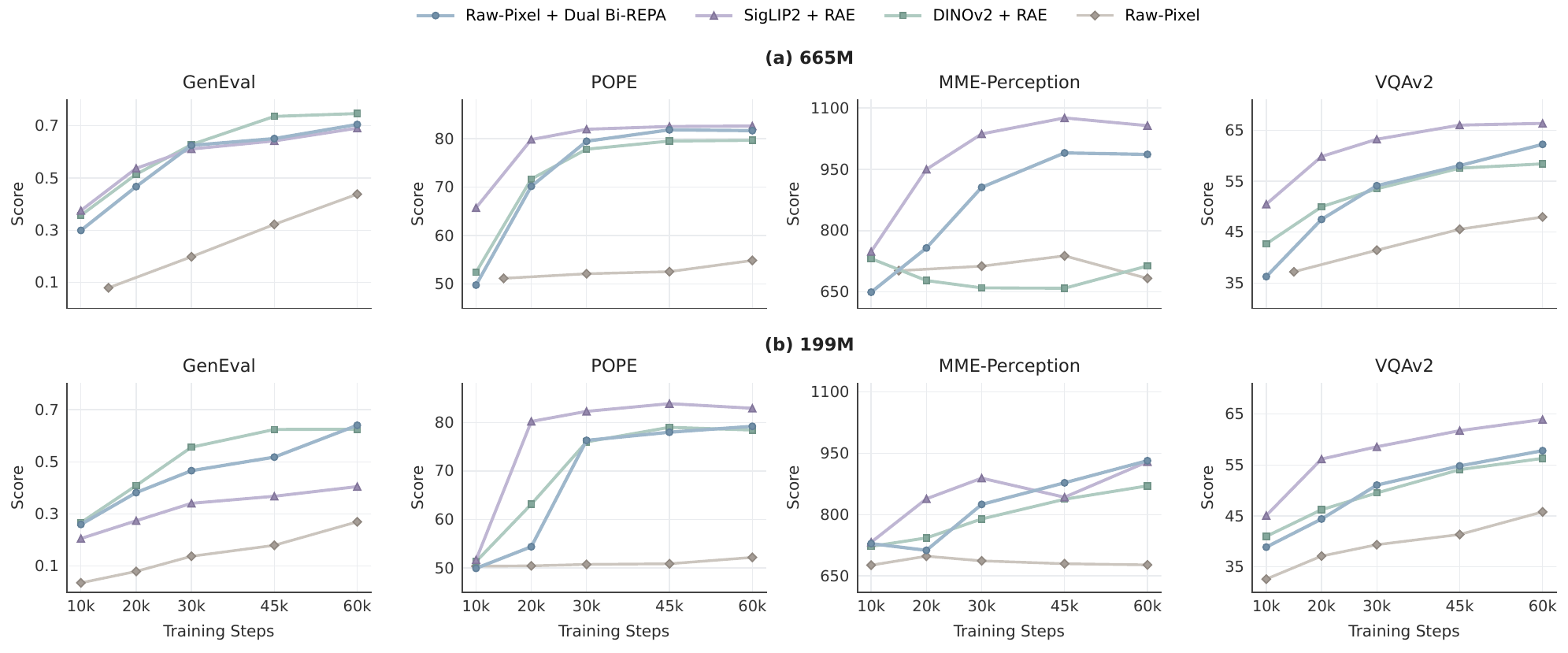}
\caption{\textbf{Controlled paradigm scaling from 10k to 60k steps at the 665M and 199M scales.}}
\label{fig:controlled_scaling}
\end{figure}

\textbf{Text-to-image generation.}
As shown in~\cref{tab:geneval}, PITA achieves 0.886 on GenEval and 85.38 on DPG-Bench without any visual encoder or decoder, matching or surpassing all listed generation-only, LLM-initialized, and latent-flow baselines at half the NFE of JUICE-2B.
In particular, it achieves strong counting at 0.82 and attribute binding at 0.81.
Combining $x$-prediction with resolution-aware time shifting and single-pass guided training preserves fine local details and accurate multi-object composition directly in native 384$\times$384 pixel space, as shown in~\cref{fig:qual_t2i}. Additional qualitative results are shown in~\cref{app:qualitative}.

\textbf{Visual understanding.}
\Cref{tab:vqa_main} presents visual understanding results across eight benchmarks using 4-NFE decoding.
Without sacrificing generation quality, PITA outperforms JUICE-2B-DINO across all eight benchmarks, surpasses JUICE-2B-SigLIP2 on six of them, and achieves the best performance among unified models without LLM initialization on six benchmarks.
PITA also matches LLM-initialized unified models on GQA and POPE while surpassing Show-o and Harmon on MME-Perception.
These perception gains come from middle-layer dual-teacher alignment and direct raw-pixel inputs, whereas the remaining gap to LLM-initialized models on knowledge-heavy benchmarks such as MMBench reflects training from scratch without a pretrained language model.

\textbf{Inference efficiency.}
In~\cref{tab:efficiency}, removing external visual codecs cuts auxiliary parameters from 0.81B--0.93B to 0.04B and total deployed parameters from 2.55B--3.03B to 2.22B.
Under default budgets, PITA 2.1B runs 1.6$\times$ faster than JUICE-2B and 8.5$\times$ faster than MF-1 on generation, and 6.5$\times$--6.6$\times$ faster than JUICE-2B and 3.9$\times$ faster than MF-1 on VQA.
At 665M, PITA also runs faster than autoregressive Janus-Pro-1B on both tasks with one-third the total parameters.
As detailed in~\cref{app:extrapolation}, removing the visual codec accounts for the parameter savings and eliminates encoder overhead, keeping PITA's VQA latency comparable to or lower than that of JUICE-2B at equal NFE.
End-to-end speedups come primarily from halving generation NFE through single-pass CFG and decoding VQA in 4 NFE.

\subsection{Controlled Paradigm Comparison}
\label{sec:exp_controlled}

\begin{figure}[!t]
\centering
\includegraphics[width=\textwidth]{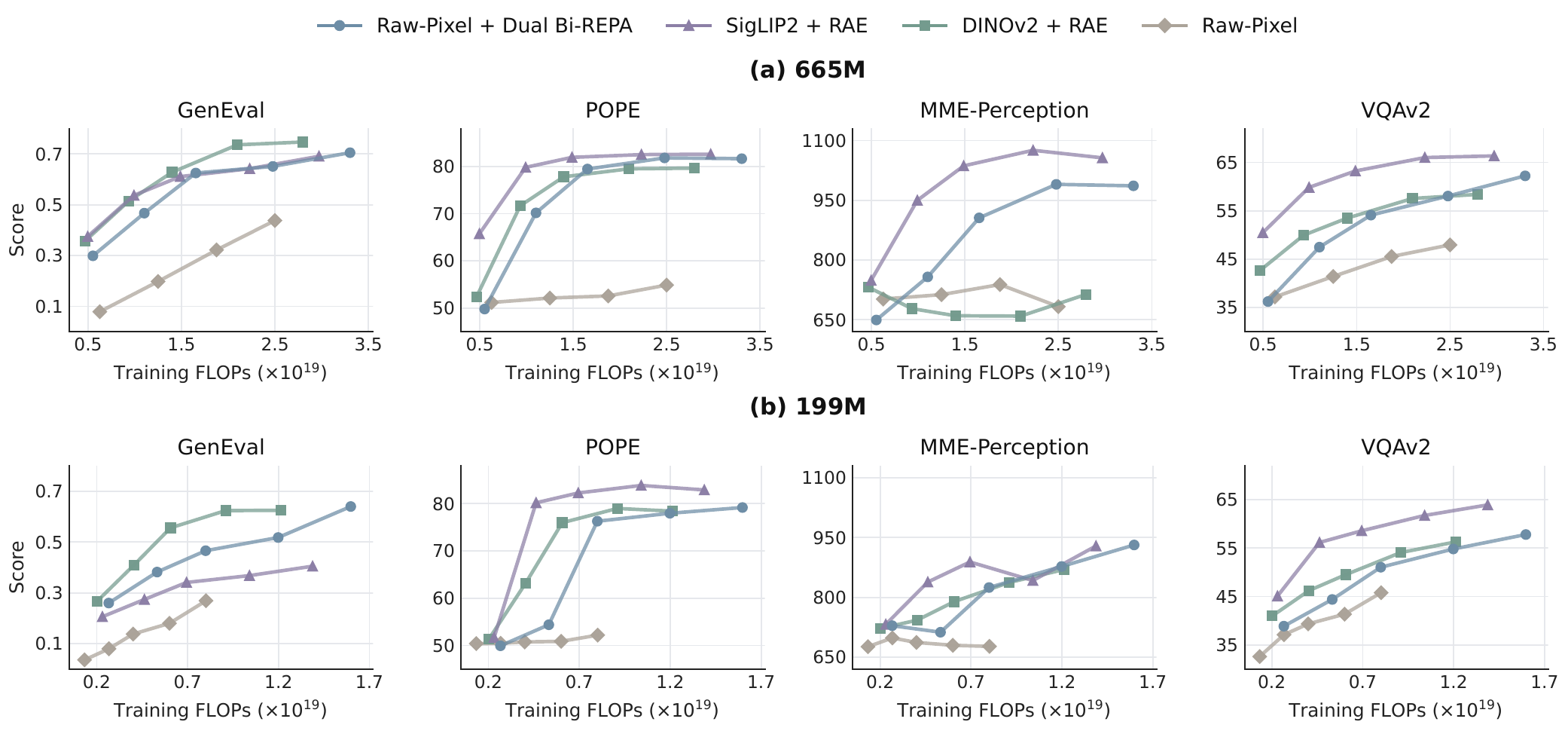}
\caption{\textbf{Controlled paradigm dynamics versus exact training FLOPs at the 665M and 199M scales.}}
\label{fig:controlled_flops}
\end{figure}

\textbf{Modality trade-offs and training scaling.}
\Cref{fig:controlled_scaling}a compares RAE-based latent flows against raw-pixel models at the 665M trunk scale from 10k to 60k steps under identical data, batch size, and visual token budgets, and~\cref{fig:controlled_flops}a shows the same trajectories against exact training FLOPs accounting for teacher and EMA forwards in~\cref{app:fairness}.
Freezing the visual encoder and decoder adds heavy auxiliary parameters and creates a persistent modality trade-off: DINOv2 + RAE favors generation yet stalls on MME-Perception, whereas SigLIP2 + RAE leads in understanding at the cost of weaker generation.
Without alignment, Raw-Pixel fails even at 60k steps, whereas Raw-Pixel + Dual Bi-REPA makes unified pixel-space modeling viable with zero external visual codecs and fewer than half the deployed parameters.
By 60k steps, it overtakes SigLIP2 + RAE on GenEval, closely approaches it on POPE, and surpasses DINOv2 + RAE across all three understanding benchmarks under both step and FLOPs budgets.

\textbf{Effect of backbone scale.}
Comparing~\cref{fig:controlled_scaling}b with~\cref{fig:controlled_scaling}a and~\cref{fig:controlled_flops}b with~\cref{fig:controlled_flops}a shows how codec overhead shifts with model scale.
At 199M, the frozen encoder and decoder account for roughly 80\% of deployed parameters in the RAE baselines, yet SigLIP2 + RAE struggles on compositional generation while DINOv2 + RAE stalls on understanding.
By 60k steps, Raw-Pixel + Dual Bi-REPA surpasses both RAE baselines on GenEval and MME-Perception with roughly one-fifth the deployed parameters.
Scaling the trunk from 199M to 665M improves Raw-Pixel + Dual Bi-REPA across all four benchmarks, narrows its POPE and VQAv2 gaps to SigLIP2 + RAE, and widens its understanding lead over DINOv2 + RAE, consistent with our full-scale 2.1B results in~\cref{sec:exp_main}.

\textbf{Cross-architecture transfer.}
To test whether Dual Bi-REPA generalizes beyond raw pixels, \cref{tab:transfer} applies the same objective to both frozen RAE backbones at the 665M scale over 30k steps.
On DINOv2 + RAE, Dual Bi-REPA produces a large gain on MME-Perception and improves GenEval and DPG-Bench, with only a slight drop on POPE.
This gain comes from the SigLIP2 teacher supplying semantic supervision that the geometry-oriented DINOv2 latents lack.
On SigLIP2 + RAE, it improves GenEval, DPG-Bench, and POPE, but causes a sharp drop on MME-Perception.
Because the frozen SigLIP2 encoder already compresses images into semantic latents, aligning the flow trunk to geometric DINOv2 features creates a tension between fixed semantic inputs and geometric supervision, hurting fine-grained perception.
Overall, Dual Bi-REPA transfers across both latent and pixel backbones.
Applying it directly to raw pixels avoids this pre-compressed latent bottleneck and achieves balanced generation and understanding without external visual codecs.

\begin{table}[!t]
\centering
\caption{\textbf{Cross-architecture transfer of Dual Bi-REPA to frozen RAE backbones at 665M.} Better scores within each backbone pair at 30k steps are in \textbf{bold}.}
\label{tab:transfer}
\footnotesize
\renewcommand{\arraystretch}{1.08}
\setlength{\tabcolsep}{4pt}
\begin{tabular*}{\columnwidth}{@{\extracolsep{\fill}}lcccc@{}}
\toprule
\textbf{RAE Backbone} & \textbf{GenEval}\,$\uparrow$ & \textbf{DPG}\,$\uparrow$ & \textbf{POPE}\,$\uparrow$ & \textbf{MME-P}\,$\uparrow$ \\
\midrule
Frozen DINOv2 + RAE & 0.628 & 71.3 & \textbf{77.8} & 660.2 \\
\quad + Dual Bi-REPA & \textbf{0.636} & \textbf{72.9} & 75.5 & \textbf{750.2} \\
\midrule
Frozen SigLIP2 + RAE & 0.611 & 72.9 & 81.9 & \textbf{1036.4} \\
\quad + Dual Bi-REPA & \textbf{0.664} & \textbf{75.5} & \textbf{82.9} & 810.9 \\
\bottomrule
\end{tabular*}
\end{table}

\begin{figure}[!t]
\centering
\includegraphics[width=\textwidth]{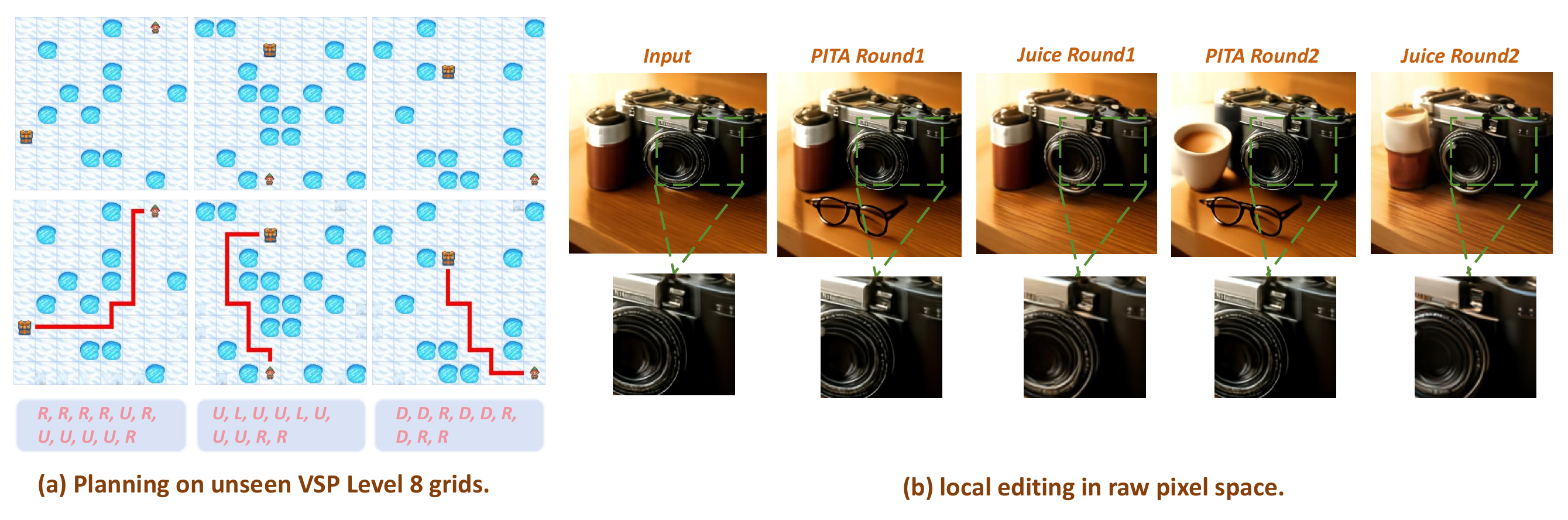}
\caption{\textbf{(a) Planning on unseen VSP Level 8 grids.} \textbf{(b) Local editing in raw pixel space.}}
\label{fig:vsp_and_editing}
\end{figure}

\textbf{Order-free coupled spatial planning.}
Following JUICE, we fine-tune our 2.1B model on multi-route JMaze and VSP FrozenLake, with results presented in~\cref{tab:planning} and~\cref{fig:vsp_and_editing}a.
Under the same 16-call budget, coupled pixel-and-text sampling far outperforms independent and text-first decoding on both benchmarks and closely matches hand-ordered image-first decoding without fixing a generation order.
On in-distribution JMaze, coupled PITA surpasses JUICE-DINO and matches JUICE-SigLIP2 closely. On unseen VSP Level 8 grids, coupled PITA outperforms JUICE-SigLIP2 by a wide margin with high visual validity, text accuracy, and joint consistency.
As broken down in~\cref{tab:app_vsp_breakdown}, this gain closes the visual-to-text drop of JUICE-SigLIP2 on long consecutive repeated-move runs~\citep{li2026juice}, with adjacent duplicate suppression disabled so valid repeated actions stay intact.

\begin{table}[!htbp]
\centering
\caption{\textbf{Coupled spatial planning on JMaze and VSP FrozenLake.} Best results are in \textbf{bold}, and ``--'' denotes scores not reported in the original paper.}
\label{tab:planning}
\small
\renewcommand{\arraystretch}{1.12}
\setlength{\tabcolsep}{10pt}
\begin{tabular}{@{}lccccc@{}}
\toprule
 & \multicolumn{2}{c}{\textbf{JMaze $J$ (\%)}} & \multicolumn{3}{c}{\textbf{VSP Success (\%)}} \\
\cmidrule(lr){2-3}\cmidrule(lr){4-6}
\textbf{Model / Sampling} & \textbf{ID} & \textbf{OOD} & \textbf{Lv3-6} & \textbf{Lv7} & \textbf{Lv8} \\
\midrule
JUICE-DINO (Coupled) & 81.7 & -- & -- & -- & -- \\
JUICE-SigLIP2 (Coupled) & \textbf{93.7} & -- & 99.8 & 94.0 & 69.0 \\
\midrule
PITA (Indep.) & 45.6 & 74.6 & 99.5 & 94.0 & 88.0 \\
PITA (Text$\to$Img) & 50.6 & 81.0 & 99.5 & 94.0 & 88.0 \\
PITA (Img$\to$Text) & 93.6 & \textbf{95.1} & \textbf{100.0} & \textbf{99.0} & \textbf{97.0} \\
\rowcolor{oursbg}PITA (Coupled) & 93.6 & \textbf{95.1} & 99.8 & 98.0 & \textbf{97.0} \\
\bottomrule
\end{tabular}
\end{table}

\begin{table}[!htbp]
\centering
\caption{\textbf{Background preservation in local editing on PIE-Bench++.} Best results across 161 local-mask scenes are in \textbf{bold}.}
\label{tab:pie_bench}
\small
\renewcommand{\arraystretch}{1.12}
\setlength{\tabcolsep}{10pt}
\begin{tabular}{@{}lccccc@{}}
\toprule
 & \multicolumn{3}{c}{\textbf{Background}} & \multicolumn{2}{c}{\textbf{Out-of-Patch}} \\
\cmidrule(lr){2-4}\cmidrule(lr){5-6}
\textbf{Model} & \textbf{PSNR}\,$\uparrow$ & \textbf{LPIPS}\,$\downarrow$ & \textbf{SSIM}\,$\uparrow$ & \textbf{LPIPS}\,$\downarrow$ & \textbf{Exact}\,$\uparrow$ \\
\midrule
JUICE-SigLIP2 & 21.23 & 0.0875 & 0.640 & 0.0518 & 0\% \\
JUICE-DINO & 22.05 & 0.0732 & 0.683 & 0.0416 & 0\% \\
\midrule
\rowcolor{oursbg}PITA (Ours) & \textbf{29.17} & \textbf{0.0394} & \textbf{0.928} & \textbf{0.0000} & \textbf{100\%} \\
\bottomrule
\end{tabular}
\end{table}

\textbf{Local editing and zero-shot extrapolation.}
Operating directly in pixel space lets PITA pin every patch disjoint from the edit mask at $t_I = 0$, keeping unedited patches bit-exact without post-hoc pixel replacement.
On PIE-Bench++, using 40 single-pass steps at $\alpha = 3.5$ with sub-patch trajectory pinning, \cref{tab:pie_bench} shows that a single unified PITA model outperforms both JUICE-2B baselines on all native background preservation metrics without edit-specific fine-tuning.
Mask-straddling boundary patches are denoised jointly under sub-patch guidance to blend smoothly across the edit border, yielding finite whole-background PSNR alongside 100\% out-of-patch exactness.
As verified in~\cref{tab:app_pie_pasteback}, sub-patch guidance improves background preservation over patch-only pinning while achieving the highest whole-image CLIP alignment and competitive edit-region CLIP scores.
By contrast, native frozen RAE codecs lose fine detail and accumulate blur across multi-round edits, as shown in~\cref{fig:vsp_and_editing}b.
Without a fixed-resolution visual codec, PITA further extrapolates zero-shot to 512$\times$512 resolution and unseen aspect ratios by adjusting the time shift, as detailed in~\cref{app:extrapolation}.

\begin{figure}[!t]
\centering
\includegraphics[width=\textwidth]{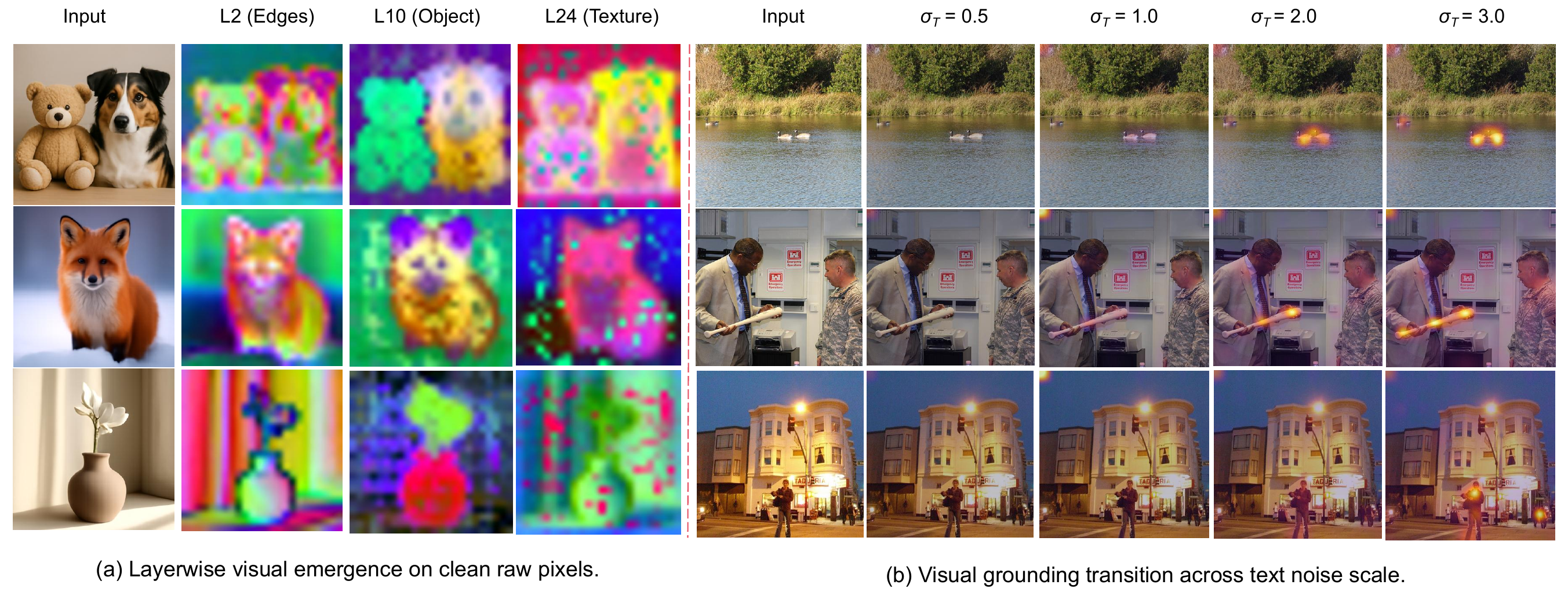}
\caption{\textbf{(a)} Layerwise patch features on clean raw pixels. \textbf{(b)} Cross-modal attention maps across text noise scales $\sigma_T$.}
\label{fig:mechanisms}
\end{figure}

\begin{figure}[!htbp]
  \centering
  \begin{minipage}[c]{0.49\textwidth}
    \centering
    \includegraphics[width=\linewidth]{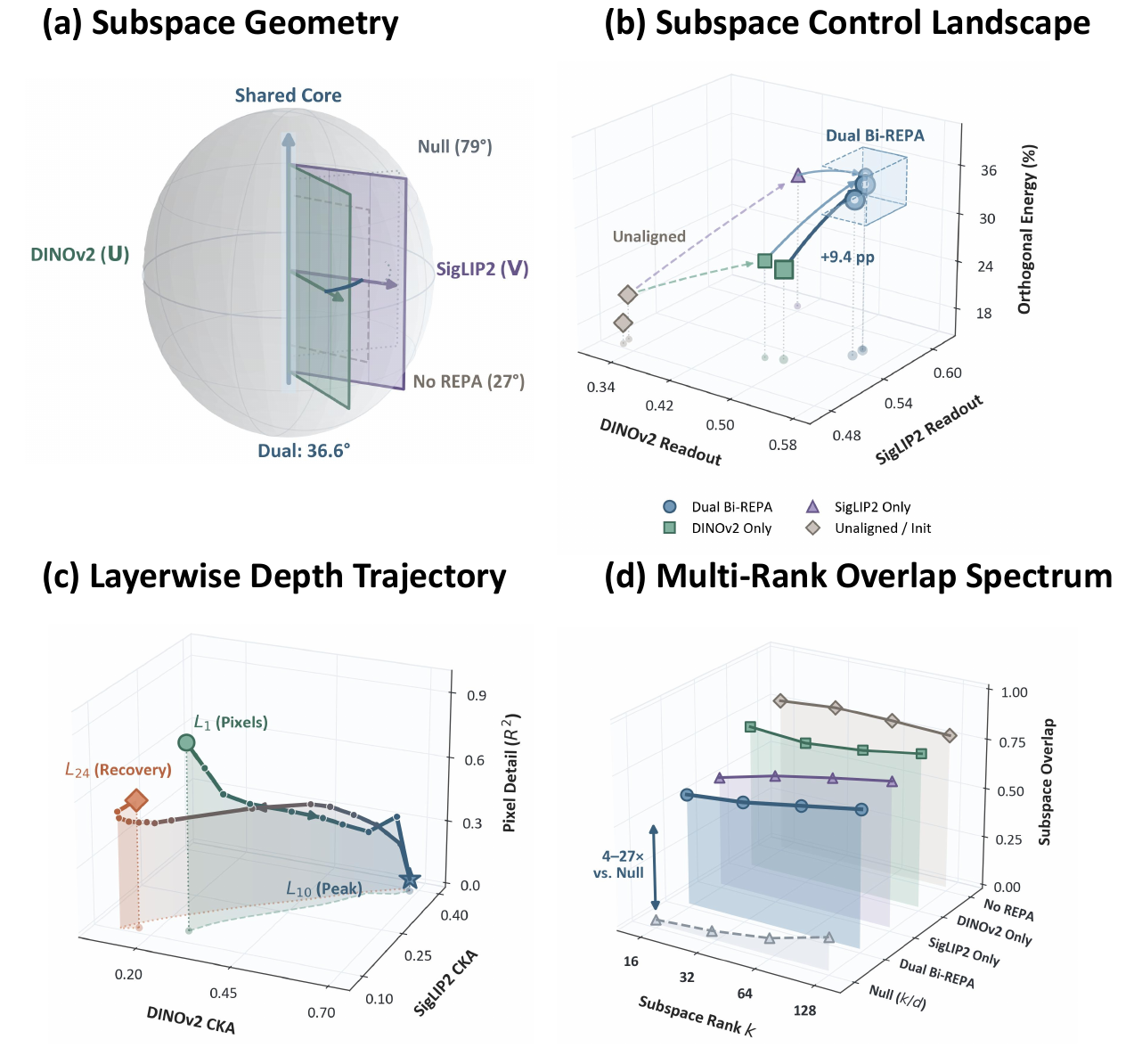}
    \captionof{figure}{\textbf{3D mechanistic analysis of internal representations in PITA.}}
    \label{fig:mechisms}
  \end{minipage}%
  \hfill
  \begin{minipage}[c]{0.48\textwidth}
    \centering
    \captionof{table}{\textbf{Controlled ablations on the 665M raw-pixel model at 30k steps.} Best results are in \textbf{bold}, and the default setting is shaded.}
    \label{tab:ablate_665m}
    \small
    \renewcommand{\arraystretch}{1.12}
    \setlength{\tabcolsep}{5pt}
    \resizebox{\linewidth}{!}{%
    \begin{tabular}{@{}lccc@{}}
    \toprule
    \textbf{Configuration} & \textbf{DPG}\,$\uparrow$ & \textbf{VQAv2}\,$\uparrow$ & \textbf{POPE}\,$\uparrow$ \\
    \midrule
    \rowcolor{oursbg}PITA, Dual Bi-REPA & \textbf{70.0} & 56.7 & \textbf{80.4} \\
    \midrule
    \multicolumn{4}{@{}l}{\textit{Pathway symmetry, fixed Dual $L_8$}} \\
    Noisy only, 0.5 / 0.0 & 69.5 & 49.0 & 67.7 \\
    Strong noisy, 1.0 / 0.0 & 69.9 & 47.3 & 66.0 \\
    Clean only, 0.0 / 0.5 & 20.9 & 57.2 & 78.9 \\
    \midrule
    \multicolumn{4}{@{}l}{\textit{Alignment teacher and target depth}} \\
    No REPA & 45.3 & 44.5 & 53.0 \\
    DINOv2 $L_8$, bi. & 67.2 & 53.9 & 78.8 \\
    SigLIP2 $L_8$, bi. & 68.5 & 57.3 & 80.2 \\
    DINO $L_7$ + SigLIP2 $L_{12}$, bi. & 69.4 & \textbf{57.4} & 79.3 \\
    \midrule
    \multicolumn{4}{@{}l}{\textit{Raw-pixel flow and text-interface components}} \\
    w/o Bi-PiT, linear patchify & 69.9 & 54.7 & 79.9 \\
    w/o 1-Pass CFG, unguided & 60.2 & 54.6 & 79.9 \\
    w/o $t_{\text{shift}}$ & 65.8 & 56.5 & 80.1 \\
    Zero-T5, learned table & 62.5 & 47.7 & 53.2 \\
    \bottomrule
    \end{tabular}}
  \end{minipage}
\end{figure}
\FloatBarrier

\subsection{Ablations and Representation Analysis}
\label{sec:exp_ablations}

\textbf{Bidirectional dual-teacher alignment.}
The top two blocks of~\cref{tab:ablate_665m} ablate alignment pathway symmetry, teacher choice, and supervision depth at 665M.
With fixed dual teachers at $L_8$, noisy-only supervision preserves generation but severely degrades VQAv2 and POPE even when its weight is doubled, whereas clean-only supervision preserves understanding but collapses generation on DPG-Bench.
Removing alignment altogether hurts all three metrics.
Under bidirectional supervision, DINOv2 alone is weaker across tasks, SigLIP2 alone strengthens understanding at the cost of generation, and splitting teachers across $L_7$ and $L_{12}$ lowers DPG-Bench and POPE.
Applying both teachers bidirectionally at $L_8$ achieves the best unified balance across generation and understanding with zero inference overhead.

\textbf{Raw-pixel flow and text-interface components.}
The lower block of~\cref{tab:ablate_665m} ablates the remaining flow-training and interface components on the same 665M backbone.
Evaluating unguided sampling without single-pass CFG or removing time shifting $t_{\text{shift}}$ sharply degrades DPG-Bench while leaving understanding largely intact, confirming that both are essential to stabilize raw-pixel generation.
In Zero-T5, replacing frozen Flan-T5-Small embeddings with a learned table removes all pretrained weights at inference. Basic alignment still emerges, though pretrained text embeddings remain valuable for prompt binding and understanding.
Replacing the bidirectional pixel interface with linear patch projections keeps DPG-Bench comparable while clearly degrading VQAv2, confirming the value of noise-gated sub-pixel encoding on clean inputs.

\textbf{Confidence-gated parallel text decoding.}
\Cref{tab:ablate_decode} compares parallel text decoding strategies on COCO Karpathy 5k under a 16-step budget at equal CFG.
Standard ODE integration collapses on open-ended captioning, whereas ELF-SDE restores fluency at full-step latency.
Full-Clamping at $\tau = 0$ raises CIDEr over ELF-SDE, but prematurely locks repeated adjacent tokens and sharply inflates generative perplexity.
In contrast, Manifold-Snap waits until global syntax stabilizes, locks high-confidence slots onto their clean predictions without adjacent duplicates, locks trailing positions as PAD after EOS, and exits early once all answer slots are locked, achieving the lowest latency at 1534\,ms, highest CIDEr at 65.1, and lowest generative perplexity at 36.9. Additional ablations and statistical tests appear in~\cref{app:ablate_full}.

\begin{figure}[!t]
\centering
\includegraphics[width=\textwidth]{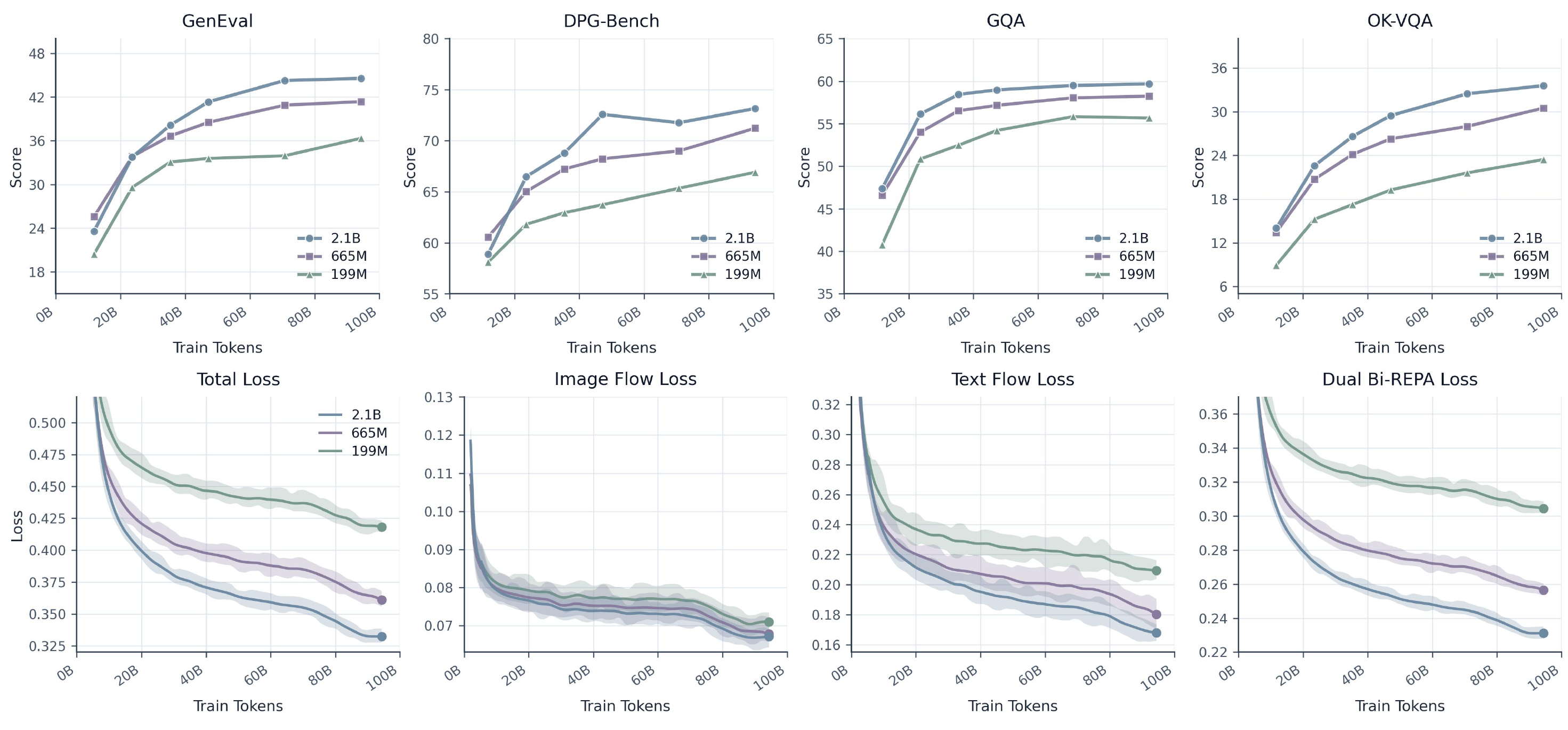}
\caption{\textbf{Scaling behavior of PITA.}}
\label{fig:scaling}
\end{figure}

\textbf{Scaling behavior.}
\Cref{fig:scaling} tracks Stage-1 pretraining across 199M, 665M, and 2.1B backbones over 94.4B matched tokens.
All four training losses, including total, image flow, text flow, and Dual Bi-REPA, decrease smoothly and separate monotonically with model scale, with the widest gaps on text flow and representation alignment.
Downstream performance follows the same trend across generation and understanding, with the 2.1B model achieving the largest margins on compositional generation and knowledge-intensive VQA while continuing to improve through the end of pretraining.

\begin{table}[!htbp]
\centering
\caption{\textbf{Parallel text decoding ablation on COCO Karpathy 5k.} Evaluated under a 16-step budget on the pretrained 2.1B backbone, with best results in \textbf{bold}.}
\label{tab:ablate_decode}
\small
\renewcommand{\arraystretch}{1.10}
\setlength{\tabcolsep}{12pt}
\begin{tabular}{@{}lccc@{}}
\toprule
\textbf{Decoding Strategy} & \textbf{Latency}\,$\downarrow$ & \textbf{CIDEr}\,$\uparrow$ & \textbf{Gen-PPL}\,$\downarrow$ \\
\midrule
Standard ODE & 2131\,ms & 7.2 & 54.4 \\
ELF-SDE & 2139\,ms & 59.0 & 41.2 \\
Full-Clamping ($\tau = 0$) & 2219\,ms & 63.3 & 58.4 \\
\rowcolor{oursbg}Manifold-Snap (Ours) & \textbf{1534\,ms} & \textbf{65.1} & \textbf{36.9} \\
\bottomrule
\end{tabular}
\end{table}

\textbf{Mechanistic analysis of learned representations.}
Layerwise probing of the 2.1B PITA model shows how a single raw-pixel backbone supports both understanding and generation.
On clean images, alignment to both vision teachers peaks at the middle supervision layer, where patch features group foreground objects as shown in~\cref{fig:mechanisms}a, while deeper layers recover high-frequency pixel detail as illustrated in~\cref{fig:mechisms}.
In~\cref{fig:mechanisms}b, sweeping the text noise scale $\sigma_T$ reveals a sharp visual grounding transition consistent with Theorem~\ref{thm:high_noise_grounding} and~\cref{tab:app_grounding_theory}: small noise allows a text-only shortcut with diffuse attention, whereas larger $\sigma_T$ suppresses this shortcut and focuses attention on foreground objects.
Subspace probes in~\cref{fig:mechisms} and~\cref{app:mechanisms} further show that Dual Bi-REPA forms a shared visual core well above the random baseline $k/d$ while expanding teacher-specific readout directions, confirming that the raw-pixel backbone internalizes complementary geometric and semantic priors directly into a single middle layer.
Finally, same-checkpoint guidance sweeps in~\cref{tab:app_cfg_overshoot} confirm that single-pass guidance avoids the pixel overshoot and prompt-following collapse of two-pass CFG at high guidance scales.
\section{Conclusion}
\label{sec:conclusion}

In this work, we presented PITA, showing that a unified continuous multimodal flow can operate directly on raw pixels without external visual encoders or decoders at inference.
Instead of deploying pretrained vision models as frozen bottlenecks, PITA internalizes their complementary geometric and semantic priors during training, resolving the single-encoder trade-off with fewer deployed parameters and faster single-GPU inference.
Direct pixel modeling also supports capabilities that are difficult to achieve in frozen latent spaces, including patch-exact local editing, order-free spatial planning, and zero-shot resolution scaling.
More broadly, our findings suggest that unified multimodal models do not need to depend on fixed visual codecs, laying the groundwork for simpler, end-to-end native multimodal foundation models.

\section{Limitations and future work}
Because PITA is trained from scratch without a pretrained language backbone, its efficiency gains mainly show up at inference time. Training remains compute-intensive, and the model still lags behind language-initialized counterparts on knowledge- and text-heavy benchmarks. Following prior fixed-canvas continuous multimodal flows~\citep{li2026juice}, our text branch targets single-turn understanding, captioning, and short structured outputs rather than multi-turn dialogue or long-horizon interleaved generation. On the visual side, raw-pixel token counts scale quadratically with spatial resolution. Dual Bi-REPA still relies on frozen vision teachers during training, and our evaluation is currently limited to static images. Moving forward, one could pair raw-pixel flows with chunk-causal decoding~\citep{tao2026mf1} or pretrained language models for open-ended dialogue, introduce adaptive patching for high-resolution images and video, and drop vision teachers in favor of fully self-supervised pixel objectives. Code and model checkpoints will be released upon publication.

\bibliographystyle{plainnat}
\bibliography{main}

\clearpage

\renewcommand{\cftbeforesecskip}{13pt}
\renewcommand{\cftbeforesubsecskip}{8pt}
\renewcommand{\cfttoctitlefont}{\sffamily\titlefont\bfseries\color{nextblue}}
\addto\captionsenglish{\renewcommand{\contentsname}{Appendix for PITA}}
\renewcommand{\contentsname}{Appendix for PITA}
\addtocontents{toc}{\protect\setcounter{tocdepth}{2}}
\appendix
\crefalias{section}{appendix}
\crefalias{subsection}{subappendix}
\crefalias{subsubsection}{subappendix}

{\small
\tableofcontents
}
\clearpage

\section{Preliminaries}
\label{app:prelim}

\subsection{Continuous Flow Matching}
Flow matching~\citep{lipman2023flow,liu2023rectified} learns a continuous-time transport between a clean data distribution $p_{\text{data}}$ and a standard Gaussian prior $\mathcal{N}(\mathbf{0}, \mathbf{I})$.
Consistent with~\cref{sec:method_flow}, we adopt the reverse time convention $t \in [0, 1]$, where $t = 0$ corresponds to clean data $\mathbf{x} \sim p_{\text{data}}$ and $t = 1$ corresponds to Gaussian noise $\boldsymbol{\epsilon} \sim \mathcal{N}(\mathbf{0}, \mathbf{I})$.
Linear interpolation defines a conditional probability path and its exact conditional velocity field as
\begin{equation}
\mathbf{z}_t = (1 - t)\mathbf{x} + t\boldsymbol{\epsilon},
\qquad
\mathbf{v}^\star(\mathbf{z}_t \mid \mathbf{x}) = \frac{\mathrm{d}\mathbf{z}_t}{\mathrm{d}t} = \boldsymbol{\epsilon} - \mathbf{x}.
\label{eq:prelim_path}
\end{equation}
A neural velocity field $\mathbf{v}_\theta(\mathbf{z}_t, t)$ is trained by minimizing the conditional flow-matching objective,
\begin{equation}
\mathcal{L}_{\text{CFM}}(\theta)
= \mathbb{E}_{t,\, \mathbf{x},\, \boldsymbol{\epsilon}}\!\left[\bigl\|\mathbf{v}_\theta(\mathbf{z}_t, t) - (\boldsymbol{\epsilon} - \mathbf{x})\bigr\|_2^2\right].
\label{eq:prelim_cfm}
\end{equation}
Because the conditional squared error is minimized by the conditional expectation, the unique Bayes-optimal solution of~\cref{eq:prelim_cfm} equals the marginal velocity field $\bar{\mathbf{v}}(\mathbf{z}_t, t) = \mathbb{E}[\boldsymbol{\epsilon} - \mathbf{x} \mid \mathbf{z}_t, t]$, which generates the same marginal densities as~\cref{eq:prelim_path}.
At inference, samples are drawn by initializing $\mathbf{z}_1 \sim \mathcal{N}(\mathbf{0}, \mathbf{I})$ and integrating the probability flow ODE backward from $t = 1$ to $t = 0$ along a schedule $1 = t_0 > t_1 > \dots > t_K = 0$,
\begin{equation}
\frac{\mathrm{d}\mathbf{z}_t}{\mathrm{d}t} = \mathbf{v}_\theta(\mathbf{z}_t, t),
\qquad
\mathbf{z}_{t_{s+1}} = \mathbf{z}_{t_s} - (t_s - t_{s+1})\,\mathbf{v}_\theta(\mathbf{z}_{t_s}, t_s).
\label{eq:prelim_ode}
\end{equation}

\subsection{Classifier-free Guidance and $x$-Prediction}
For conditional generation given context $\mathbf{c}$, classifier-free guidance~\citep{ho2022cfg} randomly replaces $\mathbf{c}$ with a null condition $\varnothing$ during training so a single model estimates both conditional and unconditional velocities.
At inference, two-pass guidance combines both predictions with scale $\omega \ge 1$,
\begin{equation}
\mathbf{v}_{\text{cfg}}(\mathbf{z}_t, \mathbf{c}, t; \omega)
= \mathbf{v}_\theta(\mathbf{z}_t, \varnothing, t)
+ \omega\bigl(\mathbf{v}_\theta(\mathbf{z}_t, \mathbf{c}, t) - \mathbf{v}_\theta(\mathbf{z}_t, \varnothing, t)\bigr),
\label{eq:prelim_cfg}
\end{equation}
which doubles the number of forward evaluations per step and motivates our single-pass guided formulation in~\cref{sec:method_train} and Lemma~\ref{prop:cfg_unbiased}.
Finally, instead of regressing noisy velocities directly in high-dimensional spaces, $x$-prediction~\citep{li2026jit} parameterizes a clean-data predictor $\hat{\mathbf{x}}_\theta(\mathbf{z}_t, t)$ and induces the velocity via
\begin{equation}
\hat{\mathbf{v}}_\theta(\mathbf{z}_t, t) = \frac{\mathbf{z}_t - \hat{\mathbf{x}}_\theta(\mathbf{z}_t, t)}{t},
\label{eq:prelim_xpred}
\end{equation}
keeping network outputs on the clean data manifold while remaining equivalent to weighted clean-data regression over the unclamped regime $t \ge t_{\min}$ as detailed in~\cref{app:method_train}.

\section{Related Work}
\label{app:related_work}

\textbf{Unified multimodal models.}
Unified multimodal models integrate visual understanding and image generation within a single framework~\citep{luo2026next}.
Discrete models map images into discrete tokens for autoregressive~\citep{chameleon2024,wang2024emu3} or discrete diffusion and flow modeling~\citep{xie2025showo,swerdlow2025unidisc,shi2025muddit,yang2025mmada,wang2025fudoki}, while Janus~\citep{wu2025janus} and Janus-Pro~\citep{chen2025januspro} decouple the understanding encoder from the generation tokenizer.
Hybrid models pair autoregressive text generation atop pretrained language models with continuous image diffusion or flow~\citep{zhou2025transfusion,ma2025janusflow,wu2025harmon,li2025ddit,xie2026showo2,chen2025blip3o,liu2025tuna}.
Recent raw-pixel hybrid variants including Tuna-2~\citep{liu2026tuna2}, PixelUMM~\citep{wei2026pixelumm}, and concurrent WeGen2~\citep{zhuang2026wegen2} remove external visual codecs by projecting pixel patches into pretrained language backbones with asymmetric autoregressive text and continuous image branches, where WeGen2 focuses on multimodal creation via a sparse mixture-of-transformers architecture with two-pass pixel flow.
Closest to our work, JUICE~\citep{li2026juice} and MF-1~\citep{tao2026mf1} train a symmetric continuous flow-matching Transformer from scratch across both modalities without pretrained language models.
However, their competitive models still rely on frozen image encoders and separate representation decoders at inference, while the raw-pixel baseline explored in JUICE falls far behind its latent counterparts.
In contrast, PITA retains a fully symmetric continuous multimodal flow without pretrained language models or inference-time visual codecs, and brings raw-pixel performance to competitive parity on both generation and understanding.

\textbf{Pixel-space generative models.}
Recent image generation models train diffusion and flow Transformers directly on raw pixels without autoencoders.
JiT~\citep{li2026jit} predicts clean image patches under a shifted noise schedule, PixelDiT~\citep{yu2025pixeldit} adds a pixel-level refinement pathway atop patch tokens, PixelFlow~\citep{chen2025pixelflow} operates across multiple spatial scales, and Pixel MeanFlow~\citep{lu2026pmf} adapts MeanFlow~\citep{geng2025meanflow} for few-step pixel generation.
While manifold-constrained guidance such as CFG++~\citep{chung2025cfgpp} mitigates off-manifold drift during two-pass sampling, guidance distillation~\citep{meng2023distillation,geng2025meanflow} folds guidance into a single forward pass.
Unlike generation-only pixel models, PITA handles both clean visual inputs and noisy generation targets through a bidirectional pixel interface, and embeds single-pass EMA guidance into raw-pixel training to combine half-NFE efficiency with high-guidance manifold stability.

\textbf{Representation alignment.}
REPA~\citep{yu2025repa} accelerates diffusion training without inference overhead by aligning intermediate denoiser features with a frozen vision teacher, a strategy extended to raw-pixel generation in PixelDiT~\citep{yu2025pixeldit} and to multi-teacher pixel supervision in PixelDense~\citep{yang2026pixeldense}.
However, prior alignment methods supervise only noisy generation inputs and leave clean understanding inputs unaligned.
In contrast, Dual Bi-REPA aligns a single middle layer to complementary geometric and semantic teachers across both noisy generation and clean understanding pathways during training, and discards all teachers and projectors at inference.

\textbf{Continuous language flows.}
Diffusion-LM~\citep{li2022diffusionlm} and Embedded Language Flows~\citep{hu2026elf} generate text by denoising continuous token embeddings and mapping the final states to discrete words, an approach extended to multimodal modeling by JUICE~\citep{li2026juice} and MF-1~\citep{tao2026mf1}. Meanwhile, discrete masked diffusion models such as MDLM~\citep{sahoo2024mdlm} and LLaDA~\citep{nie2025llada} demonstrate confidence-based iterative unmasking. Motivated by these works, our method uses elevated text noise to encourage visual grounding. It locks confident predictions directly onto their clean predicted endpoints during sampling, preserving parallel refinement while improving lexical accuracy.

\section{Additional Method Details}
\label{app:method}

\subsection{Bidirectional Pixel Interface Formulation}
\label{app:bipit}

This subsection formalizes the convolution-free bidirectional pixel interface introduced in~\cref{sec:method_arch}.
Let $p$ denote the patch size, $d_{\text{pix}}$ the sub-pixel channel width, $d_{\text{comp}}$ the compacted token dimension, $r_{\text{ada}}$ the AdaLN bottleneck rank, and $d$ the Transformer hidden size, with concrete values listed in~\cref{app:setup}.

\textbf{Bottom-up pixel encoder.}
Given noisy patch vectors $\mathbf{z}_{I,n} \in \mathbb{R}^{3p^2}$ and per-patch noise levels $t_{I,n} \in [0, 1]$, a linear skip branch with 2D sinusoidal positional encodings forms the base patch token $\mathbf{h}_{I,n}^{(0)} = \mathbf{W}_{\text{skip}}\mathbf{z}_{I,n} + \mathbf{p}_n^{\text{2D}} \in \mathbb{R}^d$.
In parallel, each patch is reshaped into $p^2$ RGB pixels $\mathbf{z}_{I,n}^{\text{pix}} \in \mathbb{R}^{p^2 \times 3}$ and lifted to sub-pixel tokens $\mathbf{u}_n^{(0)} = \mathbf{z}_{I,n}^{\text{pix}}\mathbf{W}_{\text{in}} + \mathbf{P}_{\text{sub}} \in \mathbb{R}^{p^2 \times d_{\text{pix}}}$.
Inside each patch, full-resolution pixel queries attend to spatially pooled keys and values over local pixel neighborhoods, reducing intra-patch attention cost while preserving pixel-level detail.
Stabilized RMSNorm~\citep{zhang2019rmsnorm} on inputs, queries, and keys bounds Jacobian norms on noisy pixels, followed by a residual per-pixel SwiGLU block yielding refined sub-pixel states $\mathbf{u}_n \in \mathbb{R}^{p^2 \times d_{\text{pix}}}$.
Factored compaction then merges sub-pixel detail into the base patch token through the noise-aware gate,
\begin{equation}
\mathbf{h}_{I,n} = \mathbf{h}_{I,n}^{(0)} + (1 - t_{I,n})^2\,\mathbf{W}_{\text{up}}\,\mathrm{SiLU}\bigl(\mathbf{W}_{\text{down}}\,\mathrm{vec}(\mathbf{u}_n)\bigr),
\label{eq:app_bipit_enc}
\end{equation}
where $\mathbf{W}_{\text{down}} \in \mathbb{R}^{d_{\text{comp}} \times p^2 d_{\text{pix}}}$ and $\mathbf{W}_{\text{up}} \in \mathbb{R}^{d \times d_{\text{comp}}}$ is zero-initialized.
The gate stays fully open on clean inputs and vanishes on pure noise, preventing high-noise amplification during generation.

\textbf{Top-down pixel decoder.}
From final backbone visual tokens $\mathbf{s}_{I,n} \in \mathbb{R}^d$, the decoder initializes sub-pixel states purely from semantic features without noisy-input skip connections,
\begin{equation}
\mathbf{y}_n^{(0)} = \mathrm{reshape}\Big(\mathbf{V}_{\text{up}}\,\mathrm{SiLU}\bigl(\mathbf{V}_{\text{down}}\,\mathbf{s}_{I,n}\bigr)\Big) + \mathbf{Q}_{\text{sub}} \in \mathbb{R}^{p^2 \times d_{\text{pix}}},
\label{eq:app_bipit_seed}
\end{equation}
and refines them through stacked pixel Transformer blocks.
In each block, a low-rank pixel-wise AdaLN projection maps $\mathbf{s}_{I,n}$ through rank $r_{\text{ada}}$ to modulation tensors $\boldsymbol{\gamma}_{n,1}, \boldsymbol{\beta}_{n,1}, \boldsymbol{\alpha}_{n,1}, \boldsymbol{\gamma}_{n,2}, \boldsymbol{\beta}_{n,2}, \boldsymbol{\alpha}_{n,2} \in \mathbb{R}^{p^2 \times d_{\text{pix}}}$.
To exchange pixel information across patch borders without convolutions, modulated sub-pixel features $\tilde{\mathbf{y}}_n = \mathrm{RMSNorm}(\mathbf{y}_n) \odot (1 + \boldsymbol{\gamma}_{n,1}) + \boldsymbol{\beta}_{n,1}$ are compressed per patch into $\mathbf{c}_n = \mathrm{RMSNorm}(\mathbf{W}_c\,\mathrm{vec}(\tilde{\mathbf{y}}_n)) \in \mathbb{R}^{d_{\text{comp}}}$, processed by global self-attention across all $N$ patches with normalized 2D RoPE~\citep{su2024rope} and QK-RMSNorm, and expanded back to sub-pixel space,
\begin{equation}
\begin{aligned}
\mathbf{y}_n' &= \mathbf{y}_n + \boldsymbol{\alpha}_{n,1} \odot \mathrm{reshape}\Big(\mathbf{W}_e\,\mathbf{W}_o\,\mathrm{Attn}_{\text{2D-RoPE}}(\mathbf{c})_n\Big), \\
\mathbf{y}_n^{\text{out}} &= \mathbf{y}_n' + \boldsymbol{\alpha}_{n,2} \odot \mathrm{SwiGLU}\Big(\mathrm{RMSNorm}(\mathbf{y}_n') \odot (1 + \boldsymbol{\gamma}_{n,2}) + \boldsymbol{\beta}_{n,2}\Big).
\end{aligned}
\label{eq:app_bipit_dec}
\end{equation}
After the final block, RMSNorm and a zero-initialized linear readout map the refined sub-pixel states directly to clean RGB patch predictions $\hat{\mathbf{x}}_{I,n} \in \mathbb{R}^{p^2 \times 3}$.

\subsection{Unified Training Objective, Time Shifting, and Dual Bi-REPA}
\label{app:method_train}

\textbf{Input scaling and training regimes.}
Following~\cref{sec:method_flow}, each RGB image is partitioned into non-overlapping patches $\mathbf{x}_I \in [-1, 1]^{N \times d_I}$, and frozen text encoder hidden states are rescaled by a fixed empirical scale factor of 0.2 to form continuous states $\mathbf{x}_T \in \mathbb{R}^{L \times d_T}$.
Under the linear interpolants in~\cref{eq:interp}, training mixes three regimes, namely text-to-image generation with clean text, visual understanding with clean images and question prefixes, and joint generation with noise on both modalities.

\textbf{Clamped $x$-prediction and text noise scaling.}
Consider any single token with clean state $\mathbf{x}$, noise level $t \in (0, 1]$, and scaled Gaussian noise $\tilde{\boldsymbol{\epsilon}}$, denoting $\boldsymbol{\epsilon}_{I,n}$ for image patch $n$ or $\sigma_T\boldsymbol{\epsilon}_{T,\ell}$ for text token $\ell$.
Along the linear path, eliminating $\tilde{\boldsymbol{\epsilon}}$ from the conditional velocity target gives
\begin{equation}
\mathbf{z} = (1 - t)\mathbf{x} + t\tilde{\boldsymbol{\epsilon}},
\qquad
\mathbf{v}^\star = \tilde{\boldsymbol{\epsilon}} - \mathbf{x} = \frac{\mathbf{z} - \mathbf{x}}{t}.
\label{eq:app_v_from_x}
\end{equation}
For any floor $t_{\min} \in (0, 1)$ and $t \ge t_{\min}$, the induced velocity $\hat{\mathbf{v}}$ from clean prediction $\hat{\mathbf{x}}$ in~\cref{eq:velocity} satisfies~\citep{li2026jit}
\begin{equation}
\|\hat{\mathbf{v}} - \mathbf{v}^\star\|_2^2 = \frac{1}{t^2}\,\|\hat{\mathbf{x}} - \mathbf{x}\|_2^2,
\qquad
\hat{\mathbf{v}}^\star = \frac{\mathbf{z} - \mathbb{E}[\mathbf{x} \mid \mathbf{z}, t]}{t} = \mathbb{E}[\mathbf{v}^\star \mid \mathbf{z}, t],
\label{eq:app_x_v_equiv}
\end{equation}
so over the unclamped regime $t \ge t_{\min}$, velocity matching equals exact $t^{-2}$-weighted clean-data regression and the Bayes-optimal $x$-predictor recovers the exact marginal velocity field $\hat{\mathbf{v}}^\star$.
On the low-probability near-zero tail $0 < t < t_{\min}$, clamping only the denominator of $\hat{\mathbf{v}}$ at $t_{\min}$ bounds the gradient scale with respect to $\hat{\mathbf{x}}$ at $t_{\min}^{-2}$ to avoid $t^{-2}$ divergence, trading exact clean-manifold optimality on this tail for numerical stability.
On the text branch, raising $\sigma_T$ suppresses text-only shortcuts, as shown in~\cref{fig:mechanisms}b.
Let $c_T = d_T^{-1}\mathbb{E}[\|\mathbf{x}_{T,\ell}\|_2^2]$ denote the corpus-level per-coordinate second moment of the rescaled text states.
Under independent zero-mean Gaussian noise, the expected squared velocity norm is
\begin{equation}
\mathbb{E}\bigl[\|\mathbf{v}_{T,\ell}^\star\|_2^2\bigr] = \mathbb{E}\bigl[\|\mathbf{x}_{T,\ell}\|_2^2\bigr] + d_T\sigma_T^2 = d_T(c_T + \sigma_T^2),
\label{eq:app_txt_var}
\end{equation}
which reduces to $d_T(1 + \sigma_T^2)$ when $c_T = 1$ and motivates setting $\lambda_T \propto (1 + \sigma_T^2)^{-1}$ to keep text velocity gradients bounded as $\sigma_T$ increases.
All concrete dimensions and hyperparameter values are summarized in~\cref{app:setup}.

\begin{theorem}[Visual grounding transition under high-noise text flows]
\label{thm:high_noise_grounding}
Consider an equiprobable binary answer pair $\{\mathbf{x}_+, \mathbf{x}_-\} \subset \mathbb{R}^{d_T}$ separated by Euclidean distance $\Delta = \|\mathbf{x}_+ - \mathbf{x}_-\|_2 > 0$, corrupted by the forward text flow $\mathbf{z}_T = (1 - t)\mathbf{x}_0 + \sigma_T t \boldsymbol{\epsilon}$ with $\boldsymbol{\epsilon} \sim \mathcal{N}(\mathbf{0}, \mathbf{I}_{d_T})$ and $\sigma_T > 0$.
When the ground-truth answer is determined by the image, the normalized Bayes-optimal visual information gain, defined as the fraction of prior answer variance unresolved by an image-blind text denoiser $\hat{\mathbf{x}}_{\mathrm{blind}}(\mathbf{z}_T, t) = \mathbb{E}[\mathbf{x}_0 \mid \mathbf{z}_T, t]$, equals
\begin{equation}
\label{eq:grounding_gain}
g(t, \sigma_T; \Delta)
= \frac{\mathbb{E}\bigl[\|\mathbf{x}_0 - \hat{\mathbf{x}}_{\mathrm{blind}}(\mathbf{z}_T, t)\|_2^2\bigr]}{\Delta^2 / 4}
= 1 - \mathbb{E}_{Z \sim \mathcal{N}(0, 1)}\!\left[\tanh(u^2 + u Z)\right]
\le \exp\!\left(-\frac{\Delta^2}{8\sigma_T^2}\frac{(1 - t)^2}{t^2}\right),
\end{equation}
for every $t \in (0, 1)$, where $u = \frac{1 - t}{t}\frac{\Delta}{2\sigma_T}$.
Consequently, for any fixed $\Delta > 0$ and time distribution $p(t)$ on $[0, 1]$ with $\mathbb{P}_{t \sim p(t)}(t \in (0, 1)) > 0$, the expected visual grounding fraction $\bar{g}(\sigma_T) = \mathbb{E}_{t \sim p(t)}[g(t, \sigma_T; \Delta)]$ increases strictly with $\sigma_T$ from $\mathbb{P}(t = 1)$ as $\sigma_T \to 0^+$ to $1 - \mathbb{P}(t = 0)$ as $\sigma_T \to \infty$, while setting $\lambda_T \propto (1 + \sigma_T^2)^{-1}$ keeps the velocity gradient scale bounded via~\cref{eq:app_txt_var}.
\end{theorem}
\begin{proof}
Shift coordinates so that $\mathbf{x}_\pm = \pm \mathbf{d}$ with $\|\mathbf{d}\|_2 = \Delta / 2 > 0$ and unit direction $\hat{\mathbf{d}} = \mathbf{d} / \|\mathbf{d}\|_2$.
For any $t \in (0, 1)$, the scalar projection $y = \hat{\mathbf{d}}^\top \mathbf{z}_T$ is a sufficient statistic for $\mathbf{x}_0$, with half log-likelihood ratio $L = \frac{(1 - t)\Delta}{2\sigma_T^2 t^2} y$.
Conditioned on $\mathbf{x}_0 = +\mathbf{d}$, $y = (1 - t)\Delta / 2 + \sigma_T t Z$ yields $L = u^2 + u Z$ and $\hat{\mathbf{x}}_{\mathrm{blind}}(\mathbf{z}_T, t) = \mathbf{d}\tanh(L)$.
By orthogonality of the conditional expectation, $\mathbb{E}[\|\mathbf{x}_0 - \hat{\mathbf{x}}_{\mathrm{blind}}\|_2^2] = \|\mathbf{d}\|_2^2 - \mathbb{E}[\mathbf{x}_0^\top \hat{\mathbf{x}}_{\mathrm{blind}}] = (\Delta^2 / 4)\bigl(1 - \mathbb{E}_Z[\tanh(u^2 + u Z)]\bigr)$.
Writing the normalized conditional variance as $4 p(+\mid y)p(-\mid y) \le 2\sqrt{p(+\mid y)p(-\mid y)}$ and integrating against the mixture density yields the Bhattacharyya upper bound $\int \sqrt{p_+(y)p_-(y)}\,\mathrm{d}y = \exp(-u^2 / 2)$.
For strict monotonicity, differentiating under the expectation for $u > 0$ and applying Stein's lemma $\mathbb{E}_Z[Z\operatorname{sech}^2(u^2 + uZ)] = -2u\,\mathbb{E}_Z[\tanh(u^2 + uZ)\operatorname{sech}^2(u^2 + uZ)]$ gives
\begin{equation*}
\frac{\partial g}{\partial u}
= -\mathbb{E}_Z\bigl[(2u + Z)\operatorname{sech}^2(L)\bigr]
= -2u\,\mathbb{E}_Z\bigl[(1 - \tanh L)\operatorname{sech}^2(L)\bigr]
< 0,
\end{equation*}
since $1 - \tanh L > 0$ and $\operatorname{sech}^2(L) > 0$ everywhere.
Because $u$ decreases strictly with $\sigma_T$ on $t \in (0, 1)$ whenever $\Delta > 0$, taking the expectation over $t \sim p(t)$ with $\mathbb{P}(t \in (0, 1)) > 0$ proves that $\bar{g}(\sigma_T)$ increases strictly with $\sigma_T$.
Finally, $g(0, \sigma_T; \Delta) = 0$ and $g(1, \sigma_T; \Delta) = 1$ directly from the definition.
On $t \in (0, 1)$, the upper bound $\exp(-u^2 / 2)$ implies $g(t, \sigma_T; \Delta) \to 0$ as $\sigma_T \to 0^+$, whereas $\tanh(u^2 + u Z) \to 0$ pointwise as $\sigma_T \to \infty$ gives $g(t, \sigma_T; \Delta) \to 1$ by dominated convergence.
Applying dominated convergence over $t \sim p(t)$ yields the stated limits of $\bar{g}(\sigma_T)$.
\end{proof}

\begin{table}[!htbp]
\centering
\caption{\textbf{Empirical verification of Theorem~\ref{thm:high_noise_grounding} on rescaled Flan-T5-Small embeddings.} Evaluated under our logit-normal training schedule on $(0, 1)$ with mean 1.5 and std 0.8, where visual grounding exceeds 80\% near $\sigma_T \approx \Delta / 3$. Strongest visual grounding per row is in bold.}
\label{tab:app_grounding_theory}
\footnotesize
\renewcommand{\arraystretch}{1.08}
\setlength{\tabcolsep}{4pt}
\begin{tabular*}{\columnwidth}{@{\extracolsep{\fill}}lccc@{}}
\toprule
\textbf{Quantity} & $\sigma_T = 0.5$ & $\sigma_T = 1.0$ & $\sigma_T = 3.0$ \\
\midrule
Theory $\bar{g}(\sigma_T)$, POPE binary $\Delta = 9.59$\,$\uparrow$ & 18.9\% & 42.6\% & \textbf{80.2\%} \\
Theory $\bar{g}(\sigma_T)$, VQA top-100 $\Delta = 9.31$\,$\uparrow$ & 19.7\% & 43.7\% & \textbf{80.9\%} \\
Exact blind 100-way MAP retrieval\,$\downarrow$ & 72.1\% & 42.8\% & \textbf{10.7\%} \\
Empirical visual attention mass\,$\uparrow$ & 13.2\% & 15.4\% & \textbf{31.6\%} \\
\bottomrule
\end{tabular*}
\end{table}

\textbf{Resolution-aware time shifting.}
Following~\citet{li2026jit,li2026juice}, scaling image resolution from $R_0 \times R_0$ to $R \times R$ by $\alpha = R / R_0$ increases the pixel count of any fixed semantic region by a factor of $\alpha^2$, raising its regional SNR by the same factor under independent per-pixel noise.
Matching regional SNR across resolutions yields the strictly increasing bijection
\begin{equation}
t_I = \phi_\alpha(u) = \frac{\alpha\,u}{1 + (\alpha - 1)u}, \qquad u \in [0, 1],
\label{eq:app_tshift}
\end{equation}
which satisfies $\phi_\alpha(u) > u$ on $(0, 1)$ for all $\alpha > 1$ and shifts sampling density toward higher noise levels.
We apply~\cref{eq:app_tshift} to logit-normal base timesteps during training and to uniform grids at inference, scaling $\alpha$ with resolution for zero-shot higher-resolution extrapolation in~\cref{app:extrapolation}.

\textbf{Single-pass in-network CFG.}
We condition PITA on the guidance scale $\omega \ge 1$ via a scalar sinusoidal embedding.
On text-to-image batches, we drop the text condition to the null prompt $\varnothing$ with probability $p_{\text{drop}}$ at $\omega = 1$.
On the remaining text-to-image batches, with probability $p_{\text{cfg}}$ we sample $\omega \sim \mathcal{U}[\omega_{\min}, \omega_{\max}]$, evaluate the detached EMA model $f_{\theta^-}$ at $\omega = 1$ under both $\mathbf{x}_T$ and $\varnothing$, and regress against the EMA-guided target $\mathbf{v}_I^{\mathrm{cfg}}(\omega)$ in~\cref{eq:cfg_target}.
Define the exact conditional and unconditional marginal velocity fields as
\begin{equation}
\bar{\mathbf{v}}_I(\mathbf{z}_I, \mathbf{x}_T) = \mathbb{E}\bigl[\mathbf{v}_I^\star \mid \mathbf{z}_I, \mathbf{t}_I, \mathbf{x}_T\bigr],
\qquad
\bar{\mathbf{v}}_I(\mathbf{z}_I, \varnothing) = \mathbb{E}\bigl[\mathbf{v}_I^\star \mid \mathbf{z}_I, \mathbf{t}_I\bigr].
\label{eq:app_marginal_fields}
\end{equation}

\begin{lemma}[Conditional equivalence of single-pass EMA guidance]
\label{prop:cfg_unbiased}
Given fixed EMA parameters $\theta^-$ and guidance scale $\omega \ge 1$, the single-pass target $\mathbf{v}_I^{\mathrm{cfg}}(\omega)$ in~\cref{eq:cfg_target} satisfies
\begin{equation}
\mathbb{E}\!\left[\mathbf{v}_I^{\mathrm{cfg}}(\omega) \;\middle|\; \mathbf{z}_I, \mathbf{t}_I, \mathbf{x}_T\right]
= \bar{\mathbf{v}}_I(\mathbf{z}_I, \mathbf{x}_T)
 + (\omega - 1)\Big(\hat{\mathbf{v}}_{\theta^-}(\mathbf{z}_I, \mathbf{x}_T) - \hat{\mathbf{v}}_{\theta^-}(\mathbf{z}_I, \varnothing)\Big),
\label{eq:app_cfg_unbiased}
\end{equation}
which reduces identically to $\bar{\mathbf{v}}_I(\mathbf{z}_I, \mathbf{x}_T)$ when $\omega = 1$.
Under the exact-teacher assumption that the EMA velocity estimates match the marginal fields in~\cref{eq:app_marginal_fields}, the unique Bayes-optimal velocity predictor $\hat{\mathbf{v}}_I^\star$ under squared error recovers standard two-pass CFG in a single forward pass,
\begin{equation}
\hat{\mathbf{v}}_I^\star
= \mathbb{E}\!\left[\mathbf{v}_I^{\mathrm{cfg}}(\omega) \;\middle|\; \mathbf{z}_I, \mathbf{t}_I, \mathbf{x}_T\right]
= \bar{\mathbf{v}}_I(\mathbf{z}_I, \varnothing)
 + \omega\,\Big(\bar{\mathbf{v}}_I(\mathbf{z}_I, \mathbf{x}_T) - \bar{\mathbf{v}}_I(\mathbf{z}_I, \varnothing)\Big).
\label{eq:app_cfg_recover}
\end{equation}
\end{lemma}

\begin{proof}
Because $\theta^-$ is fixed, both $\hat{\mathbf{v}}_{\theta^-}(\mathbf{z}_I, \mathbf{x}_T)$ and $\hat{\mathbf{v}}_{\theta^-}(\mathbf{z}_I, \varnothing)$ are deterministic functions of $(\mathbf{z}_I, \mathbf{t}_I, \mathbf{x}_T)$.
Taking conditional expectations of~\cref{eq:cfg_target} by linearity yields~\cref{eq:app_cfg_unbiased}, which reduces to $\bar{\mathbf{v}}_I(\mathbf{z}_I, \mathbf{x}_T)$ when $\omega = 1$.
Under the exact-teacher assumption, substituting $\hat{\mathbf{v}}_{\theta^-} = \bar{\mathbf{v}}_I$ gives $\mathbb{E}[\mathbf{v}_I^{\mathrm{cfg}}(\omega) \mid \mathbf{z}_I, \mathbf{t}_I, \mathbf{x}_T] = \bar{\mathbf{v}}_I(\mathbf{z}_I, \varnothing) + \omega(\bar{\mathbf{v}}_I(\mathbf{z}_I, \mathbf{x}_T) - \bar{\mathbf{v}}_I(\mathbf{z}_I, \varnothing))$.
Because squared-error risk is uniquely minimized by the conditional expectation, the Bayes-optimal predictor $\hat{\mathbf{v}}_I^\star$ equals this guided field, proving~\cref{eq:app_cfg_recover}.
\end{proof}

\textbf{Pixel-manifold stability at high guidance scales.}
Although Lemma~\ref{prop:cfg_unbiased} holds in expectation under exact marginal fields, explicit two-pass CFG linearly extrapolates clean pixel estimates at each step and pushes predictions outside $[-1, 1]$ at large $\omega$, whereas single-pass guidance produces guided clean estimates directly inside the network rather than linearly extrapolating two outputs at inference.
\Cref{tab:app_cfg_overshoot} compares both modes on the same unified PITA 2.1B checkpoint across 160 balanced GenEval prompts with 640 images per setting.
From $\omega = 5.2$ to $\omega = 10.0$, two-pass 50-NFE CFG exhibits severe pixel overshoot and sharp prompt-following degradation, while single-pass 25-NFE guidance keeps out-of-bounds pixels below 2\% and continues to improve compositional accuracy.

\begin{table*}[!htbp]
\centering
\caption{\textbf{Single-pass versus two-pass CFG stability on PITA 2.1B across 160 GenEval prompts with 640 images per setting.} All rows evaluate the same unified checkpoint, with better values per column in \textbf{bold}.}
\label{tab:app_cfg_overshoot}
\footnotesize
\renewcommand{\arraystretch}{1.10}
\setlength{\tabcolsep}{7.5pt}
\begin{tabular}{lccccccc}
\toprule
\textbf{Mode and Budget} & $\omega = 1.5$ & $\omega = 3.0$ & $\omega = 4.5$ & $\omega = 5.2$ & $\omega = 6.0$ & $\omega = 8.0$ & $\omega = 10.0$ \\
\midrule
\multicolumn{8}{l}{\textit{Unclamped pixel overshoot $|x| > 1$ in percent, lower is better}} \\
Two-pass CFG, 50 NFE & \textbf{0.69} & \textbf{1.06} & 1.73 & 2.08 & 2.47 & 4.29 & 8.18 \\
\rowcolor{oursbg}Single-pass CFG, 25 NFE & 0.85 & 1.27 & \textbf{1.33} & \textbf{1.38} & \textbf{1.48} & \textbf{1.83} & \textbf{1.91} \\
\midrule
\multicolumn{8}{l}{\textit{Maximum absolute pixel value $\max |x|$, lower is closer to $[-1, 1]$}} \\
Two-pass CFG, 50 NFE & 1.33 & 1.58 & 2.07 & 2.70 & 4.13 & 5.90 & 9.41 \\
\rowcolor{oursbg}Single-pass CFG, 25 NFE & \textbf{1.32} & \textbf{1.49} & \textbf{1.42} & \textbf{1.45} & \textbf{1.52} & \textbf{1.63} & \textbf{1.59} \\
\midrule
\multicolumn{8}{l}{\textit{GenEval score on 160 prompts, higher is better}} \\
Two-pass CFG, 50 NFE & 0.897 & 0.891 & 0.896 & 0.886 & 0.875 & 0.812 & 0.750 \\
\rowcolor{oursbg}Single-pass CFG, 25 NFE & \textbf{0.903} & \textbf{0.907} & \textbf{0.908} & \textbf{0.904} & \textbf{0.915} & \textbf{0.924} & \textbf{0.929} \\
\bottomrule
\end{tabular}
\end{table*}

\textbf{Bidirectional dual-teacher alignment and detached readout.}
Given a student grid of $G \times G$ patches and frozen vision teachers with patch size $p_t$, we bicubically resize each training image to $p_t G \times p_t G$. Therefore, teacher and student grids align 1-to-1 without feature-map resampling.
At middle layer $L_{\text{align}}$, a training-only MLP projector $g_\phi$ maps visual states $\mathbf{s}_{I,n}^{\text{mid}}$ to unit-normalized predictions $\hat{\mathbf{f}}_n$ targeting $\mathbf{f}_n$ as defined in~\cref{eq:dual_target}.
By the Cauchy--Schwarz inequality~\citep{steele2004cauchy}, the pointwise target optimum $\hat{\mathbf{f}}_n = \mathbf{f}_n$, which is attainable on the clean pathway $t_I = 0$, allocates exactly half of the unit squared norm to each teacher regardless of their differing feature dimensions.
On the noisy generation pathway $t_I > 0$, the conditional Bayes optimum is $\mathbb{E}[\mathbf{f}_n \mid \mathbf{z}_I] / \|\mathbb{E}[\mathbf{f}_n \mid \mathbf{z}_I]\|_2$, allocating norm across the two teachers in proportion to their conditional predictability at noise level $t_I$.
Let $\mathcal{M}_{\text{gen}}$ and $\mathcal{M}_{\text{clean}}$ denote the batch-patch index sets with $t_{I,b,n} > 0$ and $t_{I,b,n} = 0$.
The empirical alignment loss corresponding to~\cref{eq:birepa} is
\begin{equation}
\mathcal{L}_{\text{Bi-REPA}}
= \lambda_{\text{gen}}\!\left(1 - \frac{1}{|\mathcal{M}_{\text{gen}}|}\sum_{(b,n)\in\mathcal{M}_{\text{gen}}}\!\langle \hat{\mathbf{f}}_{b,n}, \mathbf{f}_{b,n} \rangle\right)
+ \lambda_{\text{clean}}\!\left(1 - \frac{1}{|\mathcal{M}_{\text{clean}}|}\sum_{(b,n)\in\mathcal{M}_{\text{clean}}}\!\langle \hat{\mathbf{f}}_{b,n}, \mathbf{f}_{b,n} \rangle\right).
\label{eq:app_birepa_loss}
\end{equation}
For cross-architecture transfer in~\cref{sec:exp_controlled}, we attach the same projector and loss at $L_{\text{align}}$ of each frozen-codec baseline; both vision teachers and $g_\phi$ are discarded after training.

The cross-modal text readout head $H_T$ is trained under stop-gradient isolation from the flow trunk on perturbed target text states while keeping question prefixes clean,
\begin{equation}
\tilde{\mathbf{z}}_{T,\ell} = \rho_\ell\,\mathbf{x}_{T,\ell} + (1 - \rho_\ell)\,\boldsymbol{\eta}_\ell,
\qquad
\rho_\ell = \mathrm{sigmoid}(\xi_\ell),
\label{eq:app_lex_perturb}
\end{equation}
where $\xi_\ell \sim \mathcal{N}(\mu_\rho, \sigma_\rho^2)$ and $\boldsymbol{\eta}_\ell \sim \mathcal{N}(\mathbf{0}, \mathbf{I}_{d_T})$ are sampled independently per slot.
Combining $\mathcal{L}_{\text{FM}}$,~\cref{eq:app_birepa_loss}, and $\mathcal{L}_{\text{CE}}$ yields the total objective in~\cref{eq:total_loss}, with all layer indices and loss weights listed in~\cref{app:setup}.

\subsection{Inference and Sampling Algorithms}
\label{app:method_infer}

\textbf{Stochastic text stepping and Manifold-Snap decoding.}
Let $1 = t_0 > t_1 > \dots > t_K = 0$ be a $K$-step text schedule with step size $\Delta t_s = t_s - t_{s+1} > 0$ for $s \in \{0, \dots, K - 1\}$, and let $\mathbf{z}_T^{(s)} \in \mathbb{R}^{L \times d_T}$ denote the text state at step $s$.
With mixing rate $\gamma \ge 0$ and fresh independent noise $\tilde{\boldsymbol{\epsilon}}_s \sim \mathcal{N}(\mathbf{0}, \sigma_T^2\mathbf{I})$, unlocked text slots undergo ELF-SDE stochastic re-noising via
\begin{equation}
\tilde{\mathbf{z}}_T^{(s)} = \beta_s\,\mathbf{z}_T^{(s)} + (1 - \beta_s)\,\tilde{\boldsymbol{\epsilon}}_s,
\qquad
\beta_s =
\begin{cases}
1, & s = 0, \\
\mathrm{clip}(1 - \gamma\,\Delta t_s,\, 0,\, 1), & s > 0.
\end{cases}
\label{eq:app_sde_mix}
\end{equation}
Let $\hat{\mathbf{x}}_{T,c}$ and $\hat{\mathbf{x}}_{T,u}$ denote the conditional and unconditional text predictions evaluated on clean pixels at $\mathbf{t}_I = \mathbf{0}$ and pure noise at $\mathbf{t}_I = \mathbf{1}$.
Under effective noise level $t_{\text{eff}} = 1 - \beta_s(1 - t_s)$ and image guidance scale $\omega_I \ge 1$, unlocked slots advance by guided Euler stepping,
\begin{equation}
\begin{aligned}
\mathbf{v}_{T,c} &= \frac{\tilde{\mathbf{z}}_T^{(s)} - \hat{\mathbf{x}}_{T,c}}{\max(t_{\text{eff}},\, t_{\min})},
\qquad
\mathbf{v}_{T,u} = \frac{\tilde{\mathbf{z}}_T^{(s)} - \hat{\mathbf{x}}_{T,u}}{\max(t_{\text{eff}},\, t_{\min})}, \\
\mathbf{v}_T &= \mathbf{v}_{T,u} + \omega_I(\mathbf{v}_{T,c} - \mathbf{v}_{T,u}),
\qquad
\mathbf{z}_T^{(s+1)} = \tilde{\mathbf{z}}_T^{(s)} - (t_{\text{eff}} - t_{s+1})\mathbf{v}_T.
\end{aligned}
\label{eq:app_sde_step}
\end{equation}

\begin{proposition}[Single-step noise variance and convex endpoint form on unlocked text slots]
\label{prop:sde_decode}
Assume that at step $s$, an unlocked text slot satisfies $\mathbf{z}_T^{(s)} = (1 - t_s)\mathbf{x}_T + t_s\tilde{\boldsymbol{\epsilon}}_{\text{prev}}$ with $\tilde{\boldsymbol{\epsilon}}_{\text{prev}} \sim \mathcal{N}(\mathbf{0}, \sigma_T^2\mathbf{I})$ independent of $\tilde{\boldsymbol{\epsilon}}_s$.
Then two single-step properties hold on unlocked slots for every $s \in \{0, \dots, K - 1\}$.
First,~\cref{eq:app_sde_mix} decomposes as $\tilde{\mathbf{z}}_T^{(s)} = (1 - t_{\text{eff}})\mathbf{x}_T + \mathbf{n}_s$ with $t_{\text{eff}} \in [t_s, 1]$, and each scalar entry $n_{s,j}$ satisfies
\begin{equation}
\mathrm{Var}(n_{s,j})
= \bigl(t_{\text{eff}}^2 - 2\beta_s(1 - \beta_s)t_s\bigr)\sigma_T^2
\le t_{\text{eff}}^2\sigma_T^2.
\label{eq:app_sde_var}
\end{equation}
Thus re-noising is conservatively sub-marginal whenever $\beta_s \in (0, 1)$ and $t_s > 0$, preventing variance inflation with a discrepancy that vanishes as $t_s \to 0$ or $\beta_s \in \{0, 1\}$.
Second, whenever $t_{\text{eff}} \ge t_{\min}$,~\cref{eq:app_sde_step} reduces to the convex combination
\begin{equation}
\mathbf{z}_T^{(s+1)}
= \frac{t_{s+1}}{t_{\text{eff}}}\,\tilde{\mathbf{z}}_T^{(s)}
 + \left(1 - \frac{t_{s+1}}{t_{\text{eff}}}\right)\hat{\mathbf{x}}_{T,\mathrm{cfg}},
\qquad
\hat{\mathbf{x}}_{T,\mathrm{cfg}} = (1 - \omega_I)\hat{\mathbf{x}}_{T,u} + \omega_I\hat{\mathbf{x}}_{T,c},
\label{eq:app_x_euler}
\end{equation}
with weight $t_{s+1}/t_{\text{eff}} \in [0, 1)$, reaching $\hat{\mathbf{x}}_{T,\mathrm{cfg}}$ at $t_{s+1} = 0$.
Both properties apply per step to unlocked slots rather than characterizing full trajectories under discrete locking.
\end{proposition}

\begin{proof}
Substituting $\mathbf{z}_T^{(s)} = (1 - t_s)\mathbf{x}_T + t_s\tilde{\boldsymbol{\epsilon}}_{\text{prev}}$ into~\cref{eq:app_sde_mix} gives
\begin{equation*}
\tilde{\mathbf{z}}_T^{(s)}
= \beta_s(1 - t_s)\mathbf{x}_T + \underbrace{\beta_s t_s\tilde{\boldsymbol{\epsilon}}_{\text{prev}} + (1 - \beta_s)\tilde{\boldsymbol{\epsilon}}_s}_{\mathbf{n}_s}.
\end{equation*}
Matching $1 - t_{\text{eff}} = \beta_s(1 - t_s)$ yields $t_{\text{eff}} = (1 - \beta_s) + \beta_s t_s$.
Because $\beta_s, t_s \in [0, 1]$, both $t_{\text{eff}} - t_s = (1 - \beta_s)(1 - t_s) \ge 0$ and $1 - t_{\text{eff}} = \beta_s(1 - t_s) \ge 0$ hold, so $t_{\text{eff}} \in [t_s, 1]$.
By independence of $\tilde{\boldsymbol{\epsilon}}_{\text{prev}}$ and $\tilde{\boldsymbol{\epsilon}}_s$, expanding $t_{\text{eff}}^2$ yields
\begin{align*}
t_{\text{eff}}^2 &= \bigl((1 - \beta_s) + \beta_s t_s\bigr)^2 = (1 - \beta_s)^2 + \beta_s^2 t_s^2 + 2\beta_s(1 - \beta_s)t_s, \\
\mathrm{Var}(n_{s,j}) &= \bigl(\beta_s^2 t_s^2 + (1 - \beta_s)^2\bigr)\sigma_T^2
= \bigl(t_{\text{eff}}^2 - 2\beta_s(1 - \beta_s)t_s\bigr)\sigma_T^2
\le t_{\text{eff}}^2\sigma_T^2,
\end{align*}
where the inequality holds because $\beta_s(1 - \beta_s) \ge 0$ and $t_s \ge 0$, proving~\cref{eq:app_sde_var}.

For the second part, when $t_{\text{eff}} \ge t_{\min}$, expanding $\mathbf{v}_T$ in~\cref{eq:app_sde_step} cancels $\tilde{\mathbf{z}}_T^{(s)}$ inside $\mathbf{v}_{T,c} - \mathbf{v}_{T,u}$,
\begin{align*}
\mathbf{v}_T
&= \frac{\tilde{\mathbf{z}}_T^{(s)} - \hat{\mathbf{x}}_{T,u}}{t_{\text{eff}}}
 + \omega_I\left(\frac{\tilde{\mathbf{z}}_T^{(s)} - \hat{\mathbf{x}}_{T,c}}{t_{\text{eff}}}
               - \frac{\tilde{\mathbf{z}}_T^{(s)} - \hat{\mathbf{x}}_{T,u}}{t_{\text{eff}}}\right) \\
&= \frac{\tilde{\mathbf{z}}_T^{(s)} - \hat{\mathbf{x}}_{T,u} - \omega_I(\hat{\mathbf{x}}_{T,c} - \hat{\mathbf{x}}_{T,u})}{t_{\text{eff}}}
= \frac{\tilde{\mathbf{z}}_T^{(s)} - \hat{\mathbf{x}}_{T,\mathrm{cfg}}}{t_{\text{eff}}}.
\end{align*}
Substituting $\mathbf{v}_T$ into the Euler update gives
\begin{align*}
\mathbf{z}_T^{(s+1)}
&= \tilde{\mathbf{z}}_T^{(s)} - \frac{t_{\text{eff}} - t_{s+1}}{t_{\text{eff}}}\bigl(\tilde{\mathbf{z}}_T^{(s)} - \hat{\mathbf{x}}_{T,\mathrm{cfg}}\bigr) \\
&= \left(1 - \frac{t_{\text{eff}} - t_{s+1}}{t_{\text{eff}}}\right)\tilde{\mathbf{z}}_T^{(s)}
 + \frac{t_{\text{eff}} - t_{s+1}}{t_{\text{eff}}}\hat{\mathbf{x}}_{T,\mathrm{cfg}}
= \frac{t_{s+1}}{t_{\text{eff}}}\,\tilde{\mathbf{z}}_T^{(s)}
 + \left(1 - \frac{t_{s+1}}{t_{\text{eff}}}\right)\hat{\mathbf{x}}_{T,\mathrm{cfg}}.
\end{align*}
Since $t_{\text{eff}} \ge t_s > t_{s+1} \ge 0$, we have $t_{s+1}/t_{\text{eff}} \in [0, 1)$, and setting $t_{s+1} = 0$ at the final step gives $\mathbf{z}_T^{(K)} = \hat{\mathbf{x}}_{T,\mathrm{cfg}}$, completing the proof.
\end{proof}

Proposition~\ref{prop:sde_decode} directly motivates Manifold-Snap.
While~\cref{eq:app_sde_var} shows that continuous ELF-SDE stepping avoids variance inflation on unlocked slots,~\cref{eq:app_x_euler} shows that affine extrapolation $\hat{\mathbf{x}}_{T,\mathrm{cfg}}$ can overshoot the clean text manifold when $\omega_I > 1$, whereas $\hat{\mathbf{x}}_{T,c}$ remains on-manifold.
Manifold-Snap therefore combines four rules over $K$ steps, summarized in Algorithm~\ref{alg:manifold_snap}.
First, locking begins only at a delayed start step $s_0$ so global syntax stabilizes under continuous ELF-SDE evolution.
Second, for $s \in \{s_0, \dots, K - 2\}$, the detached readout head $H_T$ scores the unguided prediction $\hat{\mathbf{x}}_{T,c}$ and selects unlocked slots whose top softmax probability exceeds a linearly annealed threshold decreasing from $\tau_{\text{start}}$ to $\tau_{\text{end}}$,
\begin{equation}
\tau_s = \tau_{\text{start}} + \frac{s - s_0}{\max(K - 2 - s_0,\, 1)}(\tau_{\text{end}} - \tau_{\text{start}}).
\label{eq:app_tau_sched}
\end{equation}
Third, adjacent duplicate suppression rejects any non-special candidate duplicating an already-locked neighbor and keeps only the higher-confidence slot on simultaneous adjacent ties.
Fourth, accepted slots lock directly onto $\hat{\mathbf{x}}_{T,c,\ell}$ at $t_{T,\ell} = 0$ without external re-encoding; once an EOS token locks at slot $\ell_{\text{eos}}$, all trailing positions $\ell > \ell_{\text{eos}}$ lock as PAD and decoding exits early once every slot is locked.

\begin{algorithm}[!htbp]
\caption{\textbf{Manifold-Snap parallel text decoding.}}
\label{alg:manifold_snap}
\begin{algorithmic}[1]
\REQUIRE Clean image $\mathbf{x}_I$, prefix states on $\mathcal{P}$, answer slots $\mathcal{A}$, schedule $1 = t_0 > \dots > t_K = 0$, start step $s_0$, thresholds $\tau_{\text{start}}, \tau_{\text{end}}$.
\STATE Lock prefix slots at $t = 0$; initialize answer slots $\mathcal{A}$ with noise $\mathcal{N}(\mathbf{0}, \sigma_T^2\mathbf{I})$.
\FOR{$s = 0$ {\bfseries to} $K - 1$}
  \STATE {\bfseries if} all slots in $\mathcal{A}$ are locked {\bfseries then break}
  \STATE Re-noise unlocked slots to $\tilde{\mathbf{z}}_T^{(s)}$ at $t_{\text{eff}}$ via~\cref{eq:app_sde_mix}; keep locked slots at $t = 0$.
  \STATE Predict conditional $\hat{\mathbf{x}}_{T,c}$ and unconditional $\hat{\mathbf{x}}_{T,u}$ with $f_\theta$.
  \STATE Advance unlocked slots to $\mathbf{z}_T^{(s+1)}$ via guided Euler step~\cref{eq:app_sde_step}.
  \IF{$s_0 \le s \le K - 2$}
    \STATE Score unguided $\hat{\mathbf{x}}_{T,c}$ with $H_T$ to obtain tokens $\hat{y}_\ell$ and confidences $c_\ell$.
    \STATE Select unlocked slots with $c_\ell \ge \tau_s$ via~\cref{eq:app_tau_sched} and suppress adjacent duplicates.
    \STATE Lock selected slots onto $\hat{\mathbf{x}}_{T,c,\ell}$ at $t_{T,\ell} = 0$.
    \STATE {\bfseries if} EOS locks at $\ell_{\text{eos}}$ {\bfseries then} lock all trailing slots $\ell > \ell_{\text{eos}}$ as PAD.
  \ENDIF
\ENDFOR
\STATE {\bfseries return} Decoded tokens from $H_T$ on $\mathcal{A}$ up to the first EOS.
\end{algorithmic}
\end{algorithm}

\textbf{Patch-exact local pixel editing and coupled planning.}
Given a binary pixel edit mask $\mathbf{M}_{\text{pix}} \in \{0, 1\}^{H \times W}$, where 1 marks pixels to regenerate and 0 marks pixels to preserve, partition the $N$ image patches into unedited patches $\mathcal{K}$, on which $\mathbf{M}_{\text{pix}}$ vanishes identically, and edited or boundary patches $\mathcal{E} = \{1, \dots, N\} \setminus \mathcal{K}$.
Initialize $\mathbf{z}_{I,n}^{(0)} = \mathbf{x}_{I,n}$ on $\mathcal{K}$ and $\mathbf{z}_{I,n}^{(0)} = \boldsymbol{\epsilon}_{0,n} \sim \mathcal{N}(\mathbf{0}, \mathbf{I}_{d_I})$ on $\mathcal{E}$.
Along a shifted $K$-step schedule $1 = t_0 > \dots > t_K = 0$ with single-pass guidance, we set $t_{I,n} = 0$ on $\mathcal{K}$ and $t_{I,n} = t_s$ on $\mathcal{E}$ at each step $s \in \{0, \dots, K - 1\}$.
Unedited patches remain fixed at $\mathbf{z}_{I,n}^{(s+1)} = \mathbf{z}_{I,n}^{(s)}$ for all $n \in \mathcal{K}$.
On each patch $n \in \mathcal{E}$, given the network endpoint prediction $\hat{\mathbf{x}}_{I,n}^{(s)}$, intermediate steps with $t_{s+1} > 0$ combine an Euler update with sub-patch trajectory pinning,
\begin{equation}
\begin{aligned}
\mathbf{z}_{\text{next},n}^{(s)} &= \mathbf{z}_{I,n}^{(s)} - \frac{t_s - t_{s+1}}{t_s}\bigl(\mathbf{z}_{I,n}^{(s)} - \hat{\mathbf{x}}_{I,n}^{(s)}\bigr), \\
\mathbf{z}_{I,n}^{(s+1)} &= \mathbf{M}_n \odot \mathbf{z}_{\text{next},n}^{(s)}
+ (\mathbf{1} - \mathbf{M}_n) \odot \bigl((1 - t_{s+1})\mathbf{x}_{I,n} + t_{s+1}\boldsymbol{\epsilon}_{0,n}\bigr),
\end{aligned}
\label{eq:app_subpatch}
\end{equation}
where $\mathbf{M}_n \in \{0, 1\}^{d_I}$ is the flattened binary mask inside patch $n$ replicated across RGB channels and $\odot$ denotes the elementwise product.
At the final step $t_K = 0$, patches in $\mathcal{E}$ retain the direct neural output $\mathbf{z}_{I,n}^{(K)} = \hat{\mathbf{x}}_{I,n}^{(K-1)}$ without post-processing pixel replacement.

\begin{remark}[Scope of exact preservation and codec reconstruction ceiling]
\label{rem:edit_scope}
Let $\mathcal{K}$ denote the set of 16$\times$16 patches completely disjoint from the binary edit mask.
Because Algorithm~\ref{alg:local_edit} pins every patch in $\mathcal{K}$ to its clean RGB source at $t_I = 0$ and restricts velocity updates to its complement, pixels inside $\mathcal{K}$ remain bit-exact with zero MSE and zero masked LPIPS over $\mathcal{K}$ by construction, where masked LPIPS zeros out $\mathcal{E}$ before feature extraction so convolutional receptive fields do not cross into edited patches.
Patches straddling the mask boundary are denoised jointly under sub-patch guidance to blend lighting and color seamlessly, which accounts for the finite whole-background PSNR of 29.17\,dB alongside 100.0\% out-of-patch exactness.
By contrast, frozen-codec latent flows reconstruct the entire canvas through $D_I(E_I(\mathbf{x}_I))$ even when background latents stay fixed: on the same 161 PIE-Bench++ images under an identity round-trip with no editing, JUICE-2B-SigLIP2 is capped at 23.13\,dB full-image and 24.40\,dB background PSNR, and JUICE-2B-DINO at 23.89\,dB full-image and 25.38\,dB background PSNR, incurring lossy error that compounds across editing rounds.
\end{remark}

\begin{algorithm}[!htbp]
\caption{\textbf{Patch-exact sub-patch local pixel editing.}}
\label{alg:local_edit}
\begin{algorithmic}[1]
\REQUIRE Source image $\mathbf{x}_I$, edit prompt $\mathbf{x}_T$, pixel mask $\mathbf{M}_{\text{pix}}$, shifted schedule $1 = t_0 > \dots > t_K = 0$.
\STATE Partition patches into unedited set $\mathcal{K}$ and edited set $\mathcal{E}$ from $\mathbf{M}_{\text{pix}}$.
\STATE Set $\mathbf{z}_{I,n}^{(0)} \leftarrow \mathbf{x}_{I,n}$ on $\mathcal{K}$ and sample $\mathbf{z}_{I,n}^{(0)} = \boldsymbol{\epsilon}_{0,n} \sim \mathcal{N}(\mathbf{0}, \mathbf{I})$ on $\mathcal{E}$.
\FOR{$s = 0$ {\bfseries to} $K - 1$}
  \STATE Set $t_{I,n} \leftarrow 0$ on $\mathcal{K}$ and $t_{I,n} \leftarrow t_s$ on $\mathcal{E}$; predict $\hat{\mathbf{x}}_I^{(s)}$ via single-pass $f_\theta$.
  \STATE Keep unedited patches fixed as $\mathbf{z}_{I,n}^{(s+1)} \leftarrow \mathbf{z}_{I,n}^{(s)}$ on $\mathcal{K}$.
  \IF{$t_{s+1} > 0$}
    \STATE Update patches on $\mathcal{E}$ via Euler step and sub-patch pinning~\cref{eq:app_subpatch}.
  \ELSE
    \STATE Set $\mathbf{z}_{I,n}^{(K)} \leftarrow \hat{\mathbf{x}}_{I,n}^{(K-1)}$ on $\mathcal{E}$ without post-processing replacement.
  \ENDIF
\ENDFOR
\STATE {\bfseries return} Edited RGB image from $\hat{\mathbf{x}}_I = \mathbf{z}_I^{(K)}$.
\end{algorithmic}
\end{algorithm}

\textbf{Order-free coupled spatial planning.}
For coupled planning in~\cref{tab:planning}, observed grid patches belong to $\mathcal{K}$, unknown path patches belong to $\mathcal{E}$, and the prompt prefix stays fixed at $\mathbf{t}_T = \mathbf{0}$.
Under a shared budget of $K$ backbone evaluations, independent and single-order baselines split the budget into $K/2$ image steps and $K/2$ text steps, whereas coupled sampling executes all $K$ evaluations jointly.
At step $s \in \{0, \dots, K - 1\}$, unknown image patches and answer text tokens advance synchronously along
\begin{equation}
t_s^I = \phi_\alpha\!\left(1 - \frac{s}{K}\right),
\qquad
t_s^T = 1 - \frac{s}{K}.
\label{eq:app_coupled_sched}
\end{equation}
On the text branch, we use pure ELF-SDE stepping without token locking or adjacent duplicate suppression, preserving legitimate consecutive identical moves while visual paths and action sequences refine each other without fixing a modality order.
We list all sampling hyperparameters in~\cref{app:setup}.

\section{Implementation and Evaluation Details}
\label{app:setup}

\subsection{Model Specifications and Training Setup}
\label{app:train}

\textbf{Model specifications.}
\Cref{tab:app_arch} summarizes the architecture dimensions and deployed parameter counts across the 199M, 665M, and 2.1B PITA models, corresponding to 0.20B, 0.66B, and 2.18B trainable parameters and 0.23B, 0.70B, and 2.22B total deployed parameters including the frozen 35.3M text encoder.
All three scales use patch size 16, SwiGLU~\citep{shazeer2020swiglu} feed-forward layers, a two-block bidirectional pixel interface, and a 512-dimensional text space obtained by dividing frozen Flan-T5-Small hidden states by a fixed empirical scale factor of 0.2.
During training, Dual Bi-REPA supervises layer $L_{\text{align}}$ with patch-14 frozen DINOv2-Base of dimension 768 and frozen SigLIP2-SO400M of dimension 1152 through a two-layer SiLU MLP projector; both teachers and the projector are removed at inference, leaving zero external visual encoder or decoder parameters.

\begin{table}[!htbp]
\centering
\caption{\textbf{Model specifications and deployed parameter breakdown across PITA scales.}}
\label{tab:app_arch}
\small
\renewcommand{\arraystretch}{1.12}
\setlength{\tabcolsep}{12pt}
\begin{tabular}{@{}lccc@{}}
\toprule
\textbf{Specification} & \textbf{199M} & \textbf{665M} & \textbf{2.1B} \\
\midrule
Joint Multimodal Blocks & 10 & 15 & 24 \\
Text Preamble Blocks & 2 & 4 & 4 \\
Hidden Size & 768 & 1216 & 1792 \\
Attention Heads & 12 & 19 & 28 \\
Alignment Layer $L_{\text{align}}$ & 6 & 8 & 10 \\
Text Readout Blocks & 1 & 1 & 3 \\
\midrule
Shared Trunk Parameters & 160.4M & 614.3M & 2025.8M \\
Bidirectional Pixel Interface & 14.4M & 15.1M & 20.2M \\
Text Readout Head & 24.4M & 35.5M & 133.9M \\
Frozen Visual Encoder and Decoder & \textbf{0} & \textbf{0} & \textbf{0} \\
Frozen Text Encoder & 35.3M & 35.3M & 35.3M \\
\textbf{Total Deployed Parameters} & \textbf{0.23B} & \textbf{0.70B} & \textbf{2.22B} \\
\bottomrule
\end{tabular}
\end{table}

\textbf{Two-stage training setup.}
\Cref{tab:app_train_cfg} lists the training hyperparameters for the 2.1B PITA model.
Stage 1 pretrains from scratch at 256$\times$256 resolution, and Stage 2 fine-tunes at 384$\times$384 resolution with a longer text canvas while keeping normalized 2D RoPE coordinates anchored to the base grid.
During Stage 2, we reduce the Dual Bi-REPA weights from 0.50 to 0.06 once the middle-layer representation has converged, retaining semantic regularization while prioritizing high-resolution pixel fidelity and downstream task adaptation.
The 199M and 665M scaling runs in~\cref{fig:scaling} follow the same Stage-1 optimization setup so training token budgets align across scales.
In both stages, we apply Muon~\citep{jordan2024muon} to two-dimensional trunk weights and AdamW~\citep{loshchilov2019adamw} to embeddings, norms, and readout heads.

\textbf{Leak-free bidirectional text encoding for VQA.}
Because Flan-T5-Small is a bidirectional encoder, encoding a concatenated question-answer sequence once would leak answer information into the clean question prefix states.
Following the separation protocol of~\citet{li2026juice}, every VQA training pair with question prefix length $m$ is encoded twice.
First, the full sequence is passed through Flan-T5-Small and divided by 0.2 to produce target states $\mathbf{x}_T^{\text{full}} \in \mathbb{R}^{L \times d_T}$.
Second, all positions $\ell \ge m$ are zeroed out and the encoder attention mask is restricted strictly to $\ell < m + 1$, yielding answer-free prefix states $\mathbf{x}_T^{\text{pref}} \in \mathbb{R}^{L \times d_T}$ that never attend to answer tokens.
The effective training canvas $\mathbf{x}_T^{\text{eff}}$ overwrites all question prefix and padding positions with $\mathbf{x}_T^{\text{pref}}$ while retaining $\mathbf{x}_T^{\text{full}}$ only on valid answer slots,
\begin{equation}
\mathbf{x}_{T,\ell}^{\text{eff}} =
\begin{cases}
\mathbf{x}_{T,\ell}^{\text{pref}}, & \ell < m \text{ or slot } \ell \text{ is PAD}, \\
\mathbf{x}_{T,\ell}^{\text{full}}, & \text{otherwise}.
\end{cases}
\label{eq:app_qa_noleak}
\end{equation}
During both flow matching and detached readout head training, question prefix slots $\ell < m$ stay pinned to $\mathbf{x}_{T,\ell}^{\text{pref}}$ at $t_{T,\ell} = 0$, slots beyond the answer window $\ell \ge m + W$ are masked from attention, and answer slots receive forward noise.
At inference, only the question prefix is encoded with the identical mask $\ell < m + 1$, matching training prefix states exactly with zero answer leakage.

\begin{table}[!htbp]
\centering
\caption{\textbf{Two-stage training hyperparameters for the 2.1B PITA model.}}
\label{tab:app_train_cfg}
\small
\renewcommand{\arraystretch}{1.12}
\setlength{\tabcolsep}{8pt}
\begin{tabular}{@{}lcc@{}}
\toprule
\textbf{Hyperparameter} & \textbf{Stage 1 Pretraining} & \textbf{Stage 2 Fine-Tuning} \\
\midrule
Image Resolution and Visual Tokens & 256$\times$256, 256 tokens & 384$\times$384, 576 tokens \\
Text Canvas Length & 128 & 256 \\
Optimizer & Muon trunk + AdamW heads & Muon trunk + AdamW heads \\
Peak Learning Rate & 1$\times$10$^{\text{-3}}$ & 4.5$\times$10$^{\text{-5}}$ to 8$\times$10$^{\text{-5}}$ \\
Global Batch Size & 3,072 & 1,152 \\
Time Shift $\alpha$ & 2.2 & 5.8 \\
Image Base Time Distribution & LogitNormal, mean $-$0.2, std 0.9 & LogitNormal, mean $-$0.2, std 0.9 \\
Text Base Time Distribution & LogitNormal, mean 1.5, std 0.8 & LogitNormal, mean 1.5, std 0.8 \\
Text Noise Scale $\sigma_T$ and Weight $\lambda_T$ & 2.5 / 0.20 & 2.5 / 0.25 \\
Single-Pass CFG Prob. $p_{\text{cfg}}$ and Range $\omega$ & 0.50 / 1.5-5.0 & 0.70 / 1.5-7.0 \\
Text Conditioning Drop Prob. $p_{\text{drop}}$ & 0.10 & 0.10 \\
Dual Bi-REPA Weights $\lambda_{\text{gen}}$ / $\lambda_{\text{clean}}$ & 0.50 / 0.50 & 0.06 / 0.06 \\
Readout Cross-Entropy Weight $\lambda_{\text{CE}}$ & 0.20 & 0.20 \\
Readout Perturbation $\mu_\rho$ / $\sigma_\rho$ & 0.60 / 0.80 & 0.80 / 0.80 \\
Velocity Clamping Floor $t_{\min}$ & 0.05 & 0.05 \\
\bottomrule
\end{tabular}
\end{table}

\subsection{Controlled Comparison Protocol}
\label{app:fairness}

\textbf{Shared controls and parameter counts.}
\Cref{tab:app_fairness} details the setup for all controlled experiments in~\cref{sec:exp_controlled,sec:exp_ablations}.
Every run trains from scratch on identical multimodal data with global batch size 512, 256 visual tokens per image, identical step budgets, and the same evaluation harness.
Controlled PITA runs set $\sigma_T = 2.0$, $\lambda_T = 0.25$, $\lambda_{\text{gen}} = \lambda_{\text{clean}} = 0.50$, $\mu_\rho = 0.80$, and $\sigma_\rho = 0.80$.
All three paradigms share the same frozen 35.3M Flan-T5-Small text encoder; even before adding frozen visual codecs, the RAE flow trunks contain slightly more trainable parameters than PITA at both scales.

\textbf{Matched experimental settings and 60k schedules.}
We use matched experimental settings across all paradigms, as detailed in~\cref{tab:app_fairness}.
Under matched 25-step T2I and 16-step VQA budgets, RAE baselines receive twice the T2I NFE at 50 versus 25 due to two-pass CFG, and swapping ODE and ELF-SDE on VQA leaves cross-paradigm rankings unchanged, with 665M PITA reaching 1001.6 MME-P and 81.3 POPE under pure ODE at 60k steps.
For 60k-step runs, PITA resumes from its constant-learning-rate checkpoint before cosine decay starts, and RAE baselines resume from constant-learning-rate step 30k, so every 60k curve matches continuous from-scratch training.

\begin{table}[!htbp]
\centering
\caption{\textbf{Controlled paradigm comparison settings and parameter counts.}
All paradigms share the same data pool, task mixture, batch size, visual token count, and matched training and evaluation protocols in the 665M aligned comparison.}
\label{tab:app_fairness}
\small
\renewcommand{\arraystretch}{1.12}
\setlength{\tabcolsep}{7pt}
\begin{tabular}{@{}lccc@{}}
\toprule
\textbf{Specification} & \textbf{Raw-Pixel + Dual Bi-REPA} & \textbf{SigLIP2 + RAE} & \textbf{DINOv2 + RAE} \\
\midrule
665M Flow Backbone & 664.8M & 685.3M & 685.0M \\
Frozen Visual Codec & 0 & 0.89B & 0.77B \\
Total Auxiliary Parameters & 0.04B & 0.93B & 0.81B \\
665M Total Deployed & 0.70B & 1.62B & 1.50B \\
199M Flow Backbone & 199.1M & 224.6M & 224.4M \\
199M Total Deployed & 0.23B & 1.15B & 1.03B \\
\midrule
Data Pool & \multicolumn{3}{c}{15 shared manifests, 1.37M samples} \\
Task Mixture & \multicolumn{3}{c}{0.15 joint, 0.50 T2I, 0.35 VQA} \\
Batch Size \& Schedule & \multicolumn{3}{c}{512, 2k warmup, cosine tail} \\
Visual Tokens per Image & 256 & 256 & 256 \\
Native Input Resolution & 256$\times$256 raw RGB & 224$\times$224 codec & 224$\times$224 codec \\
Optimizer \& Peak LR & Muon, 1.5e-3 & Muon, 1.5e-3 & Muon, 1.5e-3 \\
Time Shift $\alpha$ & 2.2 & 8.485 & 8.0 \\
\midrule
T2I Sampling, 25 Steps & 25 NFE, 1-pass CFG 4.5 & 50 NFE, 2-pass CFG 5.0 & 50 NFE, 2-pass CFG 5.0 \\
VQA Sampling, 16 Steps & 32 NFE, CFG 3.0 & 32 NFE, CFG 3.0 & 32 NFE, CFG 3.0 \\
\bottomrule
\end{tabular}
\vspace{2pt}
\end{table}

\textbf{Exact training and inference FLOPs.}
\Cref{tab:app_exact_flops} reports exact 665M training and inference FLOPs measured via PyTorch FlopCounterMode, accounting for all backbone, readout, EMA CFG, text-encoder, and vision-teacher passes.
Per training sample, Raw-Pixel + Dual Bi-REPA uses 1.11$\times$ the FLOPs of SigLIP2 + RAE and 1.18$\times$ that of DINOv2 + RAE, while cutting single-query inference FLOPs by 2.1$\times$ on T2I and over 8$\times$ on VQA under default deployment budgets.

\begin{table}[!htbp]
\centering
\caption{\textbf{Exact per-sample training FLOPs and single-query inference FLOPs at the 665M scale.} Training values are in GFLOPs per sample and inference values are in TFLOPs per query under default deployment budgets with lowest totals in \textbf{bold}.}
\label{tab:app_exact_flops}
\small
\renewcommand{\arraystretch}{1.10}
\setlength{\tabcolsep}{7pt}
\begin{tabular}{lcccc}
\toprule
\textbf{Paradigm} & \textbf{Frozen Enc. / Teachers} & \textbf{Train Total}\,$\downarrow$ & \textbf{Infer T2I}\,$\downarrow$ & \textbf{Infer VQA}\,$\downarrow$ \\
\midrule
\rowcolor{oursbg}Raw-Pixel + Dual Bi-REPA & 261.1 & 1075.2 & \textbf{6.04} & \textbf{0.98} \\
Raw-Pixel w/o REPA & 5.0 & \textbf{813.4} & \textbf{6.04} & \textbf{0.98} \\
Frozen SigLIP2 + RAE & 217.2 & 967.3 & 12.72 & 8.22 \\
Frozen DINOv2 + RAE & 160.8 & 910.3 & 12.71 & 8.16 \\
\bottomrule
\end{tabular}
\end{table}

\subsection{Training Data, Curriculum, and Decontamination}
\label{app:data}

All training corpora come exclusively from public datasets with no proprietary data, spanning image-text captioning and generation datasets~\citep{chen2025blip3o,lin2014coco,lin2025uniworld,wang2025textatlas5m,chen2025sharegpt4o,chen2025opengpt4o,betker2023dalle3,sun2023journeydb,onoe2024docci} alongside visual understanding, spatial reasoning, diagram, and OCR datasets~\citep{goyal2017vqav2,hudson2019gqa,krishna2017vg,acharya2019tallyqa,johnson2017clevr,masry2022chartqa,mathew2021docvqa,biten2019stvqa,kembhavi2016ai2d,tong2024cambrian,xu2024visionflan,liu2023vsr,lu2022scienceqa,lu2021iconqa,kembhavi2017tqa,schwenk2022aokvqa,marino2019okvqa}, as summarized in~\cref{tab:app_data}.

\textbf{Stage 1 pretraining.}
The 199M, 665M, and 2.1B scaling models are trained from scratch at 256$\times$256 for 80,000 steps with a batch size of 3,072, covering 245.8M sample visits and 94.4B tokens.
The 45M-sample pool allocates 77.5\% sampling weight to image-text captions and 22.5\% to English visual understanding.
Recaptioned image-text pairs from the BLIP3o-Pretrain account for 65.5\% of Stage 1 weight, while synthetic compositional instruction sets are strictly held out for Stage 2.
Task routing uses 0.35 joint, 0.45 T2I, and 0.20 I2T, with all QA samples routed to I2T.

\textbf{Stage 2 fine-tuning and compute.}
Starting from the 2.1B Stage 1 checkpoint, Stage 2 trains at 384$\times$384 on 6.36M deduplicated public samples for 44.2k cumulative steps across multimodal SFT at batch size 1,152 and final refinement at batch size 288, totaling 49.1M sample visits and 40.9B tokens with EMA and checkpoint weight averaging.

\textbf{Pretraining scaling versus controlled comparisons.}
\Cref{fig:scaling} evaluates raw Stage 1 checkpoints trained on the broad 45M pretraining pool without synthetic compositional T2I instruction data, reaching 0.446 GenEval at 2.1B.
In contrast, \cref{fig:controlled_scaling,fig:controlled_flops,tab:transfer} and all ablations share a curated 1.37M pool across 15 identical manifests with 0.50 T2I, 0.35 VQA, and 0.15 joint routing so that paradigm differences separate clearly within 30k to 60k steps.
\Cref{tab:geneval,tab:vqa_main} report system-level comparisons across published models, whereas~\cref{sec:exp_controlled} isolates visual paradigms under identical data and training budgets.

\textbf{Benchmark decontamination.}
Before sharding, training corpora pass an automated decontamination filter against 13 evaluation benchmarks: VQAv2, OK-VQA, POPE, GQA, MME, MMBench, AI2D, ScienceQA-IMG, RealWorldQA, MMMU~\citep{yue2024mmmu}, SEED-Bench~\citep{li2024seedbench}, GenEval, and DPG-Bench.
Stage 1 excludes COCO validation IDs, Visual Genome bridge IDs, and exact or perceptual image duplicates.
Stage 2 applies the full four-part blacklist covering 41,452 image SHA-1 and 12,569 perceptual dHash64 signatures, 77,311 COCO validation and test IDs with 17,471 Visual Genome bridge IDs, 2,682 normalized GenEval and DPG-Bench prompts, and 7,524 normalized evaluation question stems of at least 40 characters.

\begin{table}[!htbp]
\centering
\caption{\textbf{Public training data composition across stages and controlled experiments.}}
\label{tab:app_data}
\footnotesize
\renewcommand{\arraystretch}{1.12}
\setlength{\tabcolsep}{6pt}
\begin{tabular}{@{}lc>{\raggedright\arraybackslash}p{0.58\textwidth}@{}}
\toprule
\textbf{Category} & \textbf{Share} & \textbf{Public Dataset Sources} \\
\midrule
\multicolumn{3}{@{}l}{\textbf{Stage 1: Pretraining, 256$\times$256}} \\
Image-Text Captions & 77.5\% & BLIP3o-Pretrain Long/Short, COCO train2014, UniWorld-1024, TextAtlas \\
VQA, OCR, MCQ & 22.5\% & VQAv2-train, GQA, VG, TallyQA, CLEVR, ChartQA, DocVQA, ST-VQA, AI2D-train, Cambrian-7M \\
\midrule
\multicolumn{3}{@{}l}{\textbf{Stage 2: High-Resolution SFT, 384$\times$384}} \\
Compositional \& Dense T2I & 8.5\% & BLIP3o-60k, ShareGPT-4o, OpenGPT-4o, DALL-E 3, JourneyDB, DOCCI, UniWorld-1024, COCO-bbox \\
General, Spatial, Binary VQA & 73.4\% & VQAv2-train, GQA-train, Vision-Flan, TallyQA, VSR, COCO-train paired QA, dense captions \\
Diagram, OCR, Knowledge & 18.1\% & AI2D-train, ScienceQA-train, ChartQA, DocVQA, ST-VQA, IconQA, TQA, A-OKVQA, OK-VQA-train \\
\midrule
\multicolumn{3}{@{}l}{\textbf{Controlled Comparison Pool, 256$\times$256}} \\
Curated Image-Text & 75.9\% & BLIP3o-Pretrain subset, BLIP3o-60k, ShareGPT-4o, OpenGPT-4o, DALL-E 3, DOCCI, COCO-train, TextAtlas \\
Curated VQA & 24.1\% & VQAv2-train, ScienceQA-train, general short and long VQA across 15 shared manifests \\
\bottomrule
\end{tabular}
\end{table}

\subsection{Evaluation Benchmarks and Latency Protocol}
\label{app:eval}

\textbf{Generation and understanding benchmarks.}
We evaluate image generation on GenEval using the official Mask2Former~\citep{cheng2022mask2former} and CLIP~\citep{radford2021clip} pipeline across all six subtasks, on DPG-Bench using the official mPLUG-Large~\citep{li2022mplug} evaluator across all five categories, and on COCO Karpathy 5k perceptual fidelity via FID~\citep{heusel2017fid}, CLIPScore~\citep{hessel2021clipscore}, PickScore~\citep{kirstain2023pickscore}, and HPSv2.1~\citep{wu2023hpsv2}.
For visual understanding, all local checkpoints and controlled baselines are scored with the same harness across VQAv2, GQA test-dev, POPE, MME-Perception, MMBench-dev, AI2D, OK-VQA, and ScienceQA-IMG.
For the main 2.1B model, VQAv2 in~\cref{tab:vqa_main} reports the official EvalAI test-dev2015 score, while controlled runs, ablations, step scaling, and resolution extrapolation report the 1,000-question val2014 split matching~\citet{li2026juice}.

\textbf{Editing, planning, and captioning.}
Local editing is evaluated on the 161 local-mask instances of PIE-Bench++ without post-processing pixel replacement using $K = 40$ steps, time shift $\alpha = 3.5$, and single-pass guidance $\omega = 3.4$ for $t_s \ge 0.20$ and $\omega = 1.0$ otherwise, reporting background PSNR, LPIPS~\citep{zhang2018lpips}, SSIM~\citep{wang2004ssim}, and exact out-of-patch pixel match.
Spatial planning follows~\citet{li2026juice} on multi-route JMaze and VSP FrozenLake up to unseen Level 8 grids under a 16-call budget, splitting 8 image and 8 text steps for sequential baselines and running 16 joint steps with $\alpha = 4.0$, $\sigma_T = 2.5$, and $\gamma = 1.0$ for coupled sampling.
Parallel text decoding is evaluated on all 5,000 images of the COCO Karpathy test split under a 16-step budget at equal image guidance $\omega_I = 3.0$, with $\gamma = 1.0$, delayed start step $s_0 = 8$, and threshold annealing from $\tau_{\text{start}} = 0.90$ to $\tau_{\text{end}} = 0.75$, measuring 5-reference CIDEr-D~\citep{vedantam2015cider} and generative perplexity from a frozen causal language model.

\textbf{Single-GPU latency measurement.}
All wall-clock latencies are measured on a single NVIDIA H200 GPU in bfloat16 precision at batch size 1 after warmup with CUDA stream synchronization.
Timings include every module required at inference, including external visual encoders and decoders for latent baselines and the bidirectional pixel interface, frozen text encoder, and text readout head for PITA.

\subsection{Step Scaling, Resolution Extrapolation, and Decoding Details}
\label{app:step_scaling}

\textbf{VQA inference step scaling.}
\Cref{tab:app_step_scaling} evaluates the 2.1B PITA model from 4 to 32 NFE on visual understanding at 384$\times$384 resolution.
Causal decoupling experiments in~\cref{tab:app_ht_decouple} confirm that this fast convergence comes from the continuous text flow trunk rather than the readout head $H_T$ bypassing denoising.
With delayed locking starting at $s_0 = \max(1, \lfloor K/2 \rfloor)$ over $s_0 \le s \le K - 2$, the 2-step 4-NFE VQA schedule satisfies $K - 2 = 0 < s_0 = 1$ and triggers zero locking events, yielding identical accuracy and latency with or without Manifold-Snap; Manifold-Snap activates only on multi-step open-ended generation such as 16-step captioning at $s_0 = 8$.

\textbf{Matched-NFE latency breakdown.}
\Cref{tab:matched_nfe_latency} breaks down single-GPU component latency on an NVIDIA H200 GPU under a matched 128-token text canvas across all models.
On T2I, removing the RAE decoder saves 8.0 to 8.2\,ms per image, while PITA's 28-layer raw-pixel trunk runs slightly slower per NFE than JUICE-2B's 26-layer latent trunk at 64.0 versus 54.6 to 54.9\,ms per NFE despite processing 2.94$\times$ more pixels.
Thus PITA's end-to-end T2I speedup over JUICE-2B comes primarily from halving NFE via single-pass CFG from 50 to 25 NFE, reaching 1605.2\,ms versus 2744.3 to 2756.0\,ms.
On VQA, removing the visual encoder saves 8.9 to 17.6\,ms per query, and PITA outperforms JUICE-2B even at matched 4-NFE and 32-NFE budgets at 326.6 versus 355.4 to 364.5\,ms and 2210.6 versus 2659.7 to 2661.0\,ms.
Under the Stage-2 default 256-token VQA canvas used in~\cref{tab:efficiency}, PITA 2.1B takes 379.5\,ms at 4 NFE, matching~\cref{tab:efficiency} within standard single-GPU run-to-run variation.

\begin{table}[!t]
\centering
\caption{\textbf{Matched-NFE single-GPU component latency on an NVIDIA H200 GPU.} All models run at batch size 1 in bfloat16 under a matched 128-token text canvas (ms), with lowest totals in \textbf{bold} and flagship PITA 2.1B shaded. In (a), 25-NFE JUICE-2B runs 1-pass without CFG and 50-NFE runs its default 25-step 2-pass CFG; in (b), all models run 2-pass VQA decoding.}
\label{tab:matched_nfe_latency}
\footnotesize
\renewcommand{\arraystretch}{1.00}
\setlength{\tabcolsep}{4.5pt}
\resizebox{\linewidth}{!}{
\begin{tabular}{lccccccccc}
\toprule
\multicolumn{10}{l}{\textit{(a) Text-to-image generation (ms)}} \\
\midrule
\textbf{Model} & \textbf{Res.} & \textbf{Vis. Tok.} & \textbf{CFG Mode} & \textbf{NFE} & \textbf{Text Enc.} & \textbf{Backbone} & \textbf{ms / NFE} & \textbf{Codec Dec.} & \textbf{Total}\,$\downarrow$ \\
\midrule
PITA 665M & 256$^2$ & 256 & 1-pass & 25 & 6.2 & 1071.7 & 42.9 & \textbf{0.0} & 1077.9 \\
PITA 665M & 384$^2$ & 576 & 1-pass & 25 & 6.3 & 1069.9 & 42.8 & \textbf{0.0} & \textbf{1076.2} \\
PITA 665M & 384$^2$ & 576 & 2-pass & 50 & 6.3 & 2121.0 & 42.4 & \textbf{0.0} & 2127.2 \\
PITA 2.1B & 256$^2$ & 256 & 1-pass & 25 & 6.3 & 1545.9 & 61.8 & \textbf{0.0} & 1552.2 \\
PITA 2.1B & 256$^2$ & 256 & 2-pass & 50 & 6.3 & 3080.1 & 61.6 & \textbf{0.0} & 3086.4 \\
\rowcolor{oursbg}PITA 2.1B & 384$^2$ & 576 & 1-pass & 25 & 6.3 & 1598.9 & 64.0 & \textbf{0.0} & 1605.2 \\
PITA 2.1B & 384$^2$ & 576 & 2-pass & 50 & 6.3 & 3114.4 & 62.3 & \textbf{0.0} & 3120.7 \\
JUICE-2B-DINO & 224$^2$ & 256 & None & 25 & 5.4 & 1377.5 & 55.1 & 8.2 & 1391.1 \\
JUICE-2B-DINO & 224$^2$ & 256 & 2-pass & 50 & 5.4 & 2730.7 & 54.6 & 8.2 & 2744.3 \\
JUICE-2B-SigLIP2 & 224$^2$ & 256 & None & 25 & 5.4 & 1376.7 & 55.1 & 8.0 & 1390.1 \\
JUICE-2B-SigLIP2 & 224$^2$ & 256 & 2-pass & 50 & 5.4 & 2742.6 & 54.9 & 8.0 & 2756.0 \\
\midrule
\multicolumn{10}{l}{\textit{(b) Visual question answering across matched NFE budgets (ms, canvas length 128)}} \\
\midrule
\textbf{Model} & \textbf{Res.} & \textbf{Vis. Tok.} & \textbf{Vis. Enc.} & \textbf{Text Enc.} & \textbf{4 NFE}\,$\downarrow$ & \textbf{8 NFE}\,$\downarrow$ & \textbf{16 NFE}\,$\downarrow$ & \textbf{32 NFE}\,$\downarrow$ & \\
\midrule
PITA 665M & 256$^2$ & 256 & \textbf{0.0} & 6.2 & \textbf{224.3} & \textbf{442.6} & \textbf{787.5} & \textbf{1468.7} & \\
PITA 665M & 384$^2$ & 576 & \textbf{0.0} & 6.2 & 226.2 & 445.5 & 790.5 & 1476.9 & \\
PITA 2.1B & 256$^2$ & 256 & \textbf{0.0} & 6.3 & 327.0 & 642.1 & 1140.3 & 2135.8 & \\
\rowcolor{oursbg}PITA 2.1B & 384$^2$ & 576 & \textbf{0.0} & 6.1 & 326.6 & 718.2 & 1215.3 & 2210.6 & \\
JUICE-2B-DINO & 224$^2$ & 256 & 8.9 & 5.5 & 355.4 & 683.3 & 1342.2 & 2659.7 & \\
JUICE-2B-SigLIP2 & 224$^2$ & 256 & 17.6 & 5.5 & 364.5 & 693.1 & 1347.5 & 2661.0 & \\
\bottomrule
\end{tabular}}
\end{table}

\begin{table}[!htbp]
\centering
\caption{\textbf{VQA accuracy of the 2.1B PITA model across inference NFE budgets at 384$\times$384 resolution.} Best results are in \textbf{bold}.}
\label{tab:app_step_scaling}
\small
\renewcommand{\arraystretch}{1.12}
\setlength{\tabcolsep}{7pt}
\begin{tabular}{@{}lcccccc@{}}
\toprule
\textbf{VQA Decoding Budget} & \textbf{VQAv2-val}\,$\uparrow$ & \textbf{POPE}\,$\uparrow$ & \textbf{GQA}\,$\uparrow$ & \textbf{MME-P}\,$\uparrow$ & \textbf{AI2D}\,$\uparrow$ & \textbf{SQA}\,$\uparrow$ \\
\midrule
\rowcolor{oursbg}4 NFE, 2 steps, CFG 2.5 & 70.7 & \textbf{87.6} & \textbf{59.3} & \textbf{1169.1} & \textbf{46.5} & 81.9 \\
8 NFE, 4 steps, CFG 3.0 & \textbf{70.8} & 87.5 & 59.2 & 1147.6 & 46.3 & 82.2 \\
32 NFE, 16 steps, CFG 3.0 & \textbf{70.8} & 87.5 & \textbf{59.3} & 1144.2 & 46.3 & \textbf{82.4} \\
\bottomrule
\end{tabular}
\end{table}

\textbf{Zero-shot resolution scaling and arbitrary aspect ratios.}
\label{app:extrapolation}
Without a fixed-resolution visual codec, the 2.1B model trained exclusively on square images up to 384$\times$384 generalizes zero-shot to lower token counts, higher resolution, and unseen non-square aspect ratios through two mechanisms.
First, for spatial coordinates on a patch grid of size $G_H \times G_W$, isotropic 2D RoPE scaling by $G_{\text{base}} / \sqrt{G_H G_W}$ preserves square pixel geometry and keeps coordinate spans close to the training range.
On non-square prompts, it outperforms per-axis anisotropic normalization at 34.43 versus 33.78 CLIPScore.
Second, regional SNR conservation in~\cref{eq:app_tshift} predicts $\alpha \propto \sqrt{H'W' / HW}$.
Accordingly, across area-matched unseen aspect ratios at 576 to 588 visual tokens, the predicted time shift stays fixed at the native $\alpha = 5.5$ with zero hyperparameter tuning.
When increasing area from 384$\times$384 to 512$\times$512, strict linear SNR scaling yields an upper bound of $\alpha = 7.33$, which over-concentrates a fixed 25-step Euler grid near $t = 1$ beyond $\alpha_{\text{train}} = 5.8$.
Applying a conservative increment to $\alpha = 6.0$ varies by only 0.002 in GenEval across $\alpha \in [5.5, 6.5]$, confirming smooth stability.
As shown in~\cref{tab:app_extrapolation}, zero-shot downscaling to 256$\times$256 at exact 256-token parity with JUICE retains 0.858 GenEval alongside strong VQA scores, while zero-shot 512$\times$512 retains over 98\% of native GenEval and matches or improves VQAv2-val, POPE, and ScienceQA-IMG.
Non-square generation in~\cref{tab:app_aspect_ratio} reaches 0.848 to 0.882 GenEval across four unseen aspect ratios without retraining.

\begin{table}[!t]
\centering
\caption{\textbf{Zero-shot resolution scaling on the 2.1B PITA model.}}
\label{tab:app_extrapolation}
\small
\renewcommand{\arraystretch}{1.12}
\setlength{\tabcolsep}{7pt}
\begin{tabular}{@{}lcccccc@{}}
\toprule
\textbf{Inference Resolution} & \textbf{Visual Tokens} & \textbf{GenEval}\,$\uparrow$ & \textbf{VQAv2-val}\,$\uparrow$ & \textbf{POPE}\,$\uparrow$ & \textbf{MME-P}\,$\uparrow$ & \textbf{SQA}\,$\uparrow$ \\
\midrule
Zero-Shot 256$\times$256 & 256 & 0.858 & 69.0 & 86.3 & 1146.5 & 80.6 \\
Native 384$\times$384 & 576 & 0.886 & 70.7 & 87.6 & 1169.1 & 81.9 \\
Zero-Shot 512$\times$512 & 1,024 & 0.869 & 71.0 & 87.8 & 1131.0 & 82.0 \\
\bottomrule
\end{tabular}
\end{table}

\begin{table}[!htbp]
\centering
\caption{\textbf{Zero-shot non-square aspect-ratio generation on the square-trained 2.1B PITA model.} All runs use isotropic 2D RoPE scaling at 25 NFE with unchanged shift $\alpha = 5.5$. Best zero-shot scores are in \textbf{bold}, and ``--'' marks the native reference omitted from the non-square CLIPScore sweep.}
\label{tab:app_aspect_ratio}
\footnotesize
\renewcommand{\arraystretch}{1.10}
\setlength{\tabcolsep}{5pt}
\begin{tabular*}{\columnwidth}{@{\extracolsep{\fill}}lcccc@{}}
\toprule
\textbf{Aspect Ratio and Resolution} & \textbf{Tokens} & \textbf{Shift $\alpha$} & \textbf{GenEval}\,$\uparrow$ & \textbf{CLIPScore}\,$\uparrow$ \\
\midrule
Native 1:1, 384$\times$384 & 576 & 5.5 & 0.886 & -- \\
\midrule
Zero-Shot 9:16, 288$\times$512 & 576 & 5.5 & \textbf{0.882} & 33.89 \\
Zero-Shot 3:4, 336$\times$448 & 588 & 5.5 & 0.879 & 34.28 \\
Zero-Shot 4:3, 448$\times$336 & 588 & 5.5 & 0.873 & \textbf{34.29} \\
Zero-Shot 16:9, 512$\times$288 & 576 & 5.5 & 0.848 & 33.87 \\
\bottomrule
\end{tabular*}
\end{table}

\textbf{Extended COCO Karpathy 5k decoding metrics.}
\Cref{tab:app_coco_full} expands~\cref{tab:ablate_decode} on the pretrained 2.1B backbone under a 16-step budget at equal guidance $\omega_I = 3.0$ with effective step counts, 1,000-sample generative perplexity, out-of-vocabulary rate, and adjacent repetition rate across all 5,000 images.
Full-Clamping at $\tau = 0$ sharply increases adjacent repetition over ELF-SDE, which explains its higher perplexity, whereas Manifold-Snap achieves the best score on every metric.
On the fine-tuned 384$\times$384 model under prompted short captioning, Manifold-Snap similarly cuts effective steps from 16.00 to 9.72 and latency from 2388\,ms to 1568\,ms while reaching 83.2 CIDEr and lowering Full-Clamping adjacent repetition from 3.72\% to 0.47\%.
Component and locking-target ablations for Manifold-Snap are reported in Appendix~\ref{app:ablate_full}.

\begin{table}[!t]
\centering
\caption{\textbf{Extended parallel text decoding metrics on COCO Karpathy 5k.} Evaluated under a 16-step budget at equal guidance $\omega_I = 3.0$ on the pretrained 2.1B backbone, with best results in \textbf{bold}.}
\label{tab:app_coco_full}
\small
\renewcommand{\arraystretch}{1.12}
\setlength{\tabcolsep}{6.5pt}
\begin{tabular}{@{}lcccccc@{}}
\toprule
\textbf{Decoding Strategy} & \textbf{Latency}\,$\downarrow$ & \textbf{Eff. Steps}\,$\downarrow$ & \textbf{CIDEr}\,$\uparrow$ & \textbf{Gen-PPL}\,$\downarrow$ & \textbf{OOV \%}\,$\downarrow$ & \textbf{Adj. Rep. \%}\,$\downarrow$ \\
\midrule
Standard ODE & 2131\,ms & 16.00 & 7.2 & 54.4 & 5.66 & 0.33 \\
ELF-SDE & 2139\,ms & 16.00 & 59.0 & 41.2 & 4.08 & 0.45 \\
Full-Clamping ($\tau = 0$) & 2219\,ms & 16.00 & 63.3 & 58.4 & 4.28 & 2.58 \\
\rowcolor{oursbg}Manifold-Snap (Ours) & \textbf{1534\,ms} & \textbf{10.08} & \textbf{65.1} & \textbf{36.9} & \textbf{3.48} & \textbf{0.32} \\
\bottomrule
\end{tabular}
\end{table}

\section{Additional Ablations}
\label{app:ablate_full}

\begin{table}[!htbp]
\centering
\caption{\textbf{Fine-grained VSP FrozenLake error decomposition across 600 maps from Levels 3 to 8 under a matched 16-call budget.} Best results per metric are in \textbf{bold}, and our coupled sampler is shaded.}
\label{tab:app_vsp_breakdown}
\footnotesize
\renewcommand{\arraystretch}{1.12}
\setlength{\tabcolsep}{7pt}
\begin{tabular}{lcccc}
\toprule
\multicolumn{5}{l}{\textit{Per-level decomposition: Text Success / Visual Path Valid / Joint Consistent in percent}} \\
\textbf{Sampler} & \textbf{Lv3-6, $n=400$} & \textbf{Lv7, $n=100$} & \textbf{Lv8, $n=100$} & \textbf{Overall, $n=600$} \\
\midrule
Independent & 99.5 / \textbf{99.8} / 99.2 & 94.0 / \textbf{100.0} / 93.0 & 88.0 / \textbf{97.0} / 88.0 & 96.7 / \textbf{99.3} / 96.3 \\
Text$\to$Img & 99.5 / 99.5 / 99.2 & 94.0 / \textbf{100.0} / 93.0 & 88.0 / \textbf{97.0} / 88.0 & 96.7 / 99.2 / 96.3 \\
Img$\to$Text & \textbf{100.0} / \textbf{99.8} / \textbf{99.5} & \textbf{99.0} / \textbf{100.0} / \textbf{99.0} & \textbf{97.0} / \textbf{97.0} / \textbf{96.0} & \textbf{99.3} / \textbf{99.3} / \textbf{98.8} \\
\rowcolor{oursbg}Coupled & 99.8 / \textbf{99.8} / 99.2 & 98.0 / \textbf{100.0} / 98.0 & \textbf{97.0} / \textbf{97.0} / \textbf{96.0} & 99.0 / \textbf{99.3} / 98.5 \\
\midrule
\multicolumn{5}{l}{\textit{Stratified by ground-truth maximum consecutive identical-move run length: Text Success / Joint Consistent in percent}} \\
\textbf{Sampler} & \textbf{Run = 1, $n=187$} & \textbf{Run = 2, $n=206$} & \textbf{Run = 3, $n=109$} & \textbf{Run $\ge$ 4, $n=98$} \\
\midrule
Independent & \textbf{100.0} / \textbf{100.0} & 99.0 / 98.5 & 94.5 / 94.5 & 87.8 / 86.7 \\
Text$\to$Img & \textbf{100.0} / \textbf{100.0} & 99.0 / 98.5 & 94.5 / 94.5 & 87.8 / 86.7 \\
Img$\to$Text & \textbf{100.0} / \textbf{100.0} & \textbf{100.0} / \textbf{99.0} & \textbf{100.0} / \textbf{99.1} & \textbf{95.9} / \textbf{95.9} \\
\rowcolor{oursbg}Coupled & \textbf{100.0} / \textbf{100.0} & 99.5 / 98.5 & \textbf{100.0} / \textbf{99.1} & 94.9 / 94.9 \\
\bottomrule
\end{tabular}
\end{table}

\textbf{Early 2.1B verification of Dual Bi-REPA.}
While~\cref{tab:ablate_665m} isolates the clean-image alignment pathway at 665M with fixed dual teachers, \cref{tab:app_ablate_clean} verifies the combined upgrade from standard single-teacher noisy REPA to bidirectional Dual Bi-REPA at the 2.1B scale after 10k Stage-1 pretraining steps.
Because both the teacher set and the clean pathway change together in this 2.1B check, it serves as a large-scale sanity check rather than a single-factor pathway ablation.
Under this early 10k general pretraining budget, gains on fine-grained grounding and compositional reasoning remain large, with GQA rising more than at 665M alongside great improvements on POPE and MME-Perception.
The narrower VQAv2 margin relative to the 30k curated 665M run reflects both the broader Stage-1 corpus and larger backbone capacity fitting basic VQA answer patterns faster even without clean-path supervision, whereas hallucination control and spatial grounding continue to benefit clearly from bidirectional alignment.

\begin{table}[!htbp]
\centering
\caption{\textbf{Early 2.1B verification comparing single-teacher noisy REPA and bidirectional Dual Bi-REPA after 10k Stage-1 steps.} Better results are in \textbf{bold}.}
\label{tab:app_ablate_clean}
\small
\renewcommand{\arraystretch}{1.12}
\setlength{\tabcolsep}{7pt}
\begin{tabular}{@{}lcccc@{}}
\toprule
\textbf{2.1B Alignment Configuration} & \textbf{VQAv2-val}\,$\uparrow$ & \textbf{GQA}\,$\uparrow$ & \textbf{POPE}\,$\uparrow$ & \textbf{MME-P}\,$\uparrow$ \\
\midrule
DINOv2, noisy only & 47.4 & 41.4 & 71.1 & 735.7 \\
\rowcolor{oursbg}Dual Bi-REPA, bidirectional & \textbf{49.4} & \textbf{47.4} & \textbf{79.4} & \textbf{797.8} \\
\bottomrule
\end{tabular}
\end{table}

\textbf{Sub-patch trajectory pinning ablation.}
\Cref{tab:app_pie_pasteback} expands~\cref{tab:pie_bench} on the 161 local-mask instances of PIE-Bench++ by ablating sub-patch trajectory pinning in~\cref{eq:app_subpatch} and reporting both whole-image and edit-region CLIP alignment.
Even without sub-patch pinning, fixing unedited patches at $t = 0$ guarantees 100.0\% exact out-of-patch pixels.
Adding sub-patch trajectory pinning along boundary patches raises background PSNR by 7.13\,dB and cuts background LPIPS by more than half, while achieving the highest whole-image CLIP score and staying close to JUICE-2B-DINO on edit-region CLIP without edit-specific fine-tuning.

\begin{table}[!t]
\centering
\caption{\textbf{Sub-patch trajectory pinning ablation and CLIP alignment on PIE-Bench++ across 161 scenes.} Best results are in \textbf{bold}.}
\label{tab:app_pie_pasteback}
\small
\renewcommand{\arraystretch}{1.12}
\setlength{\tabcolsep}{7pt}
\begin{tabular}{@{}lccccc@{}}
\toprule
\textbf{Method} & \textbf{BG PSNR}\,$\uparrow$ & \textbf{BG LPIPS}\,$\downarrow$ & \textbf{Out-Patch Exact}\,$\uparrow$ & \textbf{CLIP Whole}\,$\uparrow$ & \textbf{CLIP Edit}\,$\uparrow$ \\
\midrule
JUICE-2B-SigLIP2 & 21.23 & 0.0875 & 0.0\% & 29.67 & 26.25 \\
JUICE-2B-DINO & 22.05 & 0.0732 & 0.0\% & 30.46 & \textbf{26.92} \\
\midrule
PITA 2.1B, Patch-Only & 22.04 & 0.0904 & \textbf{100.0\%} & \textbf{30.60} & 26.57 \\
\rowcolor{oursbg}PITA 2.1B, Sub-Patch Guidance & \textbf{29.17} & \textbf{0.0394} & \textbf{100.0\%} & \textbf{30.60} & 26.61 \\
\bottomrule
\end{tabular}
\end{table}

\textbf{Decoupling continuous text flow from the readout head.}
To test whether low-NFE VQA accuracy comes from continuous flow convergence or from the 133.9M readout head $H_T$ bypassing flow denoising via visual features $\mathbf{s}_I$, \Cref{tab:app_ht_decouple} applies zero-training causal interventions on the 2.1B model across VQAv2-val, full POPE, and MME-Perception.
Bypassing flow denoising at 0 steps collapses accuracy across all three benchmarks even with full $H_T$ and clean image access, whereas once continuous flow runs for 1 to 2 steps, masking all visual cross-attention keys $\mathbf{s}_I$ inside $H_T$ leaves accuracy unchanged.
At the same time, replacing $H_T$ with parameter-free cosine nearest-neighbor lookup against the 32,128 frozen Flan-T5 embeddings still matches binary POPE and MME-Perception but drops open-vocabulary VQAv2 by 4.2 points.
Together, these interventions show that the continuous flow trunk resolves visual reasoning in 1 to 2 $x$-prediction steps, while the learned readout head $H_T$ remains essential for open-vocabulary lexical decoding and calibrated Manifold-Snap token probabilities, with its visual cross-attention removable in future lightweight designs.

\begin{table}[!t]
\centering
\caption{\textbf{Causal decoupling of continuous text flow and the readout head $H_T$ on PITA 2.1B at 384$\times$384.} Best results are in \textbf{bold}, and the default setting is shaded. All rows evaluate the same checkpoint under the protocol of~\cref{tab:app_step_scaling} across VQAv2-val 1k, full POPE 9k, and MME-Perception.}
\label{tab:app_ht_decouple}
\small
\renewcommand{\arraystretch}{1.10}
\setlength{\tabcolsep}{10pt}
\begin{tabular}{@{}lccc@{}}
\toprule
\textbf{Flow Steps and Readout Intervention} & \textbf{VQAv2-val}\,$\uparrow$ & \textbf{POPE}\,$\uparrow$ & \textbf{MME-P}\,$\uparrow$ \\
\midrule
0 steps, pure noise, full $H_T$ & 25.3 & 39.9 & 220.7 \\
0 steps, zero answer, full $H_T$ & 9.0 & 4.9 & 15.5 \\
\midrule
1 step, 1 NFE, full $H_T$ & \textbf{71.2} & \textbf{87.6} & 1159.9 \\
1 step, 2 NFE, full $H_T$ & 70.4 & \textbf{87.6} & 1156.7 \\
\midrule
\rowcolor{oursbg}2 steps, 4 NFE, full $H_T$, default & 70.7 & \textbf{87.6} & \textbf{1169.1} \\
2 steps, 4 NFE, $H_T$ w/o visual cross-attn & 70.8 & 87.5 & 1168.5 \\
2 steps, 4 NFE, 0-param T5 cosine NN & 66.5 & \textbf{87.6} & 1162.1 \\
\midrule
16 steps, 32 NFE, full $H_T$ & 70.8 & 87.5 & 1144.2 \\
16 steps, 32 NFE, $H_T$ w/o visual cross-attn & 70.8 & 87.5 & 1144.2 \\
16 steps, 32 NFE, 0-param T5 cosine NN & 67.1 & 87.5 & 1144.2 \\
\bottomrule
\end{tabular}
\end{table}

\textbf{Manifold-Snap component and locking-target ablation.}
\Cref{tab:app_snap_ablation} isolates each rule and locking target of Manifold-Snap on all 5,000 COCO Karpathy test images under the same 16-step budget at $\omega_I = 3.0$.
Removing the delayed start collapses fluency and spikes adjacent repetition, removing early exit removes the latency gain, and duplicate suppression blocks 1.39\% of candidate slots to cut adjacent repetition without hurting CIDEr.
Locking onto the CFG-extrapolated endpoint degrades perplexity relative to the unguided on-manifold prediction $\hat{\mathbf{x}}_{T,c}$, consistent with Proposition~\ref{prop:sde_decode}, while external T5 re-encoding adds latency and slightly increases repetition.

\begin{table}[!htbp]
\centering
\caption{\textbf{Component and locking-target ablation of Manifold-Snap on COCO Karpathy 5k.} Evaluated under a 16-step budget at $\omega_I = 3.0$ in a dedicated ablation timing pass, with best values in \textbf{bold}.}
\label{tab:app_snap_ablation}
\small
\renewcommand{\arraystretch}{1.10}
\setlength{\tabcolsep}{6.5pt}
\begin{tabular}{@{}lccccc@{}}
\toprule
\textbf{Manifold-Snap Variant} & \textbf{Latency}\,$\downarrow$ & \textbf{Eff. Steps}\,$\downarrow$ & \textbf{CIDEr}\,$\uparrow$ & \textbf{Gen-PPL}\,$\downarrow$ & \textbf{Adj. Rep. \%}\,$\downarrow$ \\
\midrule
\rowcolor{oursbg}Manifold-Snap, Full & 1513\,ms & 10.08 & 65.1 & \textbf{36.9} & \textbf{0.32} \\
\midrule
w/o delay, $s_0 = 0$ & 1389\,ms & \textbf{5.66} & 61.8 & 345.3 & 2.37 \\
Shorter delay, $s_0 = 4$ & \textbf{1170\,ms} & 7.46 & \textbf{65.8} & 46.0 & 0.86 \\
w/o threshold annealing & 1627\,ms & 9.95 & 65.2 & \textbf{36.9} & \textbf{0.32} \\
w/o duplicate suppression & 1388\,ms & 9.68 & 65.1 & 37.0 & 0.41 \\
w/o early exit & 2640\,ms & 16.00 & 65.0 & 37.2 & 0.33 \\
\midrule
Lock CFG endpoint $\hat{\mathbf{x}}_{T,\mathrm{cfg}}$ & 1642\,ms & 10.08 & 64.9 & 38.4 & 0.34 \\
Lock external T5 re-encode & 1664\,ms & 9.90 & 65.3 & 37.1 & 0.39 \\
\bottomrule
\end{tabular}
\end{table}

\textbf{Perceptual preference, sharpness, and COCO FID.}
To complement prompt-following accuracy, \cref{tab:app_coco5k_fidelity} evaluates human preference, high-frequency sharpness, and COCO distributional distance across all 4,260 DPG-Bench generations and 5,000 COCO Karpathy test captions under an identical offline pipeline.
On dense DPG-Bench prompts at half the NFE of JUICE-2B and over five times fewer steps than MF-1, PITA achieves the highest HPSv2.1 across all five unified models, outperforms both JUICE-2B baselines and Janus-Pro-1B on PickScore, and closely matches JUICE-2B-SigLIP2 on CLIPScore.
Evaluating all outputs on a common 384$\times$384 canvas also shows a clear advantage in fine spatial detail.
PITA delivers 3.0$\times$ to 4.0$\times$ higher Laplacian sharpness than frozen-RAE baselines and 1.5$\times$ higher sharpness than the native-384$\times$384 Janus-Pro-1B model.
On COCO Karpathy 5k, PITA outperforms JUICE-2B-DINO on HPSv2.1 and PickScore at half the NFE and achieves 2.3$\times$ to 3.3$\times$ higher sharpness than both JUICE-2B models, moving much closer to the 8.37 sharpness of real COCO photographs.

\begin{table}[!htbp]
\centering
\caption{\textbf{Perceptual preference, sharpness, and COCO FID.} Sharpness is mean absolute Laplacian energy ($\times 100$) on a 384$\times$384 canvas. Best generated scores per block are in \textbf{bold}, $\dagger$ marks autoregressive steps, and ``--'' indicates not applicable.}
\label{tab:app_coco5k_fidelity}
\footnotesize
\renewcommand{\arraystretch}{1.12}
\setlength{\tabcolsep}{7pt}
\begin{tabular}{lcccccc}
\toprule
\textbf{Model} & \textbf{NFE}\,$\downarrow$ & \textbf{HPSv2.1}\,$\uparrow$ & \textbf{PickScore}\,$\uparrow$ & \textbf{CLIPScore}\,$\uparrow$ & \textbf{Sharpness}\,$\uparrow$ & \textbf{FID-5k}\,$\downarrow$ \\
\midrule
\multicolumn{7}{l}{\textit{DPG-Bench ($N = 4{,}260$)}} \\
\addlinespace[2pt]
Janus-Pro-1B, 384$^2$ & 576\textsuperscript{\dag} & 25.91 & 21.30 & 34.61 & 5.81 & -- \\
MF-1, 224$^2$ & 128 & 27.78 & \textbf{21.83} & 34.87 & 2.43 & -- \\
JUICE-2B-DINO, 224$^2$ & 50 & 25.84 & 21.60 & 35.14 & 2.23 & -- \\
JUICE-2B-SigLIP2, 224$^2$ & 50 & 27.68 & 21.63 & \textbf{35.46} & 2.95 & -- \\
\rowcolor{oursbg}PITA 2.1B, 384$^2$ & \textbf{25} & \textbf{28.78} & 21.71 & 35.39 & \textbf{8.86} & -- \\
\midrule
\multicolumn{7}{l}{\textit{COCO Karpathy 5k ($N = 5{,}000$)}} \\
\addlinespace[2pt]
\textit{Real COCO reference} & -- & \textit{24.90} & \textit{21.17} & \textit{30.37} & \textit{8.37} & -- \\
JUICE-2B-DINO, 224$^2$ & 50 & 27.94 & 22.46 & 32.69 & 1.72 & \textbf{33.15} \\
JUICE-2B-SigLIP2, 224$^2$ & 50 & \textbf{29.74} & \textbf{22.59} & \textbf{33.00} & 2.39 & 33.18 \\
\rowcolor{oursbg}PITA 2.1B, 384$^2$ & \textbf{25} & 29.51 & 22.49 & 32.46 & \textbf{5.60} & 37.04 \\
\bottomrule
\end{tabular}
\end{table}

\textbf{Sampling variance, checkpoint stability, and paired significance.}
Across five independent sampling seeds on the 2.1B model, PITA obtains 0.883$\pm$0.004 on GenEval and 85.4$\pm$0.1 on DPG-Bench; across three adjacent final checkpoints, scores vary by only 0.0014 on GenEval and 0.1 on DPG-Bench.
\Cref{tab:app_stat_sig} reports 10,000-resample paired bootstrap tests against locally evaluated JUICE-2B baselines under the identical harness, including matched local VQAv2-val scoring.
At half the generation NFE and one-eighth the VQA NFE, PITA achieves statistical parity with JUICE-2B-DINO on GenEval and with JUICE-2B-SigLIP2 on DPG-Bench, VQAv2-val, and GQA, while delivering statistically significant gains on every remaining metric.

\begin{table}[!htbp]
\centering
\caption{\textbf{Paired bootstrap significance tests over 10,000 resamples of PITA 2.1B against locally evaluated JUICE-2B baselines under an identical harness.} Differences $\Delta$ are in percentage points, and \textbf{bold} marks $p < 0.05$.}
\label{tab:app_stat_sig}
\small
\renewcommand{\arraystretch}{1.10}
\setlength{\tabcolsep}{7pt}
\begin{tabular}{@{}lcccc@{}}
\toprule
 & \multicolumn{2}{c}{\textbf{PITA vs.\ JUICE-2B-DINO}} & \multicolumn{2}{c}{\textbf{PITA vs.\ JUICE-2B-SigLIP2}} \\
\cmidrule(lr){2-3}\cmidrule(lr){4-5}
\textbf{Benchmark} & $\Delta$ (pp) & $p$-value & $\Delta$ (pp) & $p$-value \\
\midrule
GenEval, macro & $+$0.20 & 0.840 & \textbf{$+$2.12} & \textbf{0.047} \\
DPG-Bench & \textbf{$+$1.03} & \textbf{0.024} & $+$0.19 & 0.685 \\
VQAv2-val, local 1k & \textbf{$+$4.52} & \textbf{$<$0.001} & $-$0.46 & 0.731 \\
GQA & \textbf{$+$2.93} & \textbf{$<$0.001} & $-$0.65 & 0.120 \\
POPE & \textbf{$+$5.09} & \textbf{$<$0.001} & \textbf{$+$3.62} & \textbf{$<$0.001} \\
AI2D & \textbf{$+$13.78} & \textbf{$<$0.001} & \textbf{$+$10.64} & \textbf{$<$0.001} \\
OK-VQA & \textbf{$+$10.45} & \textbf{$<$0.001} & \textbf{$+$5.70} & \textbf{$<$0.001} \\
ScienceQA-IMG & \textbf{$+$9.51} & \textbf{$<$0.001} & \textbf{$+$2.80} & \textbf{0.009} \\
\bottomrule
\end{tabular}
\end{table}

\section{Additional Mechanistic Analysis}
\label{app:mechanisms}
\label{app:subspace}

\textbf{Middle-layer semantic peaking and late-layer pixel recovery.}
Probing all 24 joint multimodal blocks $L_1$ to $L_{24}$ of the 2.1B PITA backbone reveals a clear functional division across depth.
On clean raw-pixel inputs, linear CKA~\citep{kornblith2019similarity} to both DINOv2 and SigLIP2 rises monotonically from early blocks to peak at the alignment layer $L_{10}$ before declining smoothly toward $L_{24}$.
High-frequency pixel reconstructability measured by linear probe $R^2$ follows the inverse trajectory on both clean and noisy inputs, dropping from early layers to a sharp minimum at $L_{10}$ and rebounding strongly toward $L_{24}$.
Early blocks therefore abstract raw RGB pixels into a compact semantic representation at $L_{10}$, while deeper blocks restore fine-grained spatial detail for pixel generation.

\textbf{Exact random-subspace overlap baseline.}
To quantify how geometric and semantic information coexist at $L_{\text{align}}$ inside hidden space $\mathbb{R}^d$, we fit held-out ridge linear readouts $\mathbf{W}_{\text{DINO}} \in \mathbb{R}^{d \times d_{\text{DINO}}}$ and $\mathbf{W}_{\text{SigLIP2}} \in \mathbb{R}^{d \times d_{\text{SigLIP2}}}$ mapping middle-layer features to DINOv2 and SigLIP2 targets.
Let $\mathbf{U}, \mathbf{V} \in \mathbb{R}^{d \times k}$ denote orthonormal bases of their top-$k$ left singular subspaces satisfying $\mathbf{U}^\top\mathbf{U} = \mathbf{V}^\top\mathbf{V} = \mathbf{I}_k$, and let $\{\theta_i\}_{i=1}^{k}$ be the principal angles between the two subspaces.
We define their mean squared cosine overlap as
\begin{equation}
\mathrm{Overlap}(\mathbf{U}, \mathbf{V}) = \frac{1}{k}\sum_{i=1}^{k}\cos^2\theta_i,
\label{eq:app_overlap_def}
\end{equation}
while its complement $1 - \mathrm{Overlap}(\mathbf{U}, \mathbf{V})$ measures teacher-specific orthogonal energy.

By orthogonal invariance of the Frobenius norm, this overlap equals $\frac{1}{k}\mathrm{tr}(\mathbf{U}\mathbf{U}^\top\mathbf{V}\mathbf{V}^\top)$.
As a standard random baseline, two independent isotropic $k$-dimensional subspaces in $\mathbb{R}^d$ satisfy $\mathbb{E}[\mathbf{V}\mathbf{V}^\top] = (k/d)\mathbf{I}_d$ by rotational invariance, yielding expected overlap $k/d$.
For $k = 64$, this exact isotropic null baseline is 0.083 at $d = 768$ and 0.036 at $d = 1792$.

\textbf{Shared visual core plus teacher-specific directions.}
\Cref{tab:app_subspace} compares the top-64 geometric and semantic readout subspaces across unaligned, single-teacher, and dual-teacher controls at both 199M and 2.1B scales.
In randomly initialized or unaligned raw-pixel models, both linear readouts collapse onto shared low-level patch statistics, producing high overlap alongside weak teacher alignment.
Single-teacher supervision raises alignment to the supervised teacher while leaving the complementary teacher weaker and orthogonal energy lower.
Under Dual Bi-REPA, both 199M and 2.1B backbones retain a strong shared visual core far above the isotropic random baseline $k/d$ while markedly expanding teacher-specific orthogonal energy relative to unaligned and single-teacher controls.
This internalized dual organization persists through final 384$\times$384 fine-tuning even after reducing the alignment weight in Stage 2, supporting simultaneous held-out linear readout of both DINOv2 and SigLIP2 from a single middle layer.

\begin{table}[!htbp]
\centering
\caption{\textbf{Controlled middle-layer alignment and top-64 readout subspace analysis across 199M and 2.1B scales.} Read.\ denotes held-out ridge linear readout cosine similarity, best alignment scores per scale are in \textbf{bold}, and analytical random overlap $k/d$ is 0.083 at 199M and 0.036 at 2.1B.}
\label{tab:app_subspace}
\renewcommand{\arraystretch}{1.12}
\setlength{\tabcolsep}{6pt}
\resizebox{\textwidth}{!}{%
\begin{tabular}{lccccccc}
\toprule
\textbf{Model and Alignment Control} & \textbf{Layer} & \textbf{CKA DINO}\,$\uparrow$ & \textbf{CKA SigLIP2}\,$\uparrow$ & \textbf{Read. DINO}\,$\uparrow$ & \textbf{Read. SigLIP2}\,$\uparrow$ & \textbf{Shared Overlap} & \textbf{Orth. Energy \%} \\
\midrule
199M, Random Init & $L_6$ & 0.283 & 0.102 & 0.326 & 0.480 & 0.823 & 17.7 \\
199M, No REPA, 30k & $L_6$ & 0.229 & 0.109 & 0.323 & 0.488 & 0.793 & 20.7 \\
199M, DINOv2, $t > 0$, 30k & $L_6$ & 0.540 & 0.246 & 0.473 & 0.517 & 0.729 & 27.1 \\
199M, SigLIP2, bi., 30k & $L_6$ & 0.409 & \textbf{0.500} & 0.418 & \textbf{0.602} & 0.680 & 32.0 \\
\rowcolor{oursbg}199M, Dual Bi-REPA, 30k & $L_6$ & \textbf{0.637} & 0.386 & \textbf{0.545} & 0.567 & 0.635 & 36.6 \\
\midrule
2.1B, DINOv2, $t > 0$, 10k & $L_{10}$ & 0.632 & 0.285 & 0.492 & 0.522 & 0.738 & 26.2 \\
2.1B, Dual Bi-REPA, 10k & $L_{10}$ & \textbf{0.689} & \textbf{0.409} & \textbf{0.547} & \textbf{0.565} & 0.644 & 35.6 \\
\rowcolor{oursbg}2.1B, Dual Bi-REPA, final & $L_{10}$ & \textbf{0.689} & 0.379 & 0.546 & 0.554 & 0.657 & 34.3 \\
\bottomrule
\end{tabular}}
\end{table}

\FloatBarrier
\section{Additional Qualitative Results}
\label{app:qualitative}

\begin{figure}[p]
\centering
\includegraphics[width=\textwidth,height=0.88\textheight,keepaspectratio]{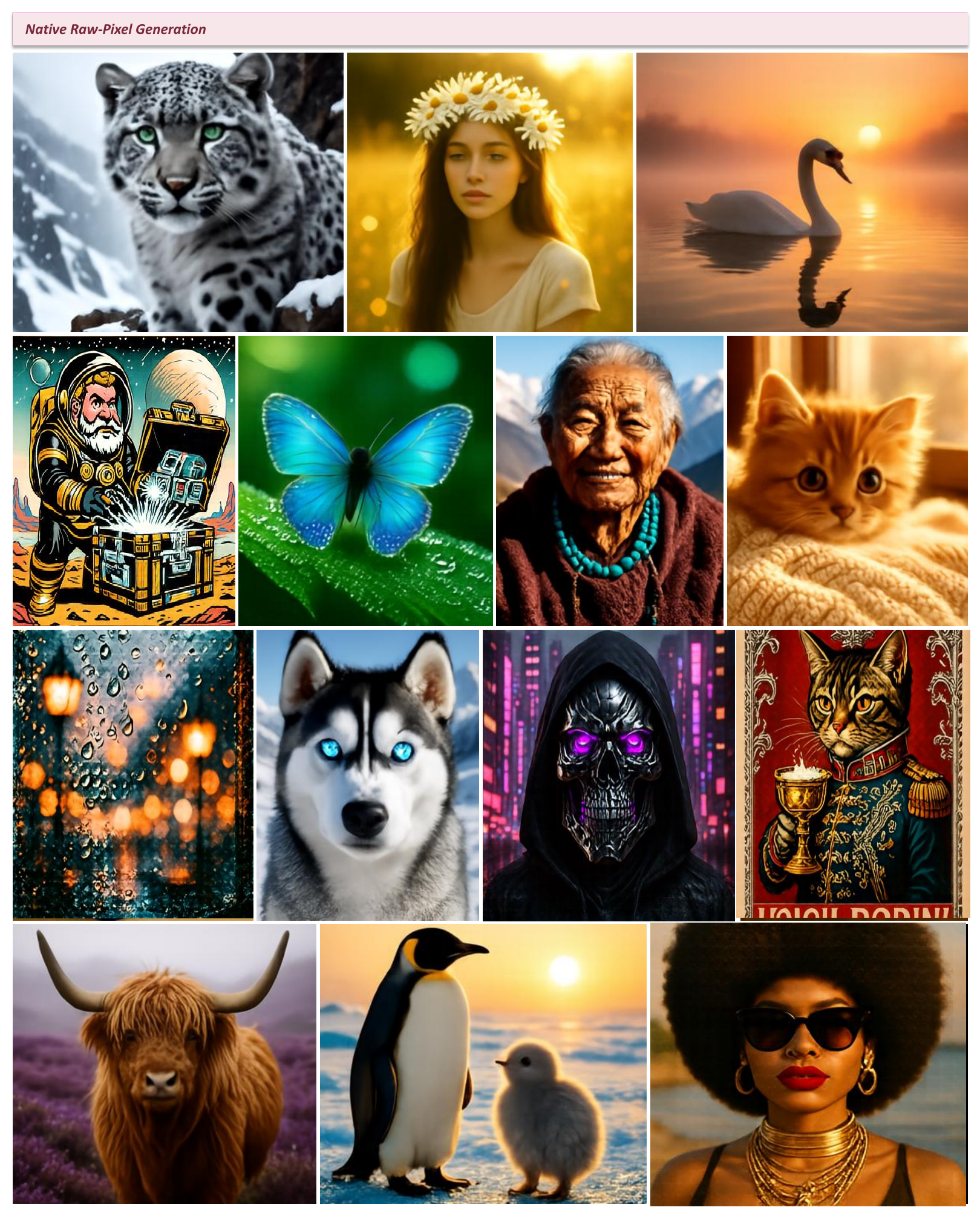}
\caption{\textbf{Native 384$\times$384 raw-pixel generation by PITA across portraits and wildlife.}}
\label{fig:app_p1_portraits}
\end{figure}

\begin{figure}[p]
\centering
\includegraphics[width=\textwidth,height=0.88\textheight,keepaspectratio]{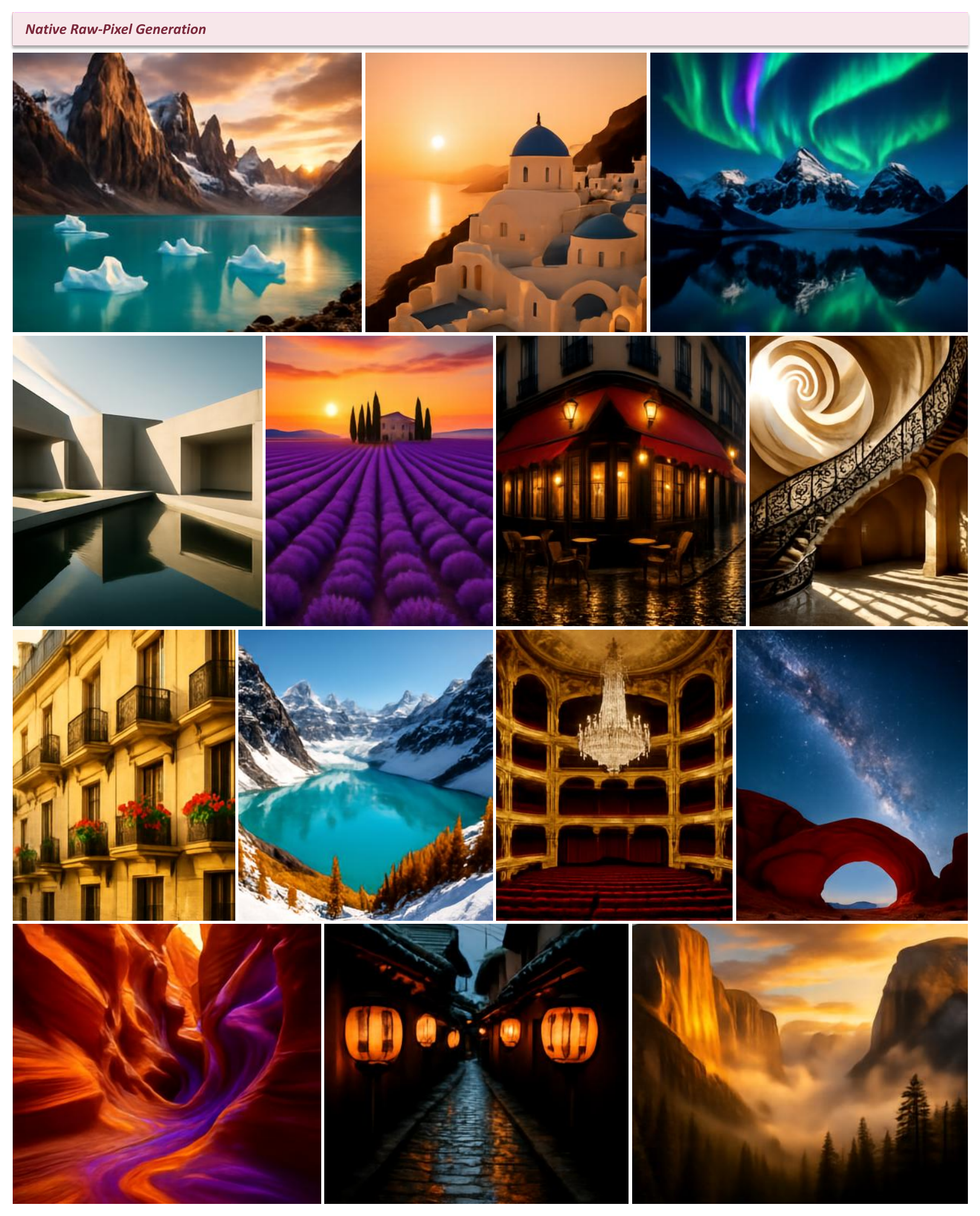}
\caption{\textbf{Native 384$\times$384 raw-pixel generation by PITA across landscapes and architecture.}}
\label{fig:app_p2_landscapes}
\end{figure}

\begin{figure}[p]
\centering
\includegraphics[width=\textwidth,height=0.88\textheight,keepaspectratio]{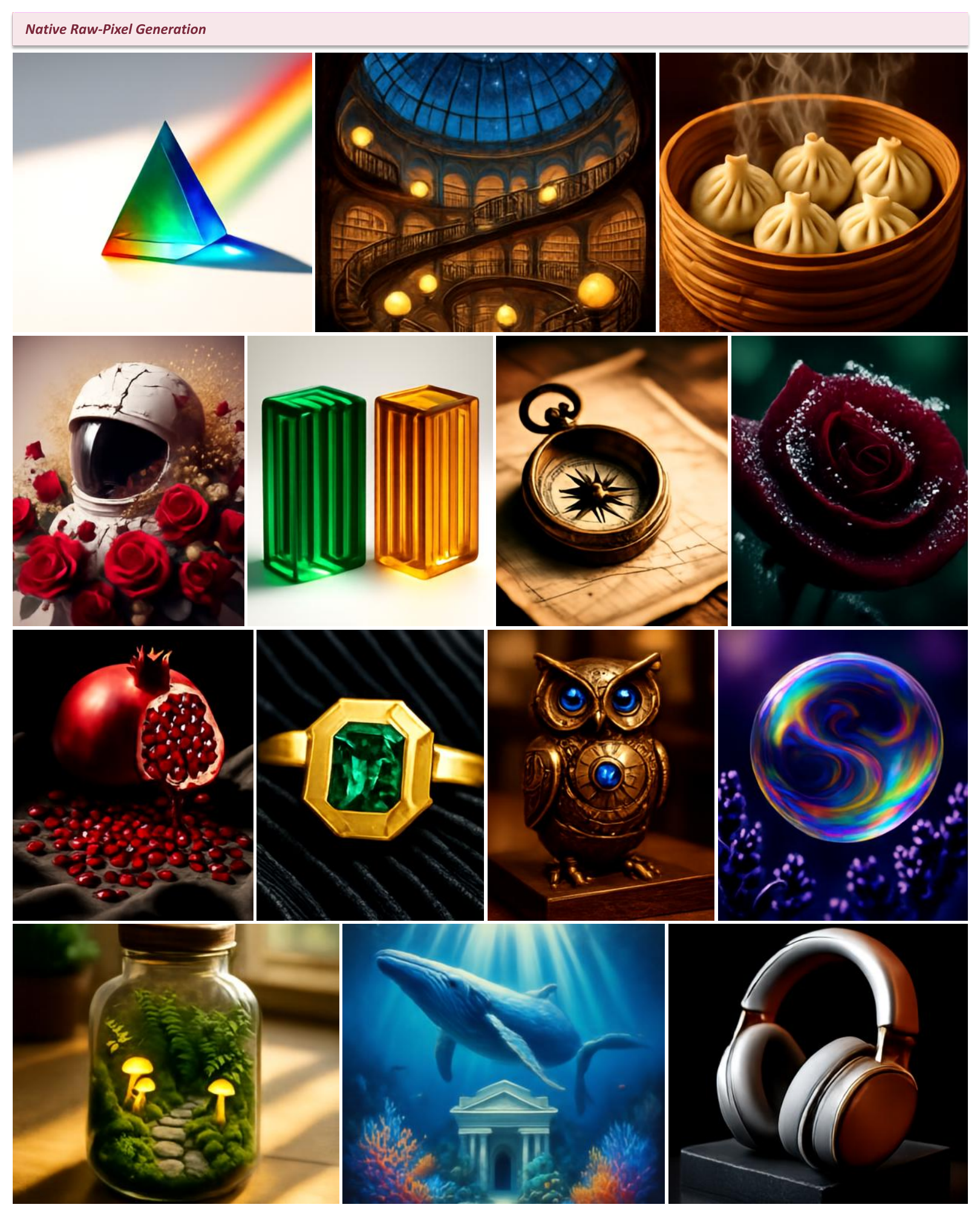}
\caption{\textbf{Native 384$\times$384 raw-pixel generation by PITA across still life, design, and fine art.}}
\label{fig:app_p3_design}
\end{figure}

\begin{figure}[p]
\centering
\includegraphics[width=\textwidth,height=0.88\textheight,keepaspectratio]{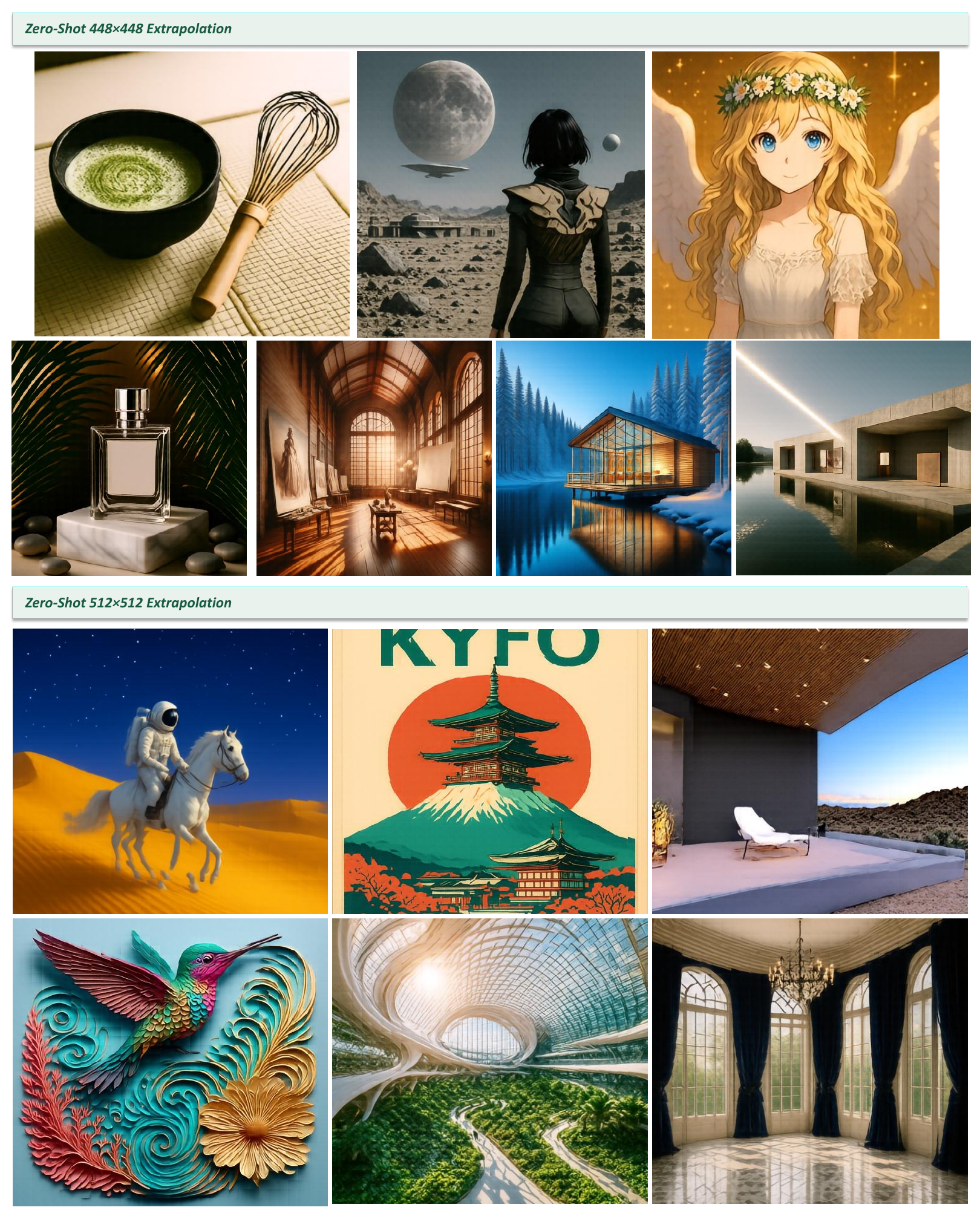}
\caption{\textbf{Zero-shot resolution extrapolation from 384$\times$384 to 448$\times$448 and 512$\times$512 without retraining.}}
\label{fig:app_p4_extrap}
\end{figure}

\begin{figure}[p]
\centering
\includegraphics[width=\textwidth,height=0.88\textheight,keepaspectratio]{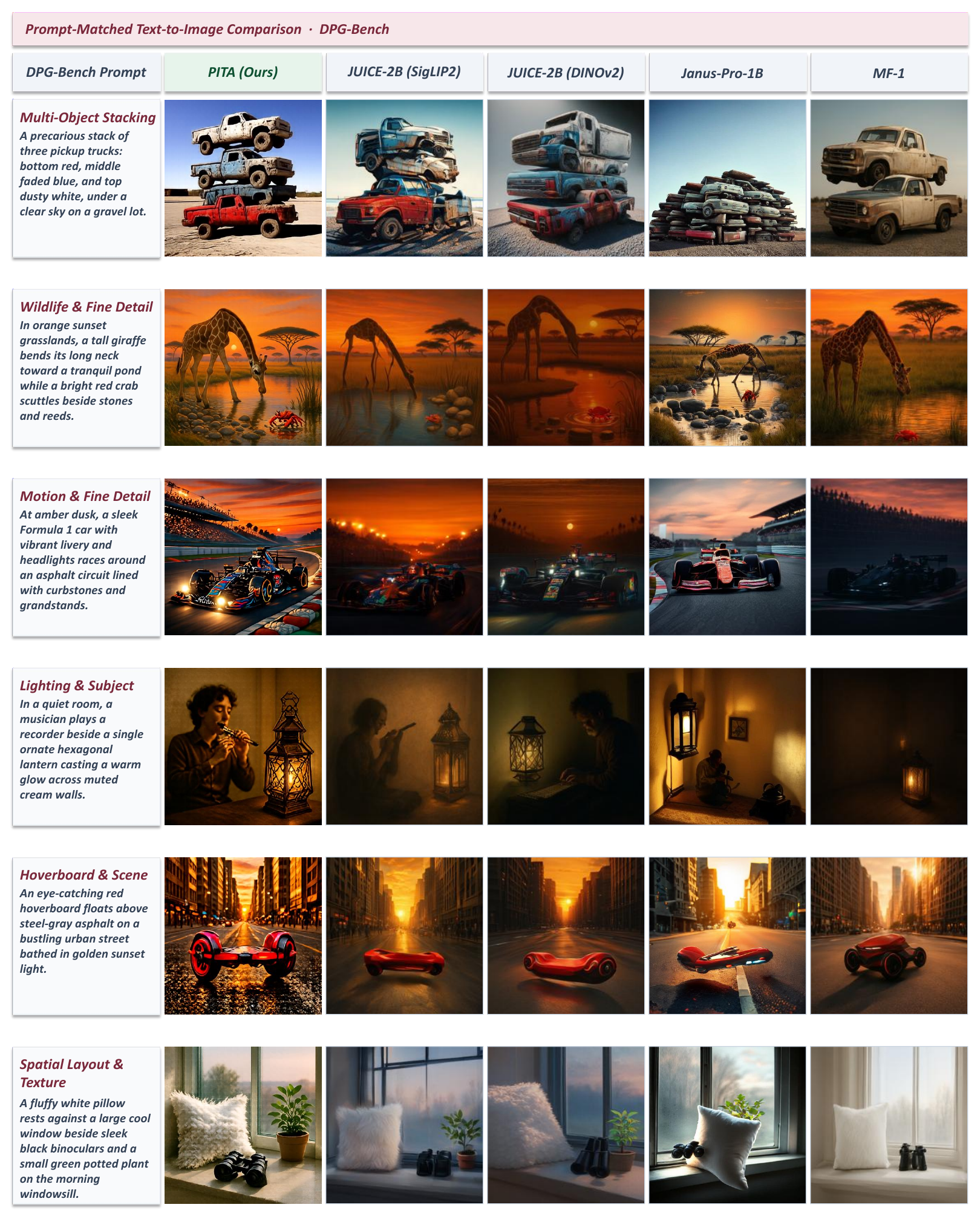}
\caption{\textbf{Prompt-matched text-to-image comparison between PITA and unified baselines on DPG-Bench.}}
\label{fig:app_p5_comp}
\end{figure}

\begin{figure}[p]
\centering
\includegraphics[width=\textwidth,height=0.88\textheight,keepaspectratio]{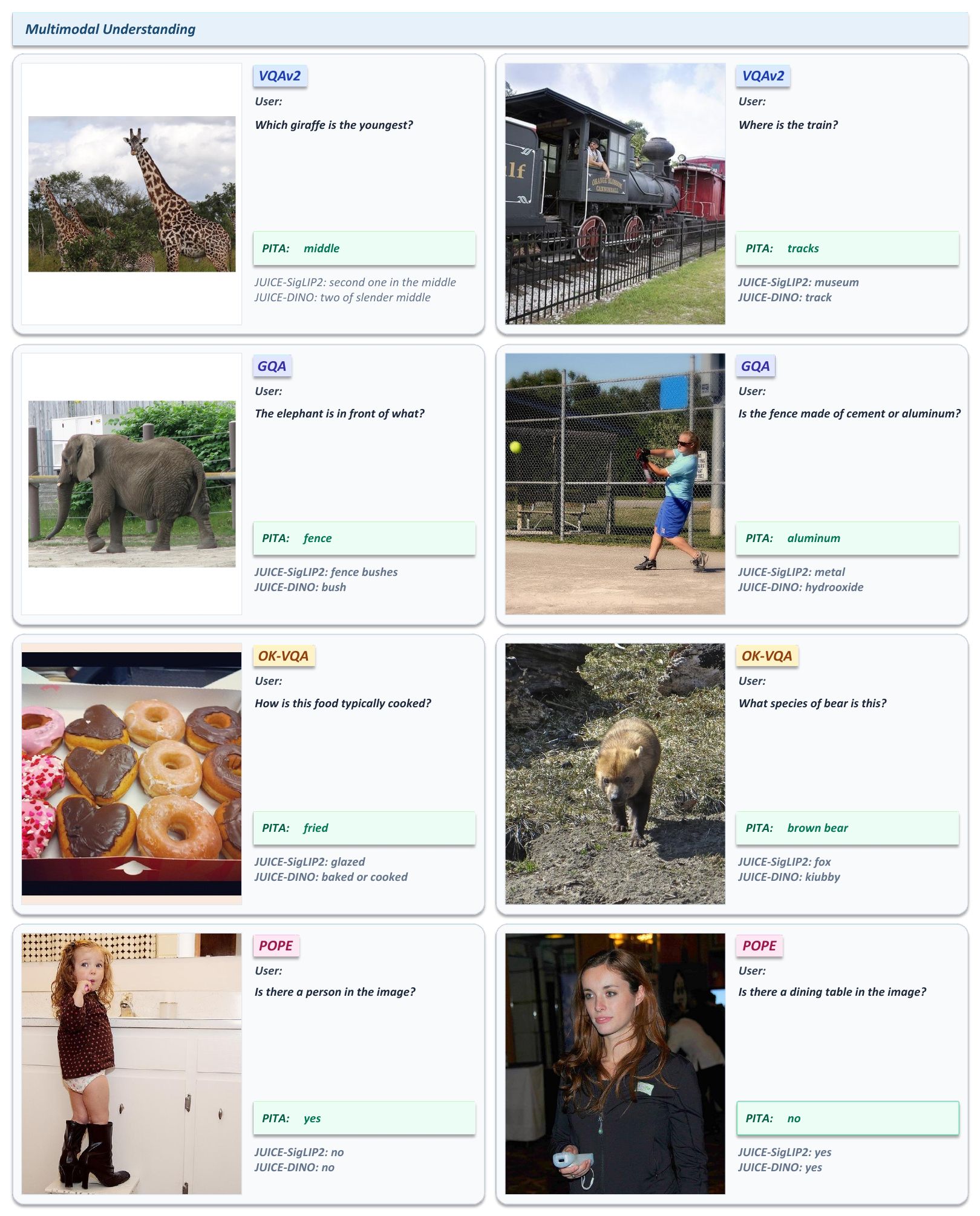}
\caption{\textbf{Qualitative multimodal understanding examples on VQAv2, GQA, OK-VQA, and POPE.}}
\label{fig:app_p6_vqa_perc}
\end{figure}

\begin{figure}[p]
\centering
\includegraphics[width=\textwidth,height=0.88\textheight,keepaspectratio]{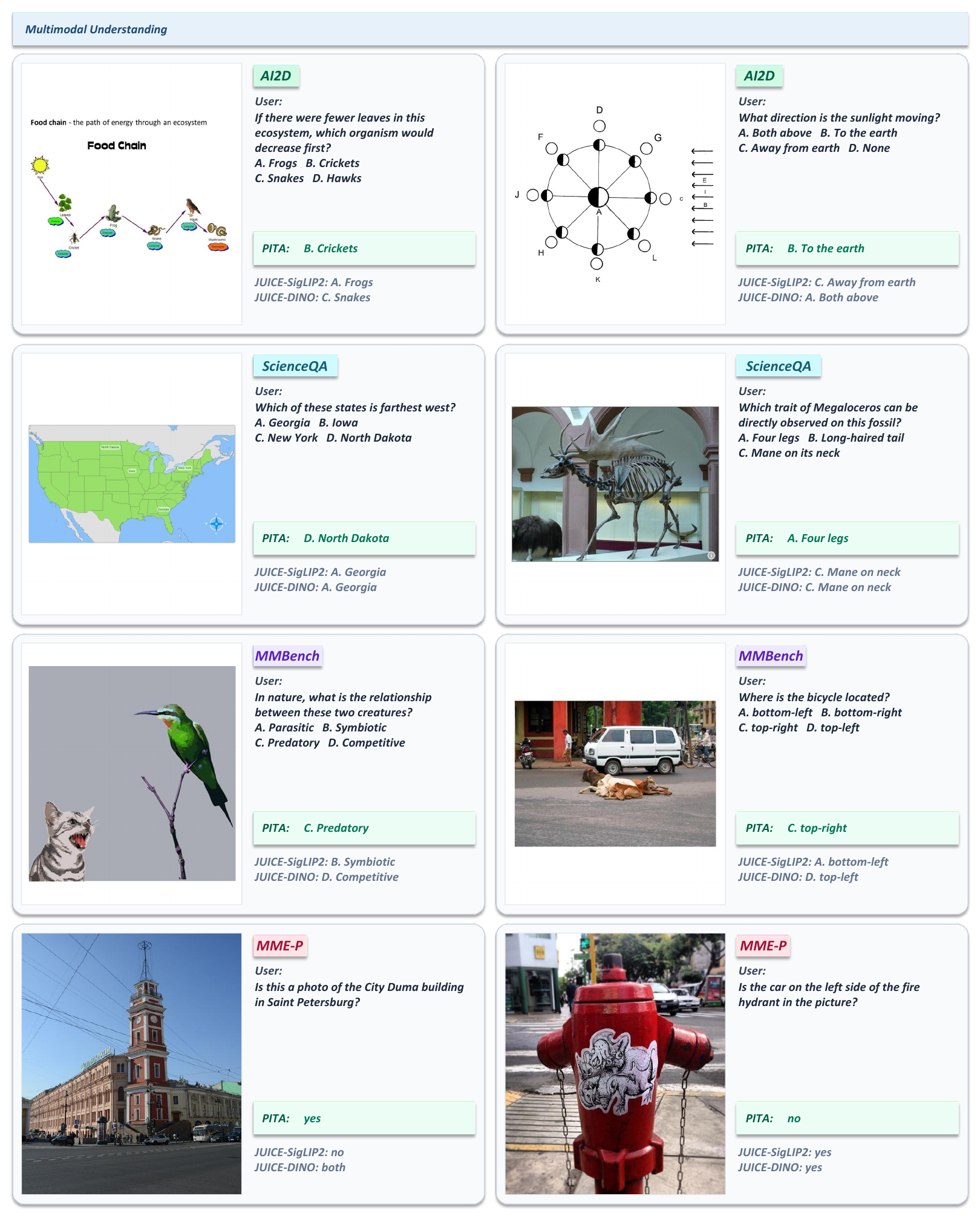}
\caption{\textbf{Qualitative multimodal understanding examples on AI2D, ScienceQA, MMBench, and MME-Perception.}}
\label{fig:app_p7_vqa_reas}
\end{figure}

\begin{figure}[p]
\centering
\includegraphics[width=\textwidth,height=0.88\textheight,keepaspectratio]{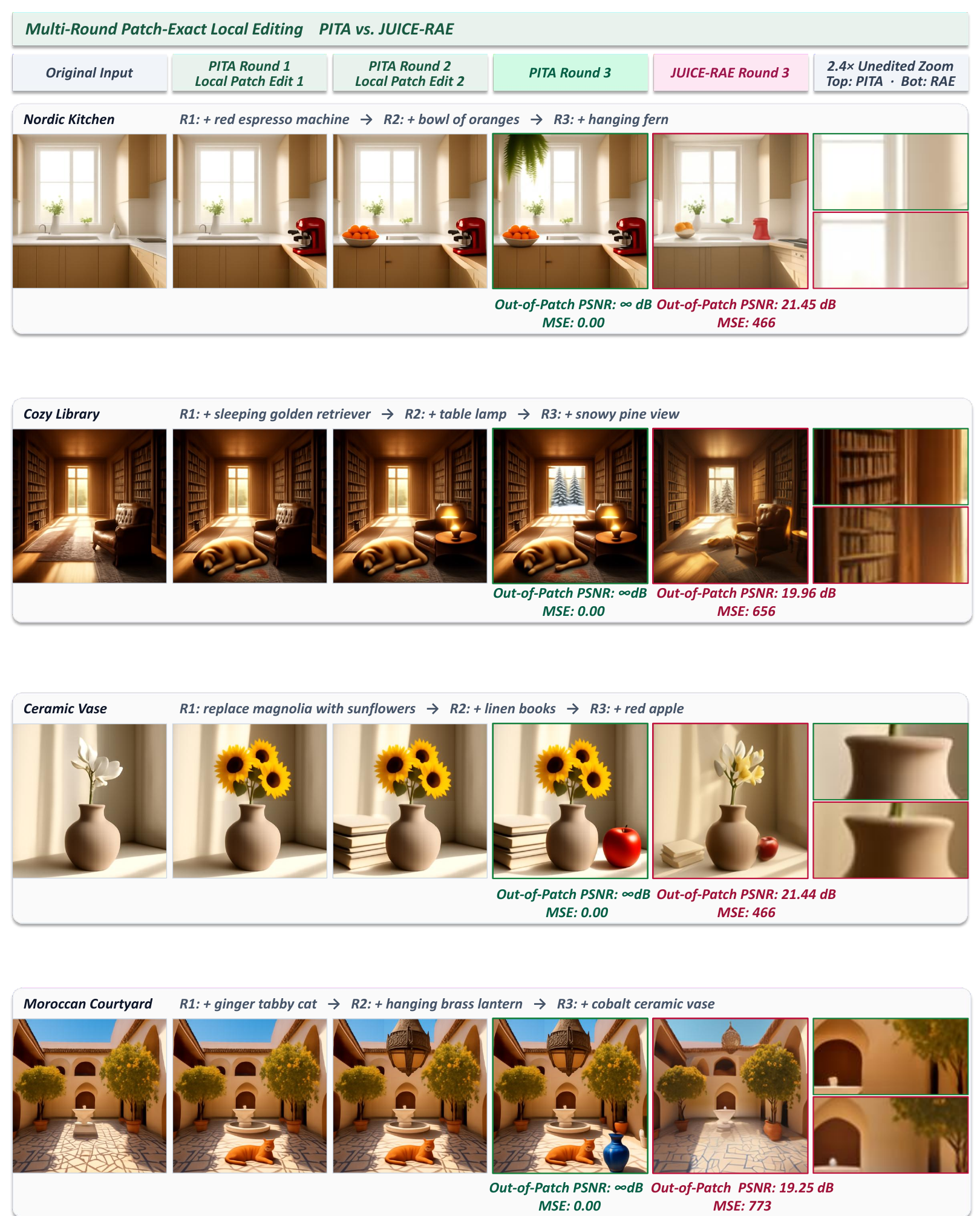}
\caption{\textbf{Multi-round patch-exact local editing comparison between PITA and JUICE-RAE across four unseen scenes.}}
\label{fig:app_p8_edit}
\end{figure}

\begin{figure}[p]
\centering
\includegraphics[width=\textwidth,height=0.88\textheight,keepaspectratio]{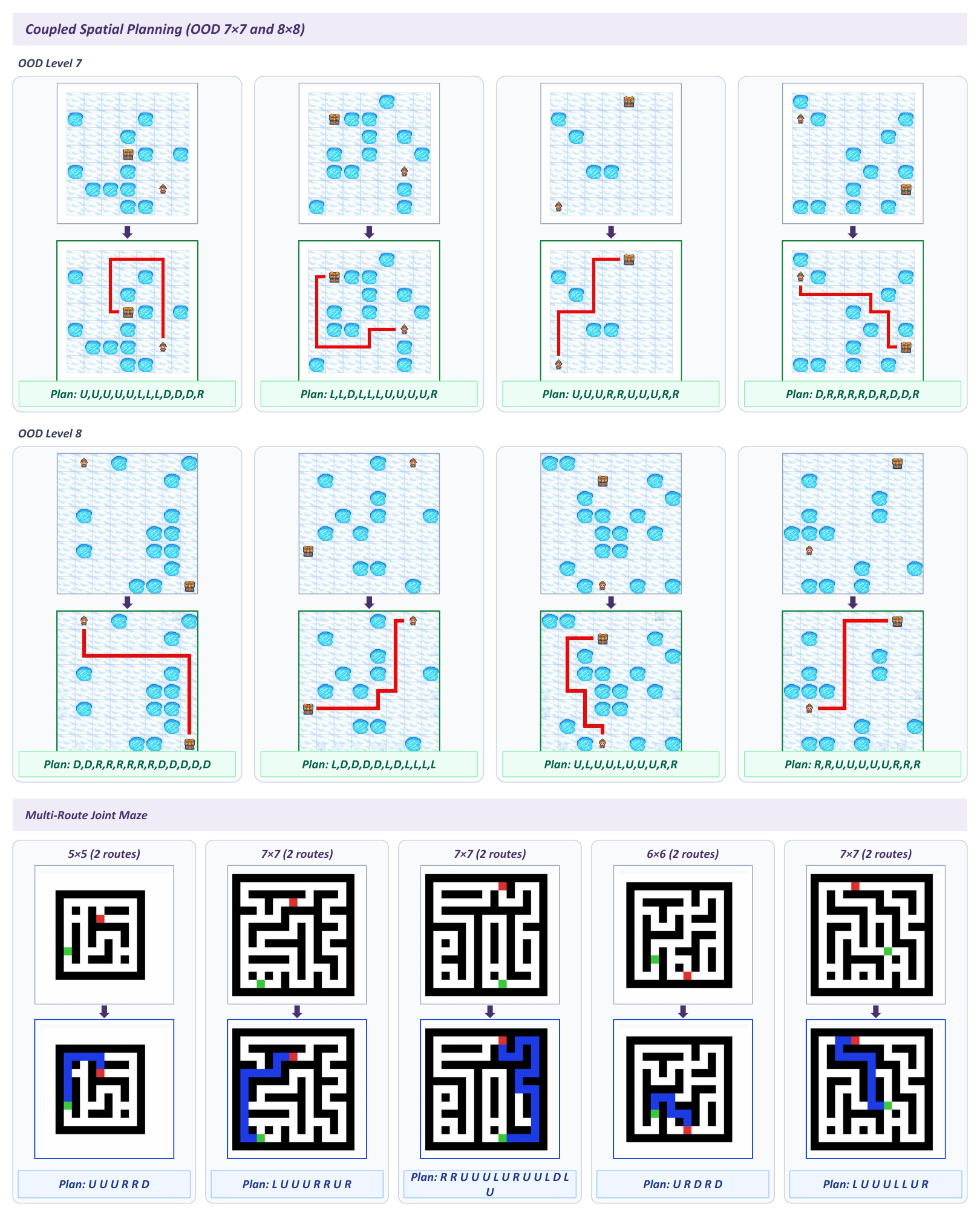}
\caption{\textbf{Order-free coupled spatial planning on unseen 7$\times$7 and 8$\times$8 VSP grids and two-route Joint Maze environments.}}
\label{fig:app_p9_plan}
\end{figure}

\begin{figure}[p]
\centering
\includegraphics[width=\textwidth,height=0.88\textheight,keepaspectratio]{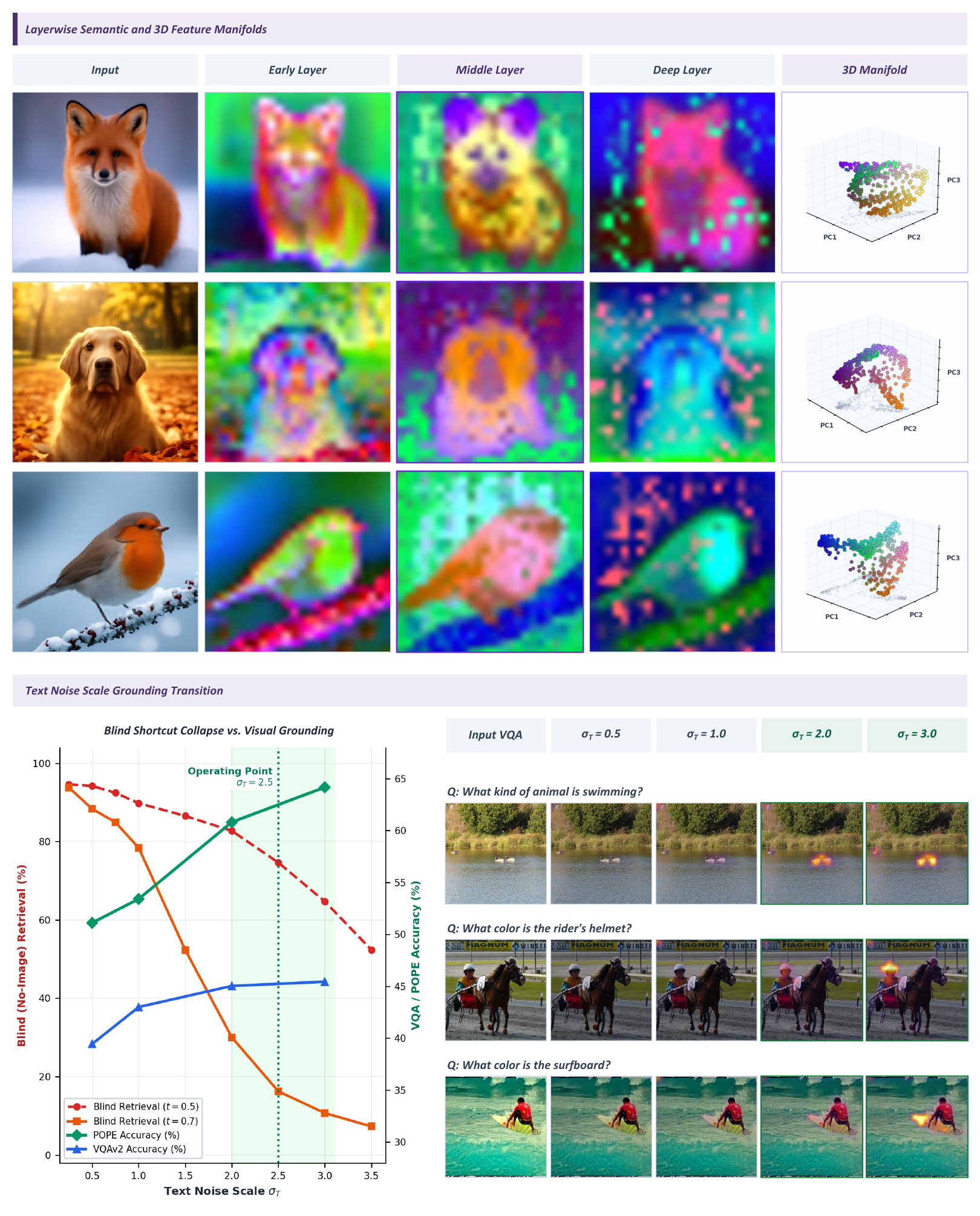}
\caption{\textbf{Layerwise PCA progression, 3D feature manifolds, and text noise scale grounding transition of PITA.}}
\label{fig:app_p10_mech}
\end{figure}

We present qualitative results complementing~\cref{sec:experiment} and~\cref{app:extrapolation}. Specifically, Figures~\ref{fig:app_p1_portraits}-\ref{fig:app_p3_design} show native 384$\times$384 generation across diverse domains, Figure~\ref{fig:app_p4_extrap} illustrates zero-shot resolution extrapolation up to 512$\times$512, and Figure~\ref{fig:app_p5_comp} compares prompt-matched DPG-Bench outputs against unified baselines.
Figures~\ref{fig:app_p6_vqa_perc} and~\ref{fig:app_p7_vqa_reas} demonstrate visual question answering across all eight benchmarks, followed by multi-round local editing in Figure~\ref{fig:app_p8_edit}, order-free coupled spatial planning in Figure~\ref{fig:app_p9_plan}, and layerwise representation visualizations in Figure~\ref{fig:app_p10_mech}.

\end{document}